\documentclass[letterpaper]{article} % DO NOT CHANGE THIS
\usepackage{aaai2027}  % DO NOT CHANGE THIS
\usepackage[hyphens]{url}  % DO NOT CHANGE THIS
\usepackage{graphicx} % DO NOT CHANGE THIS
\usepackage{natbib}  % DO NOT CHANGE THIS AND DO NOT ADD ANY OPTIONS TO IT
\usepackage{caption} % DO NOT CHANGE THIS AND DO NOT ADD ANY OPTIONS TO IT
\usepackage{times}
\usepackage{soul}
\usepackage{url}
\usepackage[utf8]{inputenc}
\usepackage{amsmath}
\usepackage{amsthm}
\usepackage{booktabs}
\usepackage{algorithm}
\usepackage{algorithmic}
\usepackage{amssymb}
\usepackage{enumitem}
\usepackage{mathpartir}
\usepackage{csquotes}
\usepackage{thm-restate}

\usepackage{todonotes}
\usepackage{xspace}
\usepackage{stmaryrd}
\usepackage{mathtools}

\usepackage{pgfplots}
\usepackage{subfigure}

\usepackage{newfloat}
\usepackage{listings}
\DeclareCaptionStyle{ruled}{labelfont=normalfont,labelsep=colon,strut=off} % DO NOT CHANGE THIS
\floatstyle{ruled}
\newfloat{listing}{tb}{lst}{}
\floatname{listing}{Listing}

\usepackage{booktabs}

\newtheorem{example}{Example}

\newtheorem{lemma}{Lemma}
\newtheorem*{claim}{Claim}

\newtheorem{proposition}{Proposition}
\newtheorem{definition}{Definition}
\newenvironment{sketch}{%
  \proof}{\endproof}

\newcounter{case}[theorem] 
\renewcommand{\thecase}{\arabic{case}}

\title{AAAI Press Anonymous Submission\\Instructions for Authors Using \LaTeX{}}
\author{
    Written by AAAI Press Staff\textsuperscript{\rm 1}\thanks{With help from the AAAI Publications Committee.}\\
    AAAI Style Contributions by Peter Patel Schneider,
    Sunil Issar,\\
    J. Scott Penberthy,
    George Ferguson,
    Hans Guesgen,
    Francisco Cruz\equalcontrib\corresponding,
    Marc Pujol-Gonzalez\equalcontrib\corresponding
}
\affiliations{
    \textsuperscript{\rm 1}Association for the Advancement of Artificial Intelligence\\
    1101 Pennsylvania Ave, NW Suite 300\\
    Washington, DC 20004 USA\\
    proceedings-questions@aaai.org
}

\title{Planning with Horn Inclusions under Coherence Update Semantics in DL-Lite (Extended Version)}
\author{
    Stefan Borgwardt\textsuperscript{\rm 1},
    Duy Nhu\textsuperscript{\rm 1},
    Gabriele R\"oger\textsuperscript{\rm 2}
}
\affiliations{
    \textsuperscript{\rm 1}Institute of Theoretical Computer Science, TU Dresden, Germany\\
    \textsuperscript{\rm 2}Department of Mathematics and Computer Science, University of Basel, Switzerland\\
    stefan.borgwardt@tu-dresden.de, hoang\_duy.nhu@tu-dresden.de, gabriele.roeger@unibas.ch
}

\newcommand{\ttodo}[4]{\ifthenelse{\equal{#1}{inline}}{\todo[inline, author=#2, color = 
#3]{#4}}{\todo[color=#3]{#2: #4}}}

\newcommand{\wlg}{w.l.o.g.\ }

\newcommand{\wrt}{w.r.t.\ }

\newcommand{\ie}{i.e.\ }
\newcommand{\eg}{e.g.\ }

\newcommand{\NC}{\ensuremath{\mathbf{C}}\xspace}
\newcommand{\NR}{\ensuremath{\mathbf{R}}\xspace}
\newcommand{\NI}{\ensuremath{\mathbf{I}}\xspace}
\newcommand{\mT}{\ensuremath{\mathcal{T}}\xspace}
\newcommand{\mA}{\ensuremath{\mathcal{A}}\xspace}
\newcommand{\mK}{\ensuremath{\mathcal{K}}\xspace}
\newcommand{\mO}{\ensuremath{\mathcal{O}}\xspace}
\newcommand{\mU}{\ensuremath{\mathcal{U}}\xspace}
\newcommand{\mE}{\ensuremath{\mathcal{E}}\xspace}
\newcommand{\mI}{\ensuremath{\mathcal{I}}\xspace}
\newcommand{\mG}{\ensuremath{\mathcal{G}}\xspace}
\newcommand{\mP}{\ensuremath{\mathcal{P}}\xspace}
\newcommand{\mR}{\ensuremath{\mathcal{R}}\xspace}

\newcommand{\mRc}{\ensuremath{\mathcal{R}^\sqcap_\mathcal{T}}\xspace}
\newcommand{\DLLite}{\ensuremath{\textsl{DL-Lite}}\xspace}
\newcommand{\DLLiteA}{\ensuremath{\DLLite_A}\xspace}

\newcommand{\DLLitehornHF}{\smash{\ensuremath{\DLLite_{\smash{\textsl{horn}}}^{\smash{\mathcal{(HF)}}}}}\xspace}

\newcommand{\cfont}[1]{{\upshape{\textsc{#1}}}}

\newcommand{\PTime}{\cfont{P}\xspace}

\newcommand{\ExpSpace}{\cfont{ExpSpace}\xspace}

\DeclarePairedDelimiter{\norm}{\lVert}{\rVert}

\newcommand{\equivto}[2]{\underset{\textstyle\overset{\mkern4mu\rotatebox{90}{$\equiv$}}{#2}}{#1}}
\newcommand{\ex}[1]{\ensuremath{\mathsf{#1}}\xspace}

\newcommand{\efffont}[1]{{\upshape{\textsf{\textbf{#1}}}}}
\newcommand{\effi}{\efffont{(I)}\xspace}
\newcommand{\effii}{\efffont{(II)}\xspace}
\newcommand{\effiii}{\efffont{(III)}\xspace}

\newcommand{\delreq}[2]{\mathit{Ad}\ifstrempty{#1}{}{\_{#1}}\ifstrempty{#2}{}{(#2)}}
\newcommand{\insreq}[2]{\mathit{Ai}\ifstrempty{#1}{}{\_{#1}}\ifstrempty{#2}{}{(#2)}}
\newcommand{\delclosure}[2]{\mathit{delCl}\ifstrempty{#1}{}{\_{#1}}\ifstrempty{#2}{}{(#2)}}
\newcommand{\insclosure}[2]{\mathit{insCl}\ifstrempty{#1}{}{\_{#1}}\ifstrempty{#2}{}{(#2)}}
\newcommand{\implicit}[2]{\mathit{clAi}\ifstrempty{#1}{}{\_{#1}}\ifstrempty{#2}{}{(#2)}}

\newcommand{\ins}[2]{\mathit{ins}\ifstrempty{#1}{}{\_{#1}}\ifstrempty{#2}{}{(#2)}}
\newcommand{\del}[2]{\mathit{del}\ifstrempty{#1}{}{\_{#1}}\ifstrempty{#2}{}{(#2)}}
\newcommand{\incompatibleupdate}{\mathit{incompatible}()}
\newcommand{\updating}{\mathit{updating}()}

\newcommand{\preins}[2]{\mathit{preInsCl}\ifstrempty{#1}{}{\_{#1}}\ifstrempty{#2}{}{(#2)}}

\newcommand{\mininc}[3]{\mathit{min}\ifstrempty{#1}{}{\_{#1}\_\mathit{in}\ifstrempty{#2}{}{\_{#2}}}\ifstrempty{#3}{}{(#3)}}
\newcommand{\inAorAadd}[2]{\mathit{clAuAi}\ifstrempty{#1}{}{\_{#1}}\ifstrempty{#2}{}{(#2)}}
\newcommand{\inAadd}[2]{\mathit{clAi}\ifstrempty{#1}{}{\_{#1}}\ifstrempty{#2}{}{(#2)}}

\newcommand{\pred}[2]{\mathit{pred\ifstrempty{#1}{}{\_{#1}}}\ifstrempty{#2}{}{(#2)}}

\newcommand{\updatesto}{\ensuremath{\mathrel{\xrightarrow{\smash{\prec,\mT}}_{\smash{\mU}}}}\xspace}

\newcommand{\funct}{\ensuremath{\texttt{\upshape funct}\,}\xspace}

\begin{document}

\maketitle

\begin{abstract}
Combining automated planning with Description Logic (DL) ontologies facilitates the modelling of real-world domains, but raises the problem of updating an ontology during action application.
\emph{Coherent explicit-input knowledge and action bases} (\emph{ceKABs}) address this by pairing epistemic action conditions with the \emph{coherence update semantics} (\emph{CUS}), ensuring that implicit consequences of an update are handled automatically.
However, this approach is restricted to \DLLiteA{} ontologies and cannot accommodate conjunctions on the left-hand side of axioms.
In this paper, we introduce the \emph{prioritized coherence update semantics} (\emph{PCUS}) for Horn DL-Lite ontologies.
To resolve the ambiguity that arises from deleting facts entailed via conjunctions, we introduce a priority ranking over conjuncts, guiding the deletion process toward the preferred choice while preserving the properties of uniqueness, minimal change, and syntax independence.
Building on this, we define \emph{prioritized ceKABs} (\emph{pceKABs}) and provide a polynomial-time compilation of pceKAB planning tasks into PDDL.
We evaluate the practical feasibility of this compilation on existing planning systems, and compare our formalism to the existing eKAB and ceKAB semantics.
\end{abstract}

\section{Introduction}

% \duy{SUBMIT ARCHIVE}

Automated planning models the operation of a system by choosing from a set of possible actions to reach a pre-defined goal or to maximize a reward \cite{DBLP:books/daglib/0014222}.
Fundamentally, a (classical) planning task contains an initial state, a set of actions with preconditions and effects defined on the current state, and a goal to reach. 
A state is a set of facts, which can be seen as a finite first-order (FO) interpretation, while action conditions and the goal are FO-formulas interpreted on the current state under closed-world semantics.
The objective is to construct a sequence of applicable actions, \ie actions whose preconditions are true in their respective states, to satisfy the goal condition.  

In recent years, combining expressive reasoning with automated planning has received considerable attention \cite{DBLP:conf/aaai/AhmetajCOS14,DBLP:conf/ijcai/CalvaneseMPS16,DBLP:conf/ecai/JohnK24,DBLP:conf/kr/BorgwardtNR25}.
A prominent approach is to add logical theories as \emph{background knowledge} under open-world semantics, e.g., using \emph{Description Logic} (DL) ontologies, which describe state constraints. 
For instance, \citet{DBLP:conf/ecai/JohnK24} support the very expressive OWL-DL ontology language via a justification-based algorithm for DL queries.
Similarly, \citet{DBLP:conf/aaai/Borgwardt0KKNS22} rewrite queries over Horn-$\mathcal{ALCHOIQ}$ ontologies into stratified Datalog$^\neg$ and compile them into PDDL \emph{derived predicates}.
% 
% \duy{Review: Related-work positioning should distinguish update semantics from ontology-language expressivity and compilation engineering. John and Koopmann (2024), cited only in the introduction, support full OWL DL under different successor semantics, while the currently uncited Borgwardt et al. (2021) study practical DL-Lite-to-PDDL compilation on overlapping benchmark families.
% }
% 
However, in general such approaches require costly reasoning steps to evaluate action conditions, as well as more complex operations to compute the next state from the current one.

Within the DL community, the latter problem has also been studied as the task of \emph{updating} an ontology while preserving properties such as consistency.
% \cite{
% DBLP:conf/ekaw/StojanovicMMS02,
% DBLP:conf/kr/LiuLMW06,
% DBLP:conf/semweb/CalvaneseKNZ10,
% DBLP:conf/lpar/BaaderLL10,
% DBLP:journals/ai/LiuLMW11,
% DBLP:conf/ecai/LenzeriniS12,
% DBLP:journals/jcss/KharlamovZC13,
% DBLP:journals/jair/GiacomoORS21,
% DBLP:conf/kr/BaaderW24}.
In this work, we investigate \emph{formula-based update semantics}~\cite{DBLP:conf/ekaw/StojanovicMMS02,DBLP:conf/semweb/CalvaneseKNZ10,DBLP:conf/ecai/LenzeriniS12,DBLP:journals/jair/GiacomoORS21}, which often enjoy favourable computational behaviour, in contrast to \emph{model-based} semantics~\cite{
% DBLP:conf/kr/LiuLMW06,
DBLP:journals/ai/LiuLMW11,
DBLP:journals/jcss/KharlamovZC13}.
The main challenges lie in defining an efficient update semantics for the logic we consider, and in reconciling its open-world nature with the closed-world semantics of classical planning. 

\begin{example}\label{ex:assembly_problem}
    Consider the following ontology of a phone repair shop that inspects and replaces broken components:
    \begingroup
    \allowdisplaybreaks 
    \begin{align*}
        &
            \exists \smash{\ex{displayIn}^-} \sqsubseteq \ex{HasDisplay}, \
            \exists \smash{\ex{batteryIn}^-} \sqsubseteq \ex{HasBattery}, \\
        &
            \exists \smash{\ex{bDisplayIn}^-} \sqsubseteq \ex{HasErr}, \
            \exists \smash{\ex{bBatteryIn}^-} \sqsubseteq \ex{HasErr}, \\
        &
            \exists \smash{\ex{bDisplayIn}} \sqsubseteq \ex{Broken}, \
            \exists \smash{\ex{bBatteryIn}} \sqsubseteq \ex{Broken}, \\
        &
            \ex{HasDisplay} \sqcap \ex{HasBattery} \sqsubseteq \ex{FullyEquipped}, \\
        &
            \ex{HasErr} \sqcap \ex{FullyEquipped} \sqsubseteq \ex{Inoperable}, \\
        &
            \ex{Inoperable} \sqcap \ex{Warranty} \sqsubseteq \ex{WarrantyClaim} \\
        &
            \smash{\funct \ex{batteryIn^-}}, \
            % \smash{\funct \ex{batteryIn}}, \
            % \smash{\funct \ex{displayIn}}, \
            \smash{\funct \ex{displayIn^-}}, \
            \ex{Phone}(p), \\
        &
            \ex{Battery}(b), \
            \ex{Display}(d_1), \
            \ex{Display}(d_2), \
            \ex{Warranty}(p), \\
        &
            % \ex{bDisplayIn}(d_1, p), \
            \ex{PanelFailure}(d_1), \
            \ex{displayIn}(d_1, p), \
            \ex{batteryIn}(b,p),
    \end{align*}
    \endgroup
    % \duy{Note to self: Distinguish predicates kept vs not kept!}
    % There is a phone~$p$ with a broken display ($\ex{bDisplayIn}(d_1,p)$) and a battery ($\ex{batteryIn}(b,p)$).
    % \duy{@sb: Please check the explanation below!}
    Intuitively, there is a phone~$p$ with a display ($\ex{displayIn}(d_1,p)$) and a battery ($\ex{batteryIn}(b,p)$).
    It follows from the first two concept inclusions that $\ex{HasDisplay}(p)$ and $\ex{HasBattery}(p)$ hold.
    However, since $d_1$ has a panel failure, after an inspection, we will add $\ex{bDisplayIn}(d_1,p)$ to the ontology, which further entails that $d_1$ is broken ($\ex{Broken}(d_1)$), $p$ has an error ($\ex{HasErr}(p)$), and $\ex{Inoperable}(p)$ is entailed via $\ex{HasErr} \sqcap \ex{FullyEquipped} \sqsubseteq \ex{Inoperable}$.
    If an inoperable phone is under warranty ($\ex{Warranty}(p)$), then its repair is free of charge and is flagged with $\ex{WarrantyClaim}(p)$.
    Finally, the functionality axioms (\funct \dots) state that a phone can have at most one display and one battery.

    % Suppose we are tasked with modelling the planning problem based on the above axioms and facts. 
    % \duy{I modified the sentence so that "repair" is implicit.}
    The goal is that $\ex{Inspected}(x) \land [\ex{FullyEquipped}(x)] \land \lnot [\ex{Inoperable}(x)]$ is satisfied for all phones~$x$, where the atoms in brackets are evaluated \wrt the ontology: $x$ is entailed to be fully equipped, and not entailed to be inoperable.
\end{example}
This \emph{epistemic} semantics was introduced for \emph{explicit-input knowledge and action bases (eKABs)} \cite{DBLP:conf/ijcai/CalvaneseMPS16}, and allows action and goal conditions to take into account a \DLLiteA ontology.
To also make the action \emph{effects} compatible with the ontology, \emph{coherent eKABs} (\emph{ceKABs}) \cite{DBLP:conf/kr/BorgwardtNR25} further integrate the formula-based \emph{coherence update semantics} (\emph{CUS}) \cite{DBLP:journals/jair/GiacomoORS21}.
This approach also has the advantage of being \emph{syntax-independent}, meaning that states that are equivalent \wrt the ontology yield equivalent outcomes.
ceKABs allow for planning under the open-world semantics by taking care of \emph{implicit effects} caused by actions: If a fact is \emph{removed}, then \effi stronger facts are also removed and \effii previously implied facts are added to avoid losing information;
whereas \emph{adding} a fact requires \effiii removing any conflicting facts.

% Using the ceKAB formalism \cite{borgwardt2025automatedplanningontologiescoherence}, a possible model of the (ground) actions' effects is as follows:
% \stefan{Here it is not really clear why we need two actions if \ex{repair} already replaces the broken display (or battery, or both)?}
\begin{example}
    \label{ex:example_action_effects}
    % \duy{@sb: Can you check explanation below?}
    Continuing Example \ref{ex:assembly_problem}, consider
    % consider the actions $\ex{inspectD}$ and $\ex{replaceD}$.
    %(For simplicity, we consider only inspecting and replacing displays, since the case for batteries is analogous).
    %
    the action $\ex{inspectD}(x,y)$, which detects whether an uninspected phone~$x$ contains a faulty display~$y$, under the precondition $\ex{Phone}(x) \land \ex{Display}(y) \land \lnot \ex{Inspected}(x) \land \ex{displayIn}(y,x)$.
    For the substitution $x \mapsto p$ and $y \mapsto d_1$, the ground action $\ex{inspectD}(p,d_1)$ is applicable.
    Its application inserts $\ex{bDisplayIn}(d_1,p)$ under the additional condition that $\ex{PanelFailure}(d_1)$ holds to indicate the error.
    Finally, it then marks the phone as inspected by adding $\ex{Inspected}(p)$.
    % \stefan{Here, it is unclear where this is checked, since it is not mentioned in the precondition. Is this a conditional effect? Then you should phrase it like this.}
    % is a specific type of display failure, it flags the error and marks the phone as inspected by inserting $\ex{bDisplayIn}(d_1,p)$ and $\ex{Inspected}(p)$.

    % \stefan{Move the description of the precondition of \ex{replaceD} to this position, because it is only applicable after $\ex{inspectD}(p,d_1)$ was applied.}
    On the other hand, the action $\ex{replaceD}(x,z)$ replaces the known broken display from a phone~$x$ with the working component $z$ under the precondition 
    $\ex{Phone}(x) \land [\ex{Inoperable}(x)] \land \ex{Display}(z) \land \lnot [ \exists \ex{displayIn}(z)] \land \lnot [\ex{Broken}(z)]$.
    Intuitively, to be eligible for use as a replacement, we require that the display $z$ is not broken nor installed in a phone.
    Consider now the substitution $x \mapsto p$ and $z \mapsto d_2$, the ground action $\ex{replaceD}(p,d_2)$ can be applied to delete $\ex{HasErr}(p)$, automatically removing the stronger facts $\smash{\exists\ex{bDisplayIn}^-(p)}$ and $\ex{bDisplayIn}(d_1,p)$ \effi.
    After removing $\ex{bDisplayIn}(d_1,p)$, we retain the implicit information that $d_1$ is a broken component by inserting $\ex{Broken}(d_1)$ \effii, thus preventing its reinstallation without having to track the specific type of display error.
    % To make sure the replacement display~$z$ is working and not installed in another phone, the action requires the conditional effect $\ex{Display}(z) \land \lnot [ \exists \ex{displayIn}(z)] \land \lnot [\ex{Broken}(z)]$, \ie it is not broken nor installed in a phone.
    Moreover, the action adds $\ex{displayIn}(d_2,p)$ and automatically removes the conflicting fact $\ex{displayIn}(d_1,p)$ due to functionality \effiii.
\end{example}
However, ceKABs only support \DLLiteA, \ie cannot deal with conjunctions ($\sqcap$).
Our goal is to extend this semantics to support conjunctions, \ie so-called \emph{Horn} inclusions.
% While ceKABs facilitate modelling ontology-based planning problems, they only support \DLLitecoreHF ontologies, \ie cannot deal with conjunctions ($\sqcap$) in \DLLitehornHF.
% 
% However, dealing with conjunctions yields additional complications, as demonstrated in the example below.

\begin{example}\label{ex:assembly_action_effects}
    Suppose now that $\ex{replaceD}(p,d_2)$ removes the implicit fact $\ex{Inoperable}(p)$ instead of $\ex{HasErr}(p)$.
    Since $\ex{WarrantyClaim}(p)$ is implied via the conjunction $\ex{Inoperable} \sqcap \ex{Warranty}$, we should ensure that it remains true after $\ex{Inoperable}(p)$ is removed \effii.
    Moreover, to satisfy $\ex{HasErr} \sqcap \ex{FullyEquipped} \sqsubseteq \ex{Inoperable}$, we need to remove $\ex{HasErr}(p)$ or $\ex{FullyEquipped}(p)$, or both \effi.
\end{example}
When deleting conjunctions, the last option in Example~\ref{ex:assembly_action_effects} violates the principle of \emph{minimal change} (\wrt set inclusion)
% \duy{I extended the bracket above for minimal change}
that is often adopted~\cite{DBLP:conf/ecai/LenzeriniS12,DBLP:journals/ai/AiguierABH18,DBLP:journals/jair/GiacomoORS21}.
To resolve the remaining choice between $\ex{HasErr}(p)$ and $\ex{FullyEquipped}(p)$, we introduce a ranking over the conjuncts on the left-hand side of an axiom.
In our example, it is more important to make sure that the phone has all necessary components, \ie $\ex{FullyEquipped}$ has higher priority than~$\ex{HasErr}$, and thus we prefer deleting $\ex{HasErr}(p)$.
Using this idea, we extend the original coherence update semantics for \DLLiteA~\cite{DBLP:journals/jair/GiacomoORS21} to provide support for conjunctions, and describe an implementation of the semantics via a stratified Datalog$^\neg$ program.
Unfortunately, this is not a simple extension of the previous approach, but we needed to completely redesign and extend the Datalog$^\neg$ rules to handle conjunctions. 
Nevertheless, our \emph{prioritized coherence update semantics} (\emph{PCUS}) retains all favourable properties of the original semantics, including syntax independence, uniqueness, and minimal change.
Correspondingly, we expand the existing ceKAB formalism to \emph{prioritized ceKABs (pceKABs)} and enable practical planning via a polynomial compilation into the classical planning language PDDL.
We evaluate the feasibility of our approach in available planning systems and investigate the additional overhead compared to the eKAB and ceKAB semantics.

Full proofs of all results are available in \citet{borgwardt2026planning}.
% 
% the implementation, and benchmarks, are available in \citet{borgwardt2026planning}.\stefan{But this does not contain the implementation and benchmarks. Also, in the extended version we do not need to refer to the extended version (only to the appendix)}

% \stefan{add arxiv citation here}

% \subsection{Related Work}

\section{Preliminaries}
% \subsection{Description Logics}

\paragraph{Description logic}
Given disjoint sets $\NC,\NR,\NI$ of \emph{atomic concepts}~$A$, \emph{atomic roles}~$P$, and \emph{individuals} (\emph{constants}/\emph{objects})~$o$, we consider \emph{basic roles} $R \coloneqq P \mid P^-$, \emph{roles} $S \coloneqq R \mid \lnot R$, \emph{basic concepts} $B \coloneqq \bot \mid A \mid \exists R$, and \emph{concepts} $M \coloneqq B \mid M \sqcap M$.
For the \emph{inverse role} $P^-$, we set $(P^-)^- \coloneq P$.
A \emph{TBox}~$\mT$ is a finite set of \emph{concept inclusions}~$M \sqsubseteq B$, \emph{role inclusions}~$R \sqsubseteq S$, and \emph{functionality axioms}~\funct~$R$. 
An \emph{ABox}~$\mA$ is a finite set of \emph{(basic) concept assertions} $B(o)$ and \emph{(basic) role assertions} $R(o,o')$. %\footnote{The reason why we do not only consider atomic assertions will be explained later.}
An \emph{ontology} (\emph{knowledge base}) $\mathcal{K}$ is a tuple $\langle \mT, \mA \rangle$.
To reduce the computational complexity, functional basic roles and their inverses are not allowed to occur on the right-hand side of inclusions~\cite{DBLP:journals/jods/PoggiLCGLR08,DBLP:journals/jair/ArtaleCKZ09}.\footnote{This corresponds to the logic \DLLitehornHF \cite{DBLP:journals/jair/ArtaleCKZ09} without (ir)reflexivity axioms.}
% %
% This has the effect that no new assertions involving functional roles can be derived, and lowers the computational complexity.

% A \emph{positive concept} $D$ is of the form $A \mid \exists R$ where $A$ is an atomic concept and $R$ is a basic role.
% % Throughout this work, we use $B$, $R$, $M$, $S$, $D$, and $o$ to denote basic concepts, basic roles, complex concepts, complex roles, positive concepts, and individuals, respectively.
% Extending upon the previous notion, a TBox axiom is called \emph{positive} if it is of the form $M \sqsubseteq D$ or $R_1 \sqsubseteq R_2$, where $R_1$, $R_2$ are basic roles.
% Otherwise, it is called \emph{negative}.
We denote by~$\mT^+$ the set of all \emph{positive inclusions} from~$\mT$, \ie inclusions not using~$\neg$ or~$\bot$.
We use $X$ to denote either a basic concept or a basic role, and $\vec{o}$ to denote an object or a pair of objects, respectively.
% The \emph{signature} of \mK, \mA, or \mT, written as $\verb|sig|(\mK)$ (resp. $\verb|sig|(\mA)$ and $\verb|sig|(\mT)$) is the subset of symbols $\NC\cup\NR\cup\NI$ used in it.
For $\tau = X_1\sqcap\dots\sqcap X_k\sqsubseteq X$, we define $\textit{left}{(\tau)}(\vec{o}) := \{ X_1(\vec{o}),\dots,X_k(\vec{o}) \}$.

We assume the reader to be familiar with the semantics and reasoning problems of \DLLite, in particular \emph{consistency} and \emph{entailment} $\models$ \cite{DBLP:journals/jair/ArtaleCKZ09}.
For $\langle\mT,\mA\rangle$, let $cl(\mT)$ be the set of all TBox axioms entailed by~$\mT$,
% \stefan{Maybe mention that $cl(\mT)$ can be exponential, but we never explicitly compute it.}
and $cl_\mT(\mA)$ be the set of all assertions entailed by $\langle\mT,\mA\rangle$.
Two ABoxes $\mA,\mA'$ are \emph{equivalent} \wrt $\mT$ if $cl_\mT(\mA)=cl_\mT(\mA')$.
While $cl(\mT)$ may be exponentially large due to the presence of conjunctions, we never need to compute it explicitly.
Entailment of a single axiom or assertion can be checked in polynomial time \cite{DBLP:journals/jair/ArtaleCKZ09}.

\begin{example}\label{ex:assembly_tbox_abox}
    Let $\mT_\textit{ex}$ (resp.\ $\mA_\textit{ex}$) collect all TBox axioms (resp.\ assertions) from Example~\ref{ex:assembly_problem}.
    %
    % \begin{align*}
        % & \mT_\textit{ex} =  \{ \exists\ex{displayIn}^- \sqsubseteq \ex{HasDisplay},\ \exists \ex{batteryIn}^- \sqsubseteq \ex{HasBattery}, \\
        % & \ex{HasSreen} \sqcap \ex{HasBattery} \sqsubseteq \ex{FullyEquipped},\ \dots \} \\
        % % 
        % & \mA_\textit{ex} = \{ \ex{Phone}(p),\ \ex{bDisplayIn}(s_1,p),\ \ex{displayIn}(s_1,p),\ \dots \} \\
        % 
    Then $cl({\mT_\textit{ex}})$ contains, for example, $\exists\ex{displayIn}^- \sqcap \exists\ex{batteryIn}^- \sqsubseteq \ex{FullyEquipped}$, and $cl_{\mT_\textit{ex}}(\mA_\textit{ex})$ contains $\ex{FullyEquipped}(p)$, $\ex{HasDisplay}(p)$, $\ex{\exists displayIn}(d_1)$,
    % $\ex{bDisplayIn^-}(p,s_1)$, $\exists \ex{bDisplayIn}(s_1)$, $\exists \ex{bDisplayIn^-}(p)$, $\ex{Broken}(s_1)$,
    etc.
    % \end{align*}
\end{example}

\paragraph{Datalog}
% A \emph{term} is either a \emph{constant} or a \emph{variable}. An \emph{atom} has the form $p(\Vec{x})$ where $p$ is an $n$-ary \emph{predicate} and $\Vec{x} = (x_1, \dots, x_n)$ is an $n$-ary tuple of terms. A \emph{fact} is an atom without variables.
A \emph{dataset} is a finite set of ground atoms (\emph{facts}) $X(\vec{o})$ over a finite set $\mathbf{P}$ of predicates of arbitrary arity.
A \emph{Datalog}$^\neg$ \emph{rule} \cite{DBLP:books/aw/AbiteboulHV95} is of the form $p(\Vec{x}) \leftarrow \Phi(\Vec{x}, \Vec{y})$, where the \emph{head} $p(\Vec{x})$ is an atom and the \emph{body} $\Phi(\Vec{x}, \Vec{y})$ is a conjunction of atoms and \emph{negated} atoms $\lnot q(\Vec{x}, \Vec{y})$, such that every variable occurring in the head or in a negated atom also occurs in a positive body atom.
% \stefan{@duy: check if the definition I commented out below is needed}
% Moreover, we write $\Phi^+$/$\Phi^-$ to denote the set of positive and negated atoms appearing in~$\Phi$, respectively.
A finite set of Datalog$^\neg$ rules (\emph{program}) $\mR$ is \emph{stratified} if there is a partition $\mathcal{P}_1, \dots, \mathcal{P}_n$ of the predicates in $\mR$ such that, for each predicate $p_i \in \mathcal{P}_i$ and $p_i(\Vec{x}) \leftarrow \Phi(\Vec{x}, \Vec{y}) \in \mR$, the following hold: 
(1) if $p_j \in \mathcal{P}_j$ appears in an atom in $\Phi(\Vec{x}, \Vec{y})$, then $j \leq i$; and
(2) if $p_j \in \mathcal{P}_j$ appears in a negated atom in $\Phi(\Vec{x}, \Vec{y})$, then $j < i$.
For a dataset~$D$ and a program~$\mR$, we write $\mR, D$ to denote the minimal Herbrand model of $D \cup \mR$, where all variables are implicitly universally quantified.

\section{Prioritized Coherence Update Semantics}\label{subsec:coherence_update_semantics}

In the following, we consider a consistent ontology $\langle\mT,\mA\rangle$ and an \emph{(instance-level) update}~$\mU$: a finite set of \emph{insertions} $\textit{ins}(X(\Vec{o}))$ and \emph{deletions} $\textit{del}(X(\Vec{o}))$, where $X(\Vec{o})$ is an assertion~\cite{DBLP:journals/jair/GiacomoORS21}.
The set of assertions in insertions (resp.\ deletions) in~$\mU$ is denoted~$\mA^\textit{ins}_\mU$ (resp.~$\mA^\textit{del}_\mU$).
For technical reasons, in the following we slightly extend~$\mT$ to~$\mT^*$ by saturating it under the rules
\begin{align*}
    \frac{R_1 \sqsubseteq R_2}{R_1^- \sqsubseteq R_2^-} \ \hspace{1cm}
    \frac{R_1 \sqsubseteq R_2}{\exists R_1 \sqsubseteq \exists R_2},
\end{align*}
which are explained in the supplementary material.

As discussed in the introduction, the presence of concept conjunction means that there can be multiple ways of updating $\mA$ \wrt $\mU$.
To resolve this ambiguity, we assume that we are given a priority ranking on the left-hand side of each concept inclusion $\tau =\bigsqcap_{i=1}^k B_i \sqsubseteq B \in \mT$, in the form of a strict total order~$\prec_\tau$ on $\{B_1,\dots,B_k\}$, which ensures a unique updating result.
Unless stated otherwise, we assume w.l.o.g.\ that $B_1 \prec_\tau B_2 \prec_\tau\dots\prec_\tau B_k$, \ie the domain engineer ranks the conjuncts in increasing priority from left to right.
For any non-empty set $S \subseteq \textit{left}(\tau)(o)$ with $o\in\NI$, we define $\min_\tau(S):=B_j(o)$ such that $B_j$ is the minimal element w.r.t.~$\prec_\tau$ for which $B_j(o) \in S$.
For convenience, we also extend this notation to role inclusions and axioms from $\mT^*\setminus\mT$, in which case the left-hand side always contains only one element, and thus $\prec_\tau$ and $\min_\tau$ are uniquely defined.
When it is clear from the context, we may omit~$\tau$ from the subscripts.

% \stefan{We never define "prioritized coherence update semantics". Below we don't event mention "coherent".}
\begin{definition}\label{def:deletion_abox}
    An ABox $\mA'$ \emph{accomplishes the prioritized coherent update} of $\mK$ with $\mU$ (written $\mA\updatesto \mA'$) if $\mA'$ is a maximal subset of $cl_{\mT^+}(\mA\cup \mA^\textit{ins}_\mU)$ such that
    \begin{enumerate}[label=\upshape{PU{\arabic*}.},ref=\upshape{PU{\arabic*}},leftmargin=*]
        \item $\langle \mT, \mA' \rangle$ is consistent\label{def:deletion_abox:consistency}
        \item for all $\alpha \in \mA^\textit{del}_\mU$, we have $\langle \mT,\mA' \rangle \not\models \alpha$ and for all $\alpha \in \mA^\textit{ins}_\mU$, we have $\langle \mT,\mA' \rangle \models \alpha$\label{def:deletion_abox:cond_a_plus_minus}
        \item for all $\tau = \bigsqcap_{i=1}^k B_i \sqsubseteq B\in\mT^*$ and $o\in\NI$, whenever $\langle \mT^+, \mA \cup \mA^\textit{ins}_\mU \rangle \models \textit{left}(\tau)(o)$ and $\langle \mT, \mA' \rangle \not\models B(o)$, then $\langle \mT, \mA' \rangle \not\models \min_\tau\big(\textit{left}(\tau)(o) \setminus cl_\mT(\mA^\textit{ins}_\mU)\big)$.\label{def:deletion_abox:min_element_deletion}
    \end{enumerate}
\end{definition}
Intuitively, \ref{def:deletion_abox:consistency} and \ref{def:deletion_abox:cond_a_plus_minus} ensure that the operations in~$\mU$ are implemented, while maintaining consistency of the updated ABox~$\mA'$.
Moreover, \ref{def:deletion_abox:min_element_deletion} enforces that $\mA'$ is unique by removing, for each non-entailed $B(o)$ that would be entailed through $\tau$ from $\mA\cup \mA_\mU^\textit{ins}$, the assertion corresponding to the minimal possible element on the left-hand side of~$\tau$.
Assertions from $cl_{\mT}(\mA_\mU^\textit{ins})$ are always entailed due to~\ref{def:deletion_abox:cond_a_plus_minus}, which is why we exclude them before applying~$\min_\tau$.
Nevertheless, the minimum always exists since $\langle\mT,\mA_\mU^\textit{ins}\rangle\models\textit{left}(\tau)(o)$ would imply $\langle\mT,\mA'\rangle\models B(o)$ by~\ref{def:deletion_abox:cond_a_plus_minus}.
 
Since the combined state $\mA\cup \mA_\mU^\textit{ins}$ may be inconsistent with~$\mT$, we only consider its consequences \wrt~$\mT^+$, to avoid entailing everything through inconsistency; otherwise, \ref{def:deletion_abox:min_element_deletion} could result in too many deletions.
Although in principle $\mA_\mU^\textit{ins}$ may also be inconsistent with~$\mT$, we can use $cl_\mT(\mA_\mU^\textit{ins})$ instead of $cl_{\mT^+}(\mA_\mU^\textit{ins})$ since, as we show below, inconsistency of $\langle\mT,\mA_\mU^\textit{ins}\rangle$ implies that no updated state can exist.

 % \duy{Maybe more explanation for \effi--\effiii?}
Definition \ref{def:deletion_abox} implements \effi--\effiii from the introduction: \effi is a direct consequence of \ref{def:deletion_abox:cond_a_plus_minus}, and \effii and \effiii follow from the maximal subset requirement, \ref{def:deletion_abox:consistency}, and \ref{def:deletion_abox:min_element_deletion}.
The coherence update semantics~\cite{DBLP:journals/jair/GiacomoORS21} is a special case for \DLLiteA, and thus only needs~\ref{def:deletion_abox:consistency} and~\ref{def:deletion_abox:cond_a_plus_minus}.
We can show that the following important properties continue to hold for our more expressive semantics.
\begin{restatable}{theorem}{theoremupdateexistence}
\label{thm:conj:update_existence}
    % Let $\mK = \langle \mT, s \rangle$ be an ontology and $\mU$ be an update.
    %
    For an update $\mU$ and an ontology $\langle \mT, \mA \rangle$, an ABox $\mA'$ with $\mA\updatesto \mA'$ exists iff $\langle \mT, \mA^\textit{ins}_\mU \rangle$ is consistent and $\mA^\textit{del}_\mU \cap cl_\mT(\mA^\textit{ins}_\mU) = \emptyset$.
    In this case, $\mU$ is called \emph{compatible} with $\mT$ and $\mA'$ is unique.
\end{restatable}
% If these two conditions are satisfied, then $\mU$ is said to be \emph{compatible} with~$\mT$.
% %
% Since this does not depend on~s, it can be checked statically, \ie given only the TBox, and a compatible update can be applied to any ABox.
%
% We can also show that the result of applying a compatible update under our new semantics is always unique.

% \begin{restatable}{theorem}{theoremuniqueness}
%     \label{lem:conj:uniqueness}
%     % Let $\mK = \langle \mT, s \rangle$ be an ontology and $\mU$ be an update that is compatible with~$\mT$.
%     %
%     If $\mU$ is compatible with~$\mT$, then there is a unique ABox $\mA'$ such that $s\updatesto\mA'$.
% \end{restatable}
% \stefan{I merged the two theorems.}

This shows that our semantics satisfies \emph{uniqueness}.
It also satisfies \emph{syntax independence} for ABoxes, meaning that two equivalent ABoxes yield equivalent results under the same update; this is due to the fact that Definition~\ref{def:deletion_abox} only refers to semantic properties (consistency, entailment) of $\mA$ and $\mA'$.
Strictly speaking, syntax independence does not hold for TBoxes, since the priority rankings are an integral part of the syntax of a TBox; however, if two TBoxes $\mT,\mT'$ entail the same axioms and share all concept inclusions with non-trivial conjunctions, then Definition~\ref{def:deletion_abox} also yields the same results under~$\mT$ and~$\mT'$.
Finally, our semantics has the \emph{minimal change} property, \ie no updated ABox can differ from~$\mA$ in fewer entailments than~$\mA'$ does.
The reason is that $\mA'$ is a maximal subset of $cl_{\mT^+}(\mA\cup \mA_\mU^\textit{ins})$, so we only delete entailments if required by deletion requests or contradictions.

% \ie we retain as much information as possible from the original ontology.
% The minimal change property means that there is no updated ABox that can be obtained from $\mathcal{A}$ by making fewer changes to $\mathcal{A}$ than those required for obtaining $\mathcal{A}'$ (in terms of added or removed entailments). Since $\mathit{cl}_{\mathcal{T}^+}(\mathcal{A}cup\mathcal{A}_{\mathcal{U}}^{ins}})$ contains all entailments required by the original ABox and the insertion requests, its maximal subset $\mathcal{A}'$ (see Definition 1) only removes those entailments that are really required to be removed due to the deletion requests or contradictions (via $\bot$).

\section{The Stratified Datalog$^\neg$ Rewriting $\mRc$}\label{sec:horn_rewriting}

We now present a stratified Datalog$^\neg$ program~$\mRc$ that only depends on~$\mT$ and computes the updated ABox~$\mA'$ for any initial ABox~$\mA$ and compatible update~$\mU$ in polynomial time (see the supplementary material for an example).
%
% The program~$\mRc$ will derive facts of the forms $\ins{X}{\vec{o}}$ and $\del{X}{\vec{o}}$, which encode the actual insertion and deletion operations that have to be executed on~$\mA$ to obtain~$\mA'$.
%
% The full definition of $\mRc$ is in the supplementary material; here we only illustrate some of the rules.
% To compute the updated ABox~$\mA'$ from initial ABox~$\mA$ and compatible update~$\mU$ under PCUS, 
$\mA$ and $\mU$ are encoded into the dataset
$D := \mA \cup \{\insreq{X}{\vec{o}}\mid X(\vec{o})\in\mA_\mU^\textit{ins}\} \cup \{\delreq{X}{\vec{o}}\mid X(\vec{o})\in\mA_\mU^\textit{del}\}$,
where $\insreq{X}{}$ and $\delreq{X}{}$ are special predicates that encode~$\mA_\mU^\textit{ins}$ and~$\mA_\mU^\textit{del}$, respectively.
As output, $\mRc$ computes facts of the forms $\ins{X}{\vec{o}}$ and $\del{X}{\vec{o}}$, which encode the actual insertion and deletion operations that have to be executed on~$\mA$ to obtain the updated ABox.
The program consists of three strata.

% \stefan{I removed all mentions of the rules A1, A2 etc. below}
\paragraph{Stratum 1.} In the first layer, we derive facts for the auxiliary predicates
% $\inA{}{}$,
$\inAadd{X}{}$ and $\inAorAadd{X}{}$, which represent the assertions in 
% $cl_\mT( s)$,
$cl_{\mT^+}(\mA_\mU^\textit{ins})$ and $cl_{\mT^+}(\mA\cup\mA_\mU^\textit{ins})$, respectively.
We use $\mT^+$ here also for $\mA_\mU^\textit{ins}$, since at this point $\mA_\mU^\textit{ins}$ could still be inconsistent.
First, we initialize the predicates with the assertions in $\mA_\mU^\textit{ins}$ and $\mA\cup\mA_\mU^\textit{ins}$, for each \emph{positive} concept or role~$X$ over the atomic symbols in~$\mT$:
\begin{align}
    \label{rule:conj:in_a}
    % \inA{X}{\Vec{Y}},\ 
    \inAorAadd{X}{\Vec{Y}} & \leftarrow X(\Vec{Y}) \\
    \label{rule:conj:in_a_add}
    \inAadd{X}{\Vec{Y}}, \inAorAadd{X}{\Vec{Y}} & \leftarrow \insreq{X}{\Vec{Y}}
\end{align}
Here, we summarize two rules into one by writing two head atoms, and \smash{$\Vec{Y}$} is a vector matching the arity of~$X$.
For each basic role $R$ and for each $\pred{}{} \in \{ \inAadd{}{},
% \inA{}{},
\inAorAadd{}{} \}$, we propagate assertions over inverse roles and existential restrictions:
\begin{align}
    \label{rule:conj:aux_role_propagate}
    \pred{\exists R}{Y_1}, \pred{R^-}{Y_2,Y_1} & \leftarrow \pred{R}{Y_1,Y_2} 
\end{align}
%
% \begin{align}
%     \label{rule:conj:in_a_for_restrict_R}
%     \inA{R}{Y_1,o^*} & \leftarrow{} \inAorAadd{\exists R}{Y_1} , \lnot \ostar{\exists R}{Y_1} \\
%     \label{rule:conj:in_a_or_add_for_restrict_R}
%     \inAorAadd{R}{Y_1,o^*} & \leftarrow{} \inA{R}{Y_1, o^*}
% \end{align}
%
Similarly, we propagate assertions along all concept and role inclusions $\bigsqcap_{i=1}^k X_i \sqsubseteq X \in \mT^*$:
\begin{align}\label{rule:conj:basic_propagate}
    \pred{X}{\Vec{Y}} \leftarrow \pred{X_1}{\Vec{Y}},\dots,\pred{X_k}{\Vec{Y}}
\end{align}
% The last rule also covers the case where $X$ is a basic role, in which case $k$ must be~$1$.
%
% Since we only consider~$\mT^+$ here, we do not need to encode Rule~A1.
% %
% However, for $\inAadd{}{}$, A1 is implicitly implemented in Rule~\eqref{rule:conj:rule_functional_incompatible_update} below.

\paragraph{Stratum 2.} We now derive facts $\delclosure{X}{\vec{o}}$, representing assertions from $cl_{\mT^+}(\mA\cup\mA_\mU^\textit{ins})$ that have to be deleted to satisfy \ref{def:deletion_abox:consistency}--\ref{def:deletion_abox:min_element_deletion}, \ie for which $\langle\mT,\mA'\rangle\not\models X(\vec{o})$ should hold.
The first rule initializes these facts with $\mA_\mU^\textit{del}$ (see \ref{def:deletion_abox:cond_a_plus_minus}):
\begin{align}
    \label{rule:conj:fund_del_x_request}
    \delclosure{X}{\Vec{Y}} & \leftarrow \delreq{X}{\Vec{Y}}
\end{align}
$\delclosure{}{}$ is propagated in the opposite direction, since it encodes \emph{non}-entailment.
Moreover, we only delete role assertions if they are actually present in $cl_{\mT^+}(\mA\cup\mA_\mU^\textit{ins})$:
\begin{align}
    \label{rule:conj:del_p_minus}
    \delclosure{R^-}{Y_2,Y_1} \leftarrow{} & \delclosure{R}{Y_1,Y_2} \\
    \delclosure{R}{Y_1,Y_2} \leftarrow{} & \inAorAadd{R}{Y_1,Y_2} ,{} \notag
    \\ \label{rule:conj:del_exists_r_to_r} & \delclosure{\exists R}{Y_1}
\end{align}
For $\funct R \in \mT^*$, we delete existing role assertions if they contradict new assertions from~$\mA_\mU^\textit{ins}$ (see \ref{def:deletion_abox:consistency}).
We check for them via $\inAorAadd{R}{}$, since assertions $R(o, o'')$ and $R^-(o'', o)$ , which are the same, might occur in $\mA$.
% We also detect consistency violations due to conflicting assertions on~$R$ in~$\mA_\mU^\textit{ins}$.
%
Additionally, the $0$-ary predicate $\incompatibleupdate$ encodes the violation of the conditions from Theorem~\ref{thm:conj:update_existence}:
% \stefan{I reformulated this sentence, because "compatible" is not defined}
\begin{align}
    \delclosure{R}{Y_1,Y_3} \leftarrow{} & \inAadd{R}{Y_1,Y_2} ,{} \notag \\
    & \inAorAadd{R}{Y_1,Y_3} , Y_2 \neq Y_3 \label{rule:conj:functional_deletion} \\
    \incompatibleupdate \leftarrow{} & \inAadd{R}{Y_1,Y_2} ,{} \notag \\
    & \inAadd{R}{Y_1,Y_3} , Y_2 \neq Y_3 \label{rule:conj:rule_functional_incompatible_update}
\end{align}
% 
% \duy{Disjoint role can only come from $\mT$!}
Similarly, for role disjointness axioms $R \sqsubseteq \lnot R' \in \mT^*$, we delete conflicting assertions and detect inconsistent insertion requests.
Since role inclusions might entail new role assertions, we check for entailment via $\inAorAadd{}{}$:
\begin{align}
    \delclosure{R'}{Y_1,Y_2} \leftarrow{} & \inAadd{R}{Y_1,Y_2} ,{} \notag\\
    & \inAorAadd{R'}{Y_1,Y_2} \label{rule:conj:disjoint_role_deletion_1} \\
    \delclosure{R}{Y_1,Y_2} \leftarrow{} & \inAadd{R'}{Y_1,Y_2} ,{} \notag \\
    & \inAorAadd{R}{Y_1,Y_2} \label{rule:conj:disjoint_role_deletion_2} \\
    \incompatibleupdate \leftarrow{} & \inAadd{R}{Y_1,Y_2} ,{} \notag \\
    & \inAadd{R'}{Y_1,Y_2} \label{rule:conj:disjoint_role_incompatible_update}
\end{align}

The following rules deal with the semantics of inclusions for \ref{def:deletion_abox:min_element_deletion}.
For each $\tau = \smash{\bigsqcap_{i=1}^k} X_i \sqsubseteq X \in \mT^*$ and each $i \in \{1, \dots, k\}$, we use $\mininc{X_i}{\tau}{}$ to check whether $X_i(\vec{o})$ is the least preferred assertion that can be deleted, \ie is not included in $cl_\mT(\mA_\mU^\textit{ins})$ (recall that $X_1\prec_\tau\dots\prec_\tau X_k$):
\begin{align}
    \mininc{X_i}{\tau}{\Vec{Y}} \leftarrow{} & \inAadd{X_1}{\Vec{Y}} , \dots ,
     \inAadd{X_{i-1}}{\Vec{Y}} , \notag \\ & \lnot \inAadd{X_{i}}{\smash{\Vec{Y}}} , \notag \\ & \inAorAadd{X_i}{\smash{\Vec{Y}}} \label{rule:conj:mininc} \\
    \delclosure{X_i}{\Vec{Y}} \leftarrow{} & \delclosure{X}{\Vec{Y}} , \mininc{X_i}{\tau}{\Vec{Y}} ,{} \notag \\
    & \inAorAadd{X_{i+1}}{\smash{\Vec{Y}}} , \dots ,{} \notag \\ 
    & \inAorAadd{X_k}{\smash{\Vec{Y}}} \label{rule:conj:del_with_preference_positive}
\end{align}
In the special case where $X=\bot$, for \ref{def:deletion_abox:consistency} we want that $\langle\mT,\mA'\rangle\not\models\bot(o)$ holds for all $o\in\NI$. Thus, we consider $\delclosure{\bot}{o}$ to be true for all $o$, and simply omit $\delclosure{\bot}{\vec{Y}}$ from the body of Rule~\eqref{rule:conj:del_with_preference_positive}.
% \duy{For $B \neq \bot$, Rule \eqref{rule:conj:incompatible_update_bot} is redundant since $\inAadd{X}{\Vec{o}}$ is derived and taken care of by Rule \eqref{rule:conj:incompatibleupdate}. It is removable if we assume $\delreq{\bot}{o}$ for all $o \in \NI$ and allows $ACl{\bot}{o}$ to be derived.}
% \stefan{Yes, but this way I think the rules are easier to present. In the implementation, of course you can omit the redundant rules.}
Moreover, we use $\incompatibleupdate$ to signal when the set $\min_\tau\big(\textit{left}(\tau)(o)\setminus cl_\mT(\mA_\mU^\textit{ins})\big)$ is empty (see \ref{def:deletion_abox:min_element_deletion} and Theorem~\ref{thm:conj:update_existence}):
\begin{align}
    \incompatibleupdate \leftarrow{} & \delclosure{X}{\Vec{Y}} , {} \notag \\
    & \inAadd{X_1}{\smash{\Vec{Y}}} , \dots , \inAadd{X_k}{\smash{\Vec{Y}}} \label{rule:conj:incompatible_update_bot}
\end{align}
We also need to detect all direct violations of Theorem~\ref{thm:conj:update_existence}:
\begin{align}
    \incompatibleupdate \leftarrow{} & \implicit{X}{\Vec{Y}} , \delreq{X}{\Vec{Y}}
    \label{rule:conj:incompatibleupdate}
\end{align}
% For each $R' \sqsubseteq \lnot R \in \mT^*$ where $R$, $R'$ are basic roles:
% \begin{align}
%     \label{rule:conj:implicit_a_del_b}
%     \delclosure{R'}{\Vec{Y}} & \leftarrow \inAadd{R}{\Vec{Y}}
%     % 
%     % \label{rule:conj:implicit_b_del_a}
%     % \delclosure{R}{\Vec{Y}} & \leftarrow \inAadd{R'}{\Vec{Y}}
% \end{align}
Finally, if an assertion from the original ABox~\mA cannot be entailed by~$\langle\mT,\mA'\rangle$ anymore, it needs to be deleted:
\begin{align}
    \label{rule:conj:fund_del_x_closure}
    \del{X}{\Vec{Y}} & \leftarrow X(\Vec{Y}) ,\ \delclosure{X}{\Vec{Y}} 
\end{align}

\paragraph{Stratum 3.} Since we want to keep as many assertions from $cl_{\mT^+}(\mA\cup\mA_\mU^\textit{ins})$ as possible, we may need to add new assertions into~$\mA'$ that are not entailed after removing all assertions according to $\delclosure{}{}$, but are not themselves prevented from being entailed.
This is implemented by the predicates $\insclosure{X}{}$. 
For example, consider the ABox $\mA=\{A(a)\}$, TBox $\mT=\{A\sqsubseteq A_1,\ A\sqsubseteq A_2\}$, and update $\mU=\{\textit{del}(A_1(a))\}$.
Then $A(a)$ has to be deleted from~\mA, but $A_2(a)\in cl_{\mT^+}(\mA\cup\mA_\mU^\textit{ins})$ should be kept, since otherwise the result is not maximal.
Hence, we also need to add $A_2(a)$ to the updated ABox~$\mA'$.

For each $\tau =\bigsqcap_{i=1}^{k} X_i \sqsubseteq X \in \mT^*$, the auxiliary predicate $\preins{\tau}{}$ first determines whether we can add the entailed assertion $X(\vec{o})$, \ie it is not required to be deleted.
\begin{align}
    \preins{\tau}{\Vec{Y}} \leftarrow{} & \inAorAadd{X_1}{\Vec{Y}} , \dots , \inAorAadd{X_k}{\Vec{Y}} ,{} \notag \\ 
    & \lnot \delclosure{X}{\smash{\Vec{Y}}} \label{rule:conj:pre_ins_closure}
\end{align}
Then, we can trigger the insertion of $X(\vec{o})$ if one of the assertions $X_i(\vec{o})$, $1\le i\le k$, is deleted:
\begin{align}
    \label{rule:conj:ins_closure_with_pref}
    \insclosure{X}{\Vec{Y}} \leftarrow{} & \delclosure{X_i}{\Vec{Y}} ,\ \preins{\tau}{\Vec{Y}}
\end{align}
We also need a similar rule for existential restrictions:
% corresponding to~A4. For~A3, however, it does not make sense to add the entailed assertion $R^-(o',o)$ if $R(o,o')$ is deleted, because these assertions are semantically equivalent.
\begin{align}
    \insclosure{\exists R}{Y_1} \leftarrow{} & \delclosure{R}{Y_1,Y_2} , \inAorAadd{R}{Y_1,Y_2} ,{} \notag \\
    & \lnot \delclosure{\exists R}{Y_1} \label{rule:conj:pre_ins_closure_for_role} 
    % 
    % \label{rule:conj:ins_closure_p_minus}
    % \insclosure{R^{-}}{Y_2,Y_1} \leftarrow{} & \insclosure{R}{Y_1,Y_2}
\end{align}
Similarly to Rule~\eqref{rule:conj:fund_del_x_closure}, we can then add all of these assertions (as well as the ones from~$\mA_\mU^\textit{ins}$) to the updated ABox, if they are not already in~$\mA$:
\begin{align}
    \label{rule:conj:ins_x_closure_2}
    \ins{X}{\Vec{Y}} & \leftarrow \lnot X(\Vec{Y}) , \insclosure{X}{\Vec{Y}} \\
    \label{rule:conj:ins_x_request}
    \ins{X}{\Vec{Y}} & \leftarrow \lnot X(\Vec{Y}) , \insreq{X}{\Vec{Y}}
\end{align}
In this construction, it is important to consider assertions over basic concepts, and not just atomic concepts.
If in the last example we use the TBox $\mT=\{A\sqsubseteq A_1,\ A\sqsubseteq\exists R,\ \exists R\sqsubseteq A_2\}$, then we need to add the assertion $\exists R(a)$ to keep as much information from $cl_\mT(\mA\cup\mA_\mU^\textit{ins})$ as possible.

\begin{restatable}{theorem}{theoremupdateresult}
\label{theo:conj:update_result}
    If $D$ is the dataset constructed from $\mA$ and $\mU$, then
    $\mRc, D \not\models \incompatibleupdate$ iff $\mU$ is compatible with $\mT$.
    If this is the case and $\mA \updatesto \mA'$, then $\mA'$ is
    equivalent to the ABox constructed from~$\mA$ according to the $\ins{}{}$ and $\del{}{}$ facts entailed by $\mRc, D$.
    % where $\mA^*$ is 
    % .
\end{restatable}
% \duy{I added the other direction and changed $\mA'$. Can you check?}

Since all rules in $\mRc$ contain at most $3$ variables, the program can be evaluated over~$D$ in polynomial time~\cite{DBLP:books/aw/AbiteboulHV95}, and thus the updated ABox~$\mA'$ can also be computed in polynomial time (up to equivalence).
%
% Statically checking whether $\mU$ is compatible with~$\mT$ (regardless of~$ s$) can also be done using~$\mRc$ by considering $ s=\emptyset$ and checking whether $\mRc,D\models\incompatibleupdate$, for which all rules for the predicates with the prefixes $\inAorAadd{}{}$, $\del{}{}$, $\preins{}{}$, $\insclosure{}{}$, and $\ins{}{}$ can be omitted.

\section{Prioritized Planning Semantics for \DLLitehornHF}
Since query answering is employed to evaluate action preconditions and conditional effects in our planning formalism, we briefly recall \emph{extended conjunctive queries} (\emph{ECQs}) \cite{DBLP:conf/ijcai/CalvaneseGLLR07a}.
A \emph{conjunctive query (CQ)} is a formula $\exists \Vec{y}.\Phi(\Vec{x}, \Vec{y})$ with a conjunction $\Phi$ of atoms of the form $A(x)$ or $P(x,y)$, where $A$ is an atomic concept and $P$ an atomic role.
A \emph{union of CQs (UCQ)} is a disjunction of CQs with the same free variables.
Given a KB $\langle\mT,\mA\rangle$, a UCQ $q(\vec{x})$, and a substitution~$\theta\colon\vec{x}\to\NI$,
the \emph{UCQ answering} problem is to decide whether $\langle\mT,\mA\rangle$ entails the ground UCQ $\theta(q(\vec{x}))$, which we denote as $\mA, \mT, \theta \models q(\vec{x})$.

\emph{States} are defined exactly as datasets for Datalog, \ie finite sets of facts of arbitrary arity.
% Moreover, since reasoning in \DLLite considers only unary and binary atoms in a state, we use state $s$ instead of ABox $\mA$ below.
Further, we denote by $\NI(s)$ the constants occurring in~$s$.
\citeauthor{DBLP:conf/ijcai/CalvaneseGLLR07a}~(\citeyear{DBLP:conf/ijcai/CalvaneseGLLR07a}) introduced ECQs to combine open- and closed-world reasoning.
An ECQ $Q$ is constructed as follows:
\[ Q \coloneqq p(\Vec{x}) \ |\ [q(\vec{x})] \ |\ \lnot Q \ |\ Q_1 \land Q_2 \ |\ \exists y.\,Q \,, \]
where $p$ is a predicate (of any arity) and $q(\vec{x})$ is a UCQ.
Intuitively, $[q(\vec{x})]$ denotes the evaluation of~$q(\vec{x})$ w.r.t.\ a KB $\langle\mathcal{T},s\rangle$, whereas $q(\vec{x})$ (without brackets $[\cdot]$) is evaluated directly over the state~$s$ (ignoring~\mT):
\begin{align*}
    &s, \mT, \theta \models p(\Vec{x}) & \ \text{iff} & \ s \models p(\theta(\Vec{x}))\\
    &s, \mT, \theta \models [q(\vec{x})] & \ \text{iff} & \ s,\mT,\theta \models q(\vec{x})\\
    &s, \mT, \theta \models \lnot Q & \ \text{iff} & \ s,\mT,\theta \not\models Q\\
    &s, \mT, \theta \models Q_1 \land Q_2 & \text{iff} & \ s,\mT,\theta \models Q_1\ \text{and} \ s,\mT,\theta \models Q_2 \\
    &s, \mT, \theta \models \exists y.Q  & \text{iff} & \ \exists d \in \NI(s).\; s,\mT, \theta[y \rightarrow d] \models Q
\end{align*}

Except for $[q(\vec{x})]$, this is the standard (closed-world) evaluation of FO-formulas in~$s$, and we define $\lor$ and $\forall$ as usual.

\begin{example}\label{ex:assembly_goal}
  We slightly extend the goal from Example~\ref{ex:assembly_problem} to
  \begin{align*}
    & \forall x.\lnot \ex{Phone}(x) \!\lor\! \big([\ex{FullyEquipped}(x)] \!\land\! \lnot [\ex{Inoperable}(x)] \land \\
    & \ex{Inspected}(x) \land (\lnot [\ex{Warranty}(x)] \!\lor\! [\ex{WarrantyClaim}(x)])\big) \,,
  \end{align*}
  \ie all phones are repaired and all warranties are claimed.
\end{example}

To lift PCUS to action sequences, we follow the approach of \citet{DBLP:conf/ijcai/CalvaneseMPS16,DBLP:conf/kr/BorgwardtNR25} and extend PDDL with a \DLLitehornHF ontology, generalize action conditions to ECQs, and use the PCUS for effects.
% 
% This enables a compilation into PDDL with derived predicates, via our rewriting~$\mRc$ in combination with known ECQ rewriting techniques.

Our formalism is called \emph{prioritized coherent explicit-input knowledge and action bases (pceKABs)}.
A \emph{pceKAB domain description} is a tuple $(\mathbf{P}, \mathbf{A}, \mathcal{T})$, where $\mathbf{P}$ is a finite set of predicates; $\mathbf{A}$ a finite set of actions of the form $(\Vec{x}, \texttt{pre}, \texttt{eff})$ consisting of parameters, a precondition, and a finite set of effects; and $\mathcal{T}$ a TBox over the unary and binary predicates in $\mathbf{P}$.
The precondition is an ECQ over~$\vec{x}$, and a (conditional) effect is a tuple $(\Vec{y}, \texttt{cond}, \texttt{add}, \texttt{del})$.
Here, $\Vec{y}$ are additional variables, \texttt{cond} is an ECQ over $\Vec{x} \cup \Vec{y}$, and \texttt{add} and \texttt{del} are finite sets of atoms and negated atoms over $\Vec{x} \cup \Vec{y}$, respectively.
Intuitively, an effect inserts and removes facts into/from a state $s$ according to $\theta(\texttt{add})$ and $\theta(\texttt{del})$ whenever $s, \mT, \theta \models \texttt{cond}$.
A \emph{(state-bounded) pceKAB task} is a tuple $(\Delta, \mathcal{O}, \mathcal{I}, \mG)$, where $\Delta$ is a pceKAB domain description, $\mO$ is a finite set of constants, the initial state $\mathcal{I}$ is consistent with $\mathcal{T}$ and satisfies $\mathcal{I}=cl_\mT(\mathcal{I})$, and the goal $\mG$ is an ECQ without free variables.

% As usual, we assume that all pceKABs are \emph{state-bounded}, \ie there is a bound $b\in\mathbb{N}$ s.t.\ any state reachable from  $\mI$ contains at most $b$ objects, to obtain manageable state transition systems \cite{DBLP:conf/aiia/CalvaneseGMP13,DBLP:conf/atal/GiacomoLPV14,DBLP:conf/aaai/Borgwardt0KKNS22}.
% For simplicity, we can then assume that $\mO = \mO_{0}$ and denote both as $\mO$.
% \stefan{To save space, we could already build this assumption into the definition (only introduce bounded pceKABs).}
% \duy{I think we have enough space for this. I tried defining it directly, but it became too long and hard to read.}

\begin{example}\label{ex:assembly_action_in_pcekab}
    Let $\Delta_\textit{ex}$ be the pceKAB domain defined from the predicates $\mathbf{P}_\textit{ex}$ and the TBox $\mT_\textit{ex}$ from Example~\ref{ex:assembly_tbox_abox}, and the set of actions $\mathbf{A}_\textit{ex}$ consisting of $\ex{inspectD}$ and $\ex{replaceD}$.
    % The $\ex{installDisplay}$ action has the parameters~$(y,x)$, precondition $\ex{Phone}(x) \land \ex{Display}(y) \land \lnot [\exists \ex{displayIn}(y)] \land \lnot [\ex{Broken}(y)]$, and effect $((),\ \top,\ \{ \ex{displayIn}(x,y) \} ,\ \emptyset)$.
    The $\ex{inspectD}$ action has the parameters $(x,y)$, precondition $\ex{Phone}(x) \land \ex{Display}(y) \land \lnot \ex{Inspected}(x) \land \ex{displayIn}(y,x)$, and effects $((),\ \ex{PanelFailure}(y),\ \{ \ex{bDisplayIn}(y,x) \} ,\ \emptyset)$ and $((),\ \top,\ \{ \ex{Inspected}(x) \} ,\ \emptyset)$.
    % \stefan{This doesn't make sense. There is no condition that checks whether $y$ is actually broken (\eg $\ex{PanelFailure}(y)$).}
    % \stefan{Also, $x$ should be marked as Inspected (see Example 2).}
    % The parameters, precondition, and effects of $\ex{uninstall}$ are $x$, $\ex{Phone}(x) \land [\ex{Inoperable}(x)] \land \ex{Display}(z) \land \lnot [ \exists \ex{displayIn}(z)] \land \lnot [\ex{Broken}(z)]$, and $((),\ \top,\ \{ \ex{Inoperable}(x) \} ,\ \emptyset)$, respectively.
    Similarly, the parameters, precondition, and effects of $\ex{replaceD}$ are $(x,z)$, $\ex{Phone}(x) \land [\ex{Inoperable}(x)] \land \ex{Display}(z) \land \lnot [ \exists \ex{displayIn}(z)] \land \lnot [\ex{Broken}(z)]$, and $((),\ \top,\ \emptyset ,\ \{ \lnot \ex{Inoperable}(x) \})$ and $((),\ \top,\ \{ \ex{displayIn}(z,x) \} ,\ \emptyset)$, respectively.
    % \stefan{In Example 2, you used $z$ instead of $y$.}
    The pceKAB task $\mE_\textit{ex} = (\Delta_\textit{ex}, \mO_\textit{ex}, \mA_\textit{ex}, \mG_\textit{ex})$ has the initial state~$cl_{\mT}(\mA_\textit{ex})$, the constants $\mO_\textit{ex}$ from~$\mA_\textit{ex}$, and the goal $\mG_\textit{ex}$ from Example~\ref{ex:assembly_goal}.
    % \duy{I changed the initial state to the closure above!}
\end{example}

Applying an assignment $\theta\colon\vec{x}\to\mathcal{O}$ to $a = (\Vec{x}, \texttt{pre}, \texttt{eff})$ yields a \emph{ground} action $\theta(a)$ without variables.
% For a ground action, we omit $\Vec{x}$ and write $(\texttt{pre}, \texttt{eff})$. 
%
Given a ground action $a=(\texttt{pre},\texttt{eff})$ and state $s$ with $s,\mathcal{T}\models\texttt{pre}$, the \emph{associated update}~$\mU_a$ contains $ins(\alpha)$ ($del(\beta)$) for each $\alpha\in\theta(\texttt{add})$ ($\lnot\beta\in\theta(\texttt{del})$), where $(\Vec{y},\texttt{cond}, \texttt{add}, \texttt{del}) \in \texttt{eff}$ and $\theta\colon\vec{y}\to\mathcal{O}$ with $s, \mathcal{T}, \theta \models \texttt{cond}$.
Then, $a$ is \emph{applicable} in~$s$ if $\mU_a$ is compatible with~\mT,
% \stefan{"compatible" is not defined in the paper} 
% \duy{Is there anything to be done here?}
% \stefan{Yes, either define compatible or reformulate the sentence to refer to Theorem 1.}
and \emph{applying}~$a$ yields the state $s \llbracket a \rrbracket^{\prec,\mT}$ with $s \xrightarrow{\smash{\prec, \mT}}_{\mU_a} s \llbracket a \rrbracket^{\prec,\mT}$ (cf.\ Definition~\ref{def:deletion_abox}).
A sequence of ground actions $\Pi = a_1, \dots, a_n$ yields states 
$s$, $s\llbracket a_1 \rrbracket^{\prec,\mT}$, $s\llbracket a_1, a_2 \rrbracket^{\prec, \mT}, \dots, s \llbracket a_1, \dots, a_n \rrbracket^{\prec, \mT}$
if each $a_i$ is applicable in the preceding state.
% ,in which case $\Pi$ is called \emph{applicable in $s$}.
A \emph{prioritized coherence plan} is such a sequence~$\Pi$ for which $\mI\llbracket \Pi \rrbracket^{\prec, \mT}, \mT \models \mathcal{G}$.
When it is clear from the context, we omit the superscript ${}^{\prec,\mT}$.

Due to the maximality condition in Definition~\ref{def:deletion_abox}, every sequence~$\Pi$ yields \emph{saturated} states~$s=cl_\mT(s)$,
% \duy{Maybe I am wrong but this doesn't look right...}
%
over which ECQ atoms $p(\vec{x})$ are evaluated exactly as $[p(\vec{x})]$.
However, this is not the case in Theorem~\ref{theo:conj:update_result}, which only produces an equivalent state.
To use the Datalog$^\neg$ rewriting, we thus assume in the following that no atoms $p(\vec{x})$ without brackets appear in ECQs.\footnote{UCQs can only contain unary and binary predicates, but other predicates cannot occur in~\mT, and thus are not affected anyway.} %if $p$ does not occur in~$\mT$, then it is not affected by~$\mT$ anyway.}
Since states are saturated, this assumption is without loss of generality.
Since the PCUS is syntax independent, moreover, using the Datalog$^\neg$ rewriting yields a state equivalent to $\mathcal{I}\llbracket\Pi\rrbracket$ for any~$\Pi$.
To make all states behave consistently, we also require $\mathcal{I}$ to be saturated.
This is not without loss of generality, but it reflects the intuition that all facts are evaluated w.r.t.~the background knowledge in~\mT.

To compile pceKABs into classical planning, we use PDDL~2.1 \cite{DBLP:journals/jair/FoxL03} with derived predicates, which can be seen as a variant of pceKABs that uses FO-formulas instead of ECQs and replaces $\mT$ with a finite set of stratified FO-rules $\mR$ that infer so-called \emph{derived predicates}.

Following \citeauthor{DBLP:conf/kr/BorgwardtNR25} (\citeyear{DBLP:conf/kr/BorgwardtNR25}), we define a \emph{compilation scheme} $F$ that translates any pceKAB task $\mE = (\Delta, \mO, \mI, \mG)$ into a PDDL task $F(\mE) \coloneqq (f_{\delta}(\Delta), \mO \cup \Delta, f_i(\mO, \mI), f_g(\mO,\mG))$
% \stefan{If we don't change the objects in our compilation, we can remove $f_o(\Delta)$ here to simplify this.}
s.t.\ a prioritized coherence plan for $\mE$ exists iff a plan for $F(\mE)$ exists.
The translation is polynomial in the size of $\mE$, and a prioritized coherence plan $\Pi$ of $\mE$ corresponds to a plan $\Pi'$ of $F(\mE)$ with twice the length of~$\Pi$.

% \duy{Link definition 2 to theorem 3 in Appendix!}
\begin{restatable}{theorem}{theoremcompilation}
    \label{theo:polynomial_compilation}
    There is a polynomial compilation scheme from pceKABs to PDDL that preserves plan size linearly.
\end{restatable}

The complete definition of the compilation and proofs are provided in the supplementary material.

\begin{example}\label{ex:compilation}
    % \duy{@sb: Can you check below?}
    We compile $\mE_\textit{ex}$ to the PDDL task $\mE'_\textit{ex}$, which uses the program $\mR'_\mT$
    % \stefan{We need to say which rewriting for \DLLitehornHF is used!} 
    \cite[Theorem 2]{DBLP:conf/aaai/Borgwardt0KKNS22}{} for ECQ answering
    % \duy{It's a AAAI paper, so section only has name. I added the definition number, is this OK?}
    % \footnote{This is actually a modified version of the program that ignores $\bot$, which is instead handled by $\incompatibleupdate$.}
    and $\mRc$ for the PCUS.
    % For $\ex{install}$, the compilation replaces the precondition with $\ex{Display}(x) \land \lnot \exists \ex{displayIn'}(x) \land \ex{Broken'}(x) \land \lnot \updating$, where $\exists \ex{displayIn'}$ and $\ex{Broken'}$ are fresh predicates used to evaluate $[\exists \ex{displayIn}(x)]$ and $[\ex{Broken}(x)]$ via~$\mR'_\mT$.
    % The effect is transformed into $((),\ \top,\ \{ \insreq{\ex{displayIn}}{x,y} \} ,\ \emptyset)$ to represent an insert request in the PCUS. 
    For $\ex{inspectD}$, the compilation replaces the precondition with $\ex{Phone}(x) \land \ex{Display}(y) \land \lnot \ex{Inspected}(x) \land \ex{displayIn}(y,x) \land \lnot \updating$, and the effects with 
    $((),\ \ex{PanelFailure}(y),\ \{ \insreq{\ex{bDisplayIn}}{y,x} \} ,\ \emptyset)$ and 
    $((), \top, \{ \insreq{\ex{Inspected}}{x} \}, \emptyset)$ 
    to represent insert requests in PCUS.
    Analogously, $\ex{replaceD}$ has the precondition $\ex{Phone}(x) \land \ex{Inoperable'}(x) \land \ex{Display}(z) \land \lnot \exists \ex{displayIn'}(z) \land \lnot \ex{Broken'}(z) \land \lnot \updating$ where $\ex{Inoperable'}$, $\exists \ex{displayIn'}$, and $\ex{Broken'}$ are fresh predicates used to evaluate $[\ex{Inoperable}(x)]$, $[\exists \ex{displayIn}(z)]$, and $[\ex{Broken}(z)]$ via~$\mR'_\mT$.
    The effects become $((),\ \top,\ \{ \delreq{\ex{Inoperable}}{x} \} ,\ \emptyset)$ and $((),\ \top,\ \{ \insreq{\ex{displayIn}}{z,x} \} ,\ \emptyset)$.
    % Similarly, $\ex{uninstall}$ has the precondition $\ex{Phone}(x) \land \ex{Inoperable'}(x) \land \lnot \updating$ and effect $((),\ \top,\ \{ \delreq{\ex{Inoperable}}{x} \} ,\ \emptyset)$.
    % Similarly, $\ex{inspectD}$ has the precondition $\ex{Phone}(x) \land \ex{Display}(y) \land \lnot \updating$ and effect $((),\ \top,\ \{ \insreq{\ex{bDisplayIn}}{y,x} \} ,\ \emptyset)$.
    Additionally, these actions contain the effect $((),\ \top,\ \{ \updating \} ,\ \emptyset)$, which disallow any subsequent translated action in the plan.
    
    A plan of $\mE'_\textit{ex}$ always starts with the \emph{planning phase}, \ie selecting a translated (ground) action to apply to the state.
    % In our example, $\ex{uninstall}$ is the only applicable action in $\mA_\textit{ex}$, which adds $\delreq{\ex{Inoperable}}{p}$.
    In our example, $\ex{inspectD}$ is the only applicable action in $\mA_\textit{ex}$, and adds $\insreq{\ex{bDisplayIn}}{d_1,p}$ and $\insreq{\ex{Inspected}}{p}$.
    Afterwards, we enter the \emph{updating phase}, which is guarded by the $0$-ary predicate $\updating$.
    % As seen in Example~\ref{ex:assembly_datalog_program}, we then derive the facts $\del{\ex{bDisplayIn}}{d_1,p}$ and $\ins{\ex{WarrantyClaim}}{p}$ via $\mRc$.
    By construction of $\mRc$ for Example \ref{ex:assembly_problem}, whose details are in the supplementary material, we then derive the facts $\ins{\ex{bDisplayIn}}{d_1,p}$ via $\mRc$.
    
    We add and remove the corresponding facts from the state via the action $\ex{update}$ with the precondition $\updating \land \lnot \incompatibleupdate$.
    For $\ex{bDisplayIn}$, the action has the effects
    \begin{align*}
        & ((x,y), \ins{\ex{bDisplayIn}}{x,y}, \{ \ex{bDisplayIn}(x,y) \}, \emptyset) \\
        & ((x,y), \del{\ex{bDisplayIn}}{x,y}, \emptyset, \{ \lnot \ex{bDisplayIn}(x,y) \}) \\
        & ((x,y), \delreq{\ex{bDisplayIn}}{x,y}, \emptyset, \{ \lnot \delreq{\ex{bDisplayIn}}{x,y} \}) \\
        & ((x,y), \insreq{\ex{bDisplayIn}}{x,y}, \emptyset, \{ \lnot \insreq{\ex{bDisplayIn}}{x,y} \}) 
    \end{align*}
    and similar effects for all other predicates.
    The action $\ex{update}$ also contains the effect $((), \top, \emptyset, \{ \lnot \updating \})$, which removes $\updating$ from the state, thereby returning to the planning phase.
    The goal of $\mE'_\textit{ex}$ is $\lnot \updating \land \mG'_\textit{ex}$, where $\mG_\textit{ex}$ is translated similarly to the preconditions.
    A goal state is reached after the subsequent applications of $\ex{replaceD}$, which derives $\del{\ex{bDisplayIn}}{d_1,p}$ and $\ins{\ex{WarrantyClaim}}{p}$ via $\mRc$, and $\ex{updating}$, which then removes $\ex{bDisplayIn}(d_1,p)$ and inserts $\ex{WarrantyClaim}(p)$.
    % as seen in Example~\ref{ex:assembly_datalog_program}.
\end{example}
% 

% We address the \emph{prioritized coherence plan existence} problem, which decides the following:
% Given a pceKAB task~$\mE$, is there a prioritized coherence plan~$\Pi'$ for~$\mE$? For this, we use a result of \citeauthor{DBLP:journals/ai/ErolNS95} \citeyear{DBLP:journals/ai/ErolNS95} on the \emph{plan existence} problem for classical planning (PDDL without derived predicates), which the authors showed to be \ExpSpace-complete.
The \emph{prioritized coherence plan existence} problem asks whether a pceKAB task has a prioritized coherence plan.
% \duy{@sb: I copied the proof sketch from KR'25 here since they are the same. Do we need to rewrite this?}
% \stefan{No, but probably it does not fit here, so anyway we would only have the full proof in the appendix.}
% \duy{This might fit...?}
\begin{restatable}{theorem}{theoremplancomplexity}
\label{theo:complexity}
    The prioritized coherence plan existence problem is \ExpSpace-complete. 
\end{restatable}

\begin{sketch}
    First, membership holds since our compilation is a polynomial compilation scheme into PDDL with derived predicates, for which the problem is in \ExpSpace.
    This can be shown by adapting the proof of \citeauthor{DBLP:journals/ai/ErolNS95} \citeyear{DBLP:journals/ai/ErolNS95}, since evaluating derived predicates is similar to applying actions, which is doable in exponential space.
    Second, hardness can be shown via a polynomial reduction from the plan existence problem for PDDL without derived predicates. Specifically, a PDDL task without derived predicates corresponds to a pceKAB obtained by interpreting all FO-formulas as ECQs, adding an empty TBox, and preventing cases where actions delete and insert the same facts.
    % and preventing actions from deleting and inserting the same facts. 
    % Additionally, one needs to prevent cases where actions delete and insert the same fact, since the PCUS forbids this. However, this can be avoided by adding conditional comparisons of affected facts.
\end{sketch}

\section{Experiments}

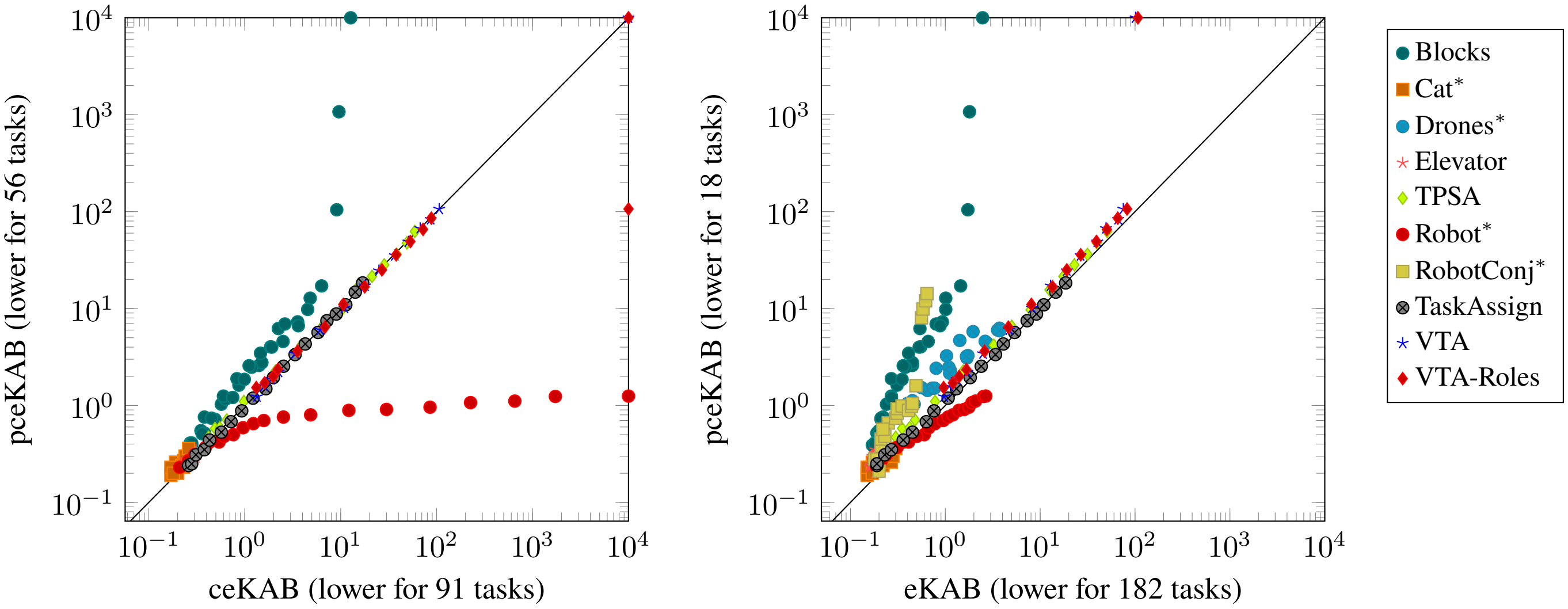
\begin{figure*}[th]
\centering
\subfigure{%\documentclass[tikz]{standalone}
%\usepackage{pgfplots}
%\begin{document}
\begin{tikzpicture}[baseline=(current bounding box.north)]
\begin{axis}[height=2.90in, legend cell align=left, 
cycle list name=exotic,
%title=Planner Time (FF Heuristic), 
width=2.90in, xlabel={ceKAB (lower for 91 tasks)}, xmax=10000, xmode=log, ylabel={pceKAB (lower for 56 tasks)}, ymax=10000, ymode=log]
\addplot+[only marks] coordinates {
(1.41, 2.59) (1.51, 2.77) (1.46, 3.46) (1.86, 4.03) (2.24, 6.22) (1.91, 4.0) (2.62, 6.93) (2.51, 4.58) (3.56, 7.29) (3.62, 6.65) (4.81, 12.8) (4.53, 9.8) (9.1, 104.49) (6.33, 17.12) (9.6, 1072.09) (12.72, 10000) (0.28, 0.39) (0.27, 0.41) (0.28, 0.41) (0.35, 0.55) (0.38, 0.52) (0.36, 0.51) (0.49, 0.72) (0.38, 0.76) (0.45, 0.74) (0.57, 1.03) (0.63, 1.16) (0.6, 1.25) (0.87, 1.62) (0.83, 1.89) (0.75, 1.21) (1.18, 2.48) (1.11, 2.57) (0.99, 1.86)
};
%\addlegendentry{Blocks}
\addplot+[only marks] coordinates {
(0.19, 0.21) (0.2, 0.2) (0.2, 0.23) (0.21, 0.23) (0.23, 0.23) (0.2, 0.24) (0.19, 0.26) (0.23, 0.26) (0.22, 0.24) (0.23, 0.27) (0.24, 0.27) (0.23, 0.26) (0.24, 0.3) (0.25, 0.3) (0.24, 0.3) (0.26, 0.36) (0.17, 0.19) (0.18, 0.21) (0.17, 0.23) (0.18, 0.2)
};
%\addlegendentry{Cat$^*$}

\addplot+[only marks] coordinates {};  % no Drones* in this comparison (not supported by both)

\addplot+[only marks] coordinates {
(0.23, 0.24) (0.24, 0.23) (0.21, 0.23) (0.21, 0.24) (0.23, 0.25) (0.24, 0.23) (0.25, 0.25) (0.25, 0.27) (0.24, 0.26) (0.24, 0.28) (0.27, 0.28) (0.28, 0.28) (0.31, 0.29) (0.27, 0.28) (0.29, 0.3) (0.31, 0.33) (0.3, 0.32) (0.31, 0.32) (0.32, 0.31) (0.31, 0.35)
};

%\addlegendentry{Elevator}
\addplot+[only marks] coordinates {
(0.98, 1.1) (2.09, 2.27) (3.89, 4.19) (6.44, 6.55) (10.27, 9.68) (14.37, 15.6) (0.42, 0.47) (21.23, 21.48) (28.46, 28.23) (0.49, 0.58) (38.4, 36.32) (48.93, 47.54) (0.55, 0.59) (59.27, 62.43) (0.65, 0.71)
};
%\addlegendentry{TPSA}
\addplot+[only marks] coordinates {
(0.76, 0.5) (0.96, 0.59) (1.23, 0.65) (1.58, 0.7) (2.53, 0.76) (4.86, 0.8) (12.16, 0.89) (30.02, 0.91) (85.38, 0.96) (225.7, 1.07) (653.09, 1.11) (1727.31, 1.24) (10000, 1.25) (0.21, 0.23) (0.26, 0.27) (0.3, 0.31) (0.39, 0.37) (0.43, 0.42) (0.54, 0.42) (0.61, 0.48)
};
%\addlegendentry{Robot}
\addplot+[only marks] coordinates {};  % no RobotConj in this comparison (not supported by both)
\addplot+[only marks] coordinates {
(0.93, 0.88) (1.22, 1.19) (1.66, 1.49) (1.99, 1.94) (2.54, 2.54) (3.35, 3.35) (4.27, 4.31) (5.81, 5.67) (7.19, 7.49) (9.0, 8.78) (11.31, 10.92) (14.19, 14.78) (16.95, 18.38) (0.26, 0.24) (0.28, 0.25) (0.31, 0.31) (0.38, 0.35) (0.43, 0.44) (0.57, 0.53) (0.72, 0.68)
};
%\addlegendentry{TaskAssign}
\addplot+[only marks] coordinates {
(3.33, 3.42) (6.11, 6.01) (10.96, 10.1) (17.92, 17.17) (25.03, 24.56) (36.7, 35.22) (1.34, 1.23) (50.85, 48.75) (67.45, 66.99) (1.59, 1.58) (86.67, 83.16) (106.45, 106.11) (1.89, 1.86) (10000, 10000) (2.25, 2.21)
};
%\addlegendentry{VTA}
\addplot+[only marks] coordinates {
(3.55, 3.63) (6.86, 6.43) (10.64, 11.03) (17.8, 16.78) (26.94, 25.04) (37.85, 35.89) (1.32, 1.53) (53.25, 49.21) (72.2, 65.61) (1.61, 1.71) (88.03, 85.62) (10000, 106.52) (1.98, 1.99) (10000, 10000) (2.21, 2.35)
};
%\addlegendentry{VTA-Roles}
\draw[color=black] (axis cs:1e-70,1e-70) -- (axis cs:1e70,1e70);
\end{axis}
\end{tikzpicture}
%\end{document}
}\hfill%
\subfigure{%\documentclass[tikz]{standalone}
%\usepackage{pgfplots}
%\begin{document}
\begin{tikzpicture}[baseline=(current bounding box.north)]
\begin{axis}[height=2.90in, legend cell align=left, legend style={font=\small, anchor=north west},
legend to name=sharedlegend,
cycle list name=exotic,
%title=Planner Time (Greedy Search with FF Heuristic),
width=2.90in, xlabel={eKAB (lower for 182 tasks)}, xmax=10000, xmode=log, ylabel={pceKAB (lower for 18 tasks)}, ymax=10000, ymode=log]
\addplot+[only marks] coordinates {
(0.45, 2.59) (0.45, 2.77) (0.41, 3.46) (0.55, 4.03) (0.54, 6.22) (0.53, 4.0) (0.8, 6.93) (0.66, 4.58) (0.93, 7.29) (0.88, 6.65) (1.01, 12.8) (1.01, 9.8) (1.73, 104.49) (1.45, 17.12) (1.8, 1072.09) (2.47, 10000) (0.17, 0.39) (0.21, 0.41) (0.18, 0.41) (0.2, 0.55) (0.19, 0.52) (0.2, 0.51) (0.21, 0.72) (0.22, 0.76) (0.21, 0.74) (0.24, 1.03) (0.27, 1.16) (0.27, 1.25) (0.31, 1.62) (0.27, 1.89) (0.27, 1.21) (0.38, 2.48) (0.36, 2.57) (0.35, 1.86)
};
\addlegendentry{Blocks}
\addplot+[only marks] coordinates {
(0.16, 0.21) (0.15, 0.2) (0.16, 0.23) (0.17, 0.23) (0.16, 0.23) (0.18, 0.24) (0.17, 0.26) (0.2, 0.26) (0.22, 0.24) (0.23, 0.27) (0.26, 0.27) (0.27, 0.26) (0.27, 0.3) (0.27, 0.3) (0.28, 0.3) (0.3, 0.36) (0.15, 0.19) (0.17, 0.21) (0.15, 0.23) (0.17, 0.2)
};
\addlegendentry{Cat$^*$}
\addplot+[only marks] coordinates {
(3.73, 6.27) (3.56, 6.0) (3.75, 5.9) (1.96, 5.78) (0.46, 1.0) (0.47, 1.03) (0.45, 1.12) (0.4, 1.05) (0.73, 1.51) (0.77, 1.51) (0.65, 1.43) (0.56, 1.53) (1.13, 2.29) (1.09, 2.48) (1.11, 2.15) (0.8, 2.42) (1.73, 3.27) (1.69, 3.09) (1.67, 3.21) (1.03, 3.25) (2.75, 4.43) (2.76, 4.38) (2.63, 4.59) (1.42, 4.69)
};
\addlegendentry{Drones$^*$}
\addplot+[only marks] coordinates {
(0.16, 0.24) (0.18, 0.23) (0.16, 0.23) (0.17, 0.24) (0.17, 0.25) (0.16, 0.23) (0.17, 0.25) (0.18, 0.27) (0.18, 0.26) (0.17, 0.28) (0.17, 0.28) (0.19, 0.28) (0.2, 0.29) (0.19, 0.28) (0.17, 0.3) (0.19, 0.33) (0.18, 0.32) (0.19, 0.32) (0.2, 0.31) (0.18, 0.35)
};
\addlegendentry{Elevator}
\addplot+[only marks] coordinates {
(0.78, 1.1) (1.54, 2.27) (3.24, 4.19) (5.02, 6.55) (7.92, 9.68) (12.52, 15.6) (0.3, 0.47) (17.55, 21.48) (22.93, 28.23) (0.35, 0.58) (31.49, 36.32) (39.57, 47.54) (0.42, 0.59) (50.79, 62.43) (0.48, 0.71)
};
\addlegendentry{TPSA}
\addplot+[only marks] coordinates {
(0.6, 0.5) (0.67, 0.59) (0.78, 0.65) (0.95, 0.7) (1.07, 0.76) (1.2, 0.8) (1.39, 0.89) (1.58, 0.91) (1.77, 0.96) (1.91, 1.07) (2.08, 1.11) (2.53, 1.24) (2.67, 1.25) (0.19, 0.23) (0.21, 0.27) (0.24, 0.31) (0.31, 0.37) (0.36, 0.42) (0.41, 0.42) (0.5, 0.48)
};
\addlegendentry{Robot$^*$}
\addplot+[only marks] coordinates {
(0.25, 0.66) (0.3, 0.74) (0.31, 0.83) (0.31, 0.93) (0.35, 0.99) (0.41, 0.89) (0.44, 0.98) (0.45, 1.05) (0.49, 1.6) (0.56, 8.03) (0.58, 9.89) (0.62, 12.01) (0.64, 14.25) (0.2, 0.21) (0.18, 0.28) (0.19, 0.28) (0.21, 0.38) (0.21, 0.45) (0.23, 0.48) (0.22, 0.57)
};
\addlegendentry{RobotConj$^*$}
\addplot+[only marks] coordinates {
(0.76, 0.88) (1.07, 1.19) (1.31, 1.49) (1.83, 1.94) (2.39, 2.54) (3.38, 3.35) (4.09, 4.31) (5.38, 5.67) (7.29, 7.49) (9.14, 8.78) (10.91, 10.92) (14.6, 14.78) (18.57, 18.38) (0.19, 0.24) (0.19, 0.25) (0.23, 0.31) (0.27, 0.35) (0.36, 0.44) (0.45, 0.53) (0.63, 0.68)
};
\addlegendentry{TaskAssign}
\addplot+[only marks] coordinates {
(2.5, 3.42) (4.73, 6.01) (8.2, 10.1) (12.87, 17.17) (19.09, 24.56) (26.66, 35.22) (0.97, 1.23) (39.99, 48.75) (49.38, 66.99) (1.1, 1.58) (66.32, 83.16) (75.27, 106.11) (1.32, 1.86) (101.29, 10000) (1.71, 2.21)
};
\addlegendentry{VTA}
\addplot+[only marks] coordinates {
(2.59, 3.63) (4.62, 6.43) (8.07, 11.03) (13.47, 16.78) (19.09, 25.04) (26.79, 35.89) (0.96, 1.53) (39.17, 49.21) (50.48, 65.61) (1.2, 1.71) (65.72, 85.62) (82.35, 106.52) (1.4, 1.99) (107.17, 10000) (1.67, 2.35)
};
\addlegendentry{VTA-Roles}
\draw[color=black] (axis cs:1e-70,1e-70) -- (axis cs:1e70,1e70);
\end{axis}
\end{tikzpicture}
%\end{document}
}%
\hfill%
\begin{minipage}[t]{0.1\textwidth}
\vspace{\baselineskip}
\pgfplotslegendfromname{sharedlegend}
\end{minipage}
\caption{Planner time with greedy best-first search and the FF heuristic, comparing pceKAB vs.\ ceKAB (left) and eKAB (right) on the domains supported by both plotted semantics.}
\label{fig:pcekab-cekab}
\end{figure*}

\newcommand{\numtasks}[1]{(#1)}
\begin{table}
\caption{Coverage over all domains. \enquote{e}, \enquote{ce}, and \enquote{pce} stand for eKAB, ceKAB, and pceKAB, respectively.}
\label{tab:results}
\centering
\begin{tabular}{@{}lr|rr||r|rr@{}}
               & \multicolumn{3}{c}{A$^*$ (blind)}
               & \multicolumn{3}{c}{Greedy (FF)}\\
coverage                    & e        & ce       & pce      & e         & ce       & pce \\       
\midrule                                  
Blocks \numtasks{34}        & 18          & 15          & 10          & \textbf{34}  & \textbf{34} & 33 \\
%cat\_2022 \numtasks{20}    & \textbf{20} & 0           & 0           & \textbf{20}  & 0           & 0 \\
Cat$^*$ \numtasks{20}         & \textbf{20} & 14          & 14          & \textbf{20}  & \textbf{20} & \textbf{20} \\
Elevator \numtasks{20}      & \textbf{20} & 18          & 15          & \textbf{20}  & \textbf{20} & \textbf{20} \\
TPSA \numtasks{15}         & 4           & 0           & 0           & \textbf{15}  & \textbf{15} & \textbf{15} \\
Robot$^*$ \numtasks{20}         & \textbf{20} & \textbf{20} & \textbf{20} & \textbf{20}  & 19          & \textbf{20} \\
TaskAssign \numtasks{20}          & \textbf{20} & \textbf{20} & \textbf{20} & \textbf{20}  & \textbf{20} & \textbf{20} \\
VTA \numtasks{15}          & \textbf{15} & 14          & 14          & \textbf{15}  & 14          & 14 \\
VTA-Roles \numtasks{15}        & \textbf{15} & 13          & 14          & \textbf{15}  & 13          & 14 \\
\textbf{Sum \numtasks{159}} & 132         & 114         & 107         & \textbf{159} & 155         & 156 \\
\midrule                                  
Drones$^*$ \numtasks{24}      & \textbf{24} & --          & \textbf{24} & \textbf{24}  & --          & \textbf{24} \\
RobotConj$^*$ \numtasks{20}     & \textbf{20} & --          & \textbf{20} & \textbf{20}  & --          & \textbf{20} \\
\textbf{Sum \numtasks{44}}  & \textbf{44} & --          & \textbf{44} & \textbf{44}  & --          & \textbf{44}\\
\midrule                                  
PhoneAss.\ \numtasks{10}    & --          & --          & 3           & --           & --          & \textbf{10}
\end{tabular}
\end{table}
We evaluate the feasibility of our compilation on a range of experiments and compare its performance to the pure eKAB \cite{DBLP:conf/aaai/Borgwardt0KKNS22} and ceKAB \cite{DBLP:conf/kr/BorgwardtNR25} semantics. 
All code and additional benchmark data are available in \citet{borgwardt2026planningzenodo}.
% \cite{???}
% \duy{@SB: What do we need for this? Zenodo or arXiv?}
% \stefan{only after the paper is accepted}

\paragraph{Implementation}
We extend the existing implementation of the ceKAB compilation \cite{DBLP:conf/kr/BorgwardtNR25}.
The pceKABs are encoded in a \verb|.pddl| domain file, a \verb|.pddl| problem file and a \verb|.ttl| file for the TBox.
We pre-compute $\mT^*$, which is then used to construct the update rules $\mRc$.
We also simplify the conditions (in rule bodies, action preconditions, action effects, and the goal) by means of a Tseitin transformation \cite{Tseitin1983}.
The output of the compilation is a standard PDDL task without a TBox.

\paragraph{Benchmarks}
We introduce a new PhoneAssembly benchmark and adapt the Horn-$\mathcal{ALCHOIQ}$ eKAB benchmarks Drones and RobotConj \cite{DBLP:conf/aaai/Borgwardt0KKNS22} to support \DLLitehornHF.
We also include the ceKAB benchmarks Blocks, Cats$^*$, Robot$^*$, Elevator, TPSA, VTA, VTA-Roles, and TaskAssign \cite{DBLP:conf/kr/BorgwardtNR25}.

Since the RobotConj instances are unsolvable under PCUS, we use a modified RobotConj$^*$, where action effects use the implicit deletion of facts under PCUS.
We also modify Drones into Drones$^*$, with an auxiliary action that simulates five Horn-$\mathcal{ALCHOIQ}$ axioms not expressible in \DLLitehornHF.
After these modifications, all benchmarks have plans under every supported semantics; however, PhoneAssembly, Drones$^*$ and RobotConj$^*$ are not supported by the ceKAB formalism due to the presence of conjunctions.
We do not include the Queens benchmark \cite{DBLP:conf/aaai/Borgwardt0KKNS22} since \DLLitehornHF does not support transitive roles.

\paragraph{Evaluation}
% \begin{figure*}[t]
% \centering
% \subfigure{\input{ff-cekab-pcekab-planner_time}}\hfill%
% \subfigure{\input{ff-ekab-pcekab-planner_time}}%
% \hfill%
% \begin{minipage}[t]{0.1\textwidth}
% \vspace{0pt}
% \pgfplotslegendfromname{sharedlegend}
% \end{minipage}
% \caption{Planner time with greedy best-first search and the FF heuristic, comparing pceKAB vs.\ ceKAB (left) and eKAB (right) on the domains supported by both plotted semantics.}
% \label{fig:pcekab-cekab}
% \end{figure*}
%
We used Downward Lab \cite{seipp-et-al-zenodo2017} for experiments with the Fast Downward planning system \cite{DBLP:journals/jair/Helmert06} on Intel Xeon Silver 4114 CPUs at 2.2 GHz with a time limit of 30 min and a memory limit of 3 GiB per task. The compilation time on all instances was below 0.75\,s.
% we used Fast Downward HEAD from June 11, 2026, no formal release.

We use two configurations: greedy best-first search with FF heuristic \cite{hoffmann-nebel-jair2001} quickly finds a potentially suboptimal plan. In contrast, A$^*$ search \cite{hart-et-al-ieeessc1968} finds optimal plans. We use it with the blind heuristic that provides no guidance to analyze the impact of the different semantics on the search space in isolation from their impact on the heuristic guidance.

In Table~\ref{tab:results}, we compare the number of solved tasks over all approaches and all domains. We can see that pceKAB behaves similarly to ceKAB when compared to the simpler eKAB semantics, \ie there is some price to be paid for the more expressive (P)CUS, but the performance on all benchmarks remains good.
The main differences between ceKAB and pceKAB can be seen in the Blocks and Robot benchmarks (cf.\ Figure~\ref{fig:pcekab-cekab} left, comparing the planner time).
For Blocks, the pceKAB compilation results in much larger PDDL domains (218 vs.\ 118 axioms), which severely affects the planning time.
In contrast, the Robot benchmark benefits from the fact that we do not pre-compute $cl(\mT)$ (only a small extension~$\mT^*$), which results in much smaller PDDL domains (2180 vs.\ 6414 axioms in the largest task) and a substantial speed-up, in particular in the computation of the heuristic estimates. The number of expansions is only slightly smaller with the pceKAB compilation than with ceKAB, which is still noteworthy because our experiments with blind A$^*$ reveal that under the pceKAB compilation, the search space of the Robot benchmark actually requires more expansions to guarantee optimal solutions than with ceKAB.
% TODO: prepare plots for supplemental material

Comparing the performance of pceKAB vs.\ the baseline eKAB on ontologies with conjunction (Drones$^*$ and RobotConj$^*$), we observe that the number of solved instances is unchanged; however, the planner time on the pceKAB compilation is generally higher than for eKAB due to the overhead of the more expressive semantics.

Finally, the PhoneAssembly benchmark demonstrates that we can now solve tasks with more expressive ontologies with a more expressive semantics than the previous approaches.

\section{Conclusion}

The newly proposed PCUS opens the way for planning with more expressive ontologies, where both action conditions and action effects take the ontology into account.
In the future, we plan to extend this approach to support more features, \eg transitive roles and qualified role restrictions.

\section*{Acknowledgments}
This work was funded by the German Research Foundation (DFG) in grants 89792660 (TRR 248: CPEC, \url{https://perspicuous-computing.science}) and 540204715, by the Swiss National Science Foundation (SNSF) as part of the project ``Practical Planning with Ontologies'' (PPO), and by the Federal Ministry of Research, Technology and Space of Germany and by Sächsische Staatsministerium für Wissenschaft, Kultur und Tourismus in the programme Center of Excellence for AI-research \enquote{Center for Scalable Data Analytics and Artificial Intelligence Dresden/Leipzig} (ScaDS.AI).

\bibliography{references}

\appendix
\section{Supplementary Material}

\subsection{Consequence-Based Reasoning for \DLLitehornHF}\label{sec:completion_algo}

% \stefan{Explain that we need the completion rules, because such an algorithm did not exist before in the literature, and it is necessary to obtain a characterization of entailment that we can use for the Datalog rewriting (compare to the Horn-SHIQ rewriting used in Clipper).}
% \duy{@sb Can you check the 2 sentences below?}
Since our approach for PCUS requires a consequence-based calculus to track inference steps in \smash{\DLLitehornHF{}}, and no such calculus is available in the literature, we develop a new calculus for the fragment we consider here.
Specifically, the calculus characterizes the entailments in \DLLitehornHF{} that are necessary for the Datalog$^\neg$ rewriting.

Let $\mK = \langle \mT, \mA \rangle$ be a \smash{\DLLitehornHF{}} ontology (without (ir)reflexivity axioms).
% \duy{@sb: Can you check 2 sentences below?}
Since entailment of \smash{\DLLitehornHF{}} axioms is \PTime-complete \cite[Theorem 5.13]{DBLP:journals/jair/ArtaleCKZ09}, an unsatisfiable role $R$ in $\mT$ can be eliminated by checking whether $\mT \models \exists R \sqsubseteq \bot$, removing all axioms in $\mT$ where $R$ occurs on the left-hand side (including $\funct R$), and replacing $\exists R$ on right-hand side of concept axiom with $\bot$.
Since the procedure can be done in polynomial time, we assume in this work that $\mT$ contains only satisfiable roles.
% \stefan{If there are no unsatisfiable roles, then $\mT'\subseteq\mT$ always holds, because the first part of~$\mT'$ is empty and the second part contains only functionality axioms from~\mT.}
% \duy{Assume that there is no unsatisfiable roles and describe how to eliminate! ($\mT'$)}

% We define
% \[\mT' \coloneq \{ \exists R  \sqsubseteq \bot \mid \mT \models \exists R \sqsubseteq \bot \} \cup \{ \textit{funct } R \mid \mT \models \textit{funct } R \}
% \]
% as the set of all role unsatisfiability and functionality axioms that are entailed by~$\mT$.
% since entailment for \smash{\dllitehornhf{}} axioms is \ptime-complete \cite[theorem 5.13]{dblp:journals/jair/artaleckz09}, $\mt'$ can be computed in polynomial time.
% From this section on, we assume that $\mT$ already contains~$\mT'$ and does not entail unsatisfiable roles.

A \emph{positive concept} $D$ is of the form $A \mid \exists R$ where $A$ is an atomic concept and $R$ is a basic role.
We use $B$, $R$, $M$, $S$, $D$, and $o$ to denote basic concepts, basic roles, complex concepts, complex roles, positive concepts, and individuals, respectively.
Extending upon the previous notion, a TBox axiom is called \emph{positive} if it is of the form $M \sqsubseteq D$ or $R_1 \sqsubseteq R_2$, where $R_1$, $R_2$ are basic roles.
Otherwise, it is called \emph{negative}.

The completion rules in Figure \ref{fig:completion_rules} derive new axioms from~$\mK$.
We use $M$, $N$ to denote (exponentially many) conjunctions of basic concepts formed from the atomic symbols in $\mK$.
For conciseness, we write $M \sqsubseteq N$ with $N = \bigsqcap_{i=1}^k B_i$ to denote $M \sqsubseteq B_1, \dots, M \sqsubseteq B_k$.
% Here, we also treat $\top$ and $\bot$ as atomic concepts, but disallow axioms of the form $\bot(o)$ or $\top(o)$ in the input ABox~$\mA$.\stefan{$\bot$ is already a basic concept, but why do we need to treat it as atomic? And $\top$ does not appear anywhere.}

% \stefan{It would be better to use macros for the rule names, and use the same font (textsf) everywhere}
We categorise the completion rules into T-rules and A-rules, which infer new TBox and ABox axioms, respectively.
Intuitively, rules T1, T6, and T10 derive tautological concept and role inclusions.
Then, these tautologies and axioms in $\mT$ are extended by Rules T2--T5 at the concept- and role level.
Rules T2 and T5 capture the transitive closure for roles and conjunctions of basic concepts, respectively.
Rules T3 and T4 deal with inverse roles and existential role restrictions.

Inconsistency of $\mK$ can be captured by Rules A1 and A5, which check for violations against functionality constraints and unsatisfiability of conjunctions (when $B=\bot$), respectively.
A2 and A5 propagate entailed ABox assertions along the inclusions entailed by the TBox.
For this, it suffices to consider axioms in the saturation~$\mT^*$ of~$\mT$ under the rules 
% T1, 
T3A and
T4,
% and T10,
which we formally demonstrate in the lemma below.
% whose proof can be found in the appendix.

\begin{restatable}{lemma}{lemmaeleven}
\label{lem:conj:A6_in_T_star}
    For a basic role or basic concept $X$, if $\bigsqcap_{i=1}^k X_i \sqsubseteq X \in cl(\mT)$ is non-tautological and $X_i(\Vec{o}) \in cl_\mT(\mA)$ for all $1 \leq i \leq k$, then there is $\bigsqcap_{j=1}^p X'_j \sqsubseteq X \in \mT^*$ where $X'_j(\Vec{o}) \in cl_\mT(\mA)$ for all $1 \leq j \leq p$.
\end{restatable}
\begin{proof}
    We do induction on the number $m$ of rule applications from Figure \ref{fig:completion_rules} needed to infer $\bigsqcap_{i=1}^k X_i \sqsubseteq X$ from~$\mK$.

    \noindent\textbf{Inductive base}: $m = 0$ implies $\bigsqcap_{i=1}^k X_i \sqsubseteq X$ in $\mT$, which is in $\mT^*$.
    Thus, the claim is trivially satisfied.

    \noindent\textbf{Inductive step}: Assume that up to $n$, if $\bigsqcap_{i=1}^q X'_i \sqsubseteq X'$ is derived in $n$ rule applications and $X'_i(\Vec{o}) \in cl_\mT(\mA)$ for all $1 \leq i \leq q$ implies there is $\bigsqcap_{i=1}^s X''_i \sqsubseteq X' \in \mT^*$ s.t.\ $X''_i(o) \in cl_\mT(\mA)$ for all $1 \leq i \leq s$.
    
    Now assume that $\tau = \bigsqcap_{i=1}^k X_i \sqsubseteq X$ is inferred after $n+1$ rule applications.
    Since $\tau$ is not a tautology, it suffices to consider the derivation of $\tau$ via T2, T3A, T4, or T5.

    If T3A is applied, then the claim follows directly from the inductive assumption and the application of Rule A3.
    
    If T5 is applied, then $\tau$ is $\bigsqcap_{i=1}^k B_i \sqsubseteq B$, and $\bigsqcap_{i=1}^k B_i \sqsubseteq N$ and $N \sqsubseteq B$ are derived in at most~$m$ rounds, for some $N=\bigsqcap_{j=1}^{k_2} B'_j$.
    Thus, by the inductive assumption, for all $1 \leq j \leq k_2$, there is $\bigsqcap_{i=1}^{k_j} B^j_i \sqsubseteq B'_j \in \mT^*$ s.t.\ $\{ B^j_1(o), \dots, B^j_{k_j}(o) \} \subseteq cl_\mT(\mA)$.
    Hence, $B'_j(o) \in cl_\mT(\mA)$ by A5, for all $1 \leq j \leq k_2$.
    Similarly, for $\bigsqcap_{j=1}^{k_2} B'_j \sqsubseteq B$, by induction we obtain $\bigsqcap_{i=1}^{k_3} B''_i \sqsubseteq B \in \mT^*$ s.t.\ $\{ B''_1(o), \dots, B''_{k_3}(o) \} \subseteq cl_\mT(\mA)$.

    If T2 is applied, then $\tau$ is $R_1 \sqsubseteq R$, and $R_1 \sqsubseteq R_2$ and $R_2 \sqsubseteq R$ are inferred in $n$ rounds of rule applications.
    The rest of the argument for T2 is similar to that of T5 \wrt the application of A2.

    If T4 is applied, then $\tau = \exists R_1 \sqsubseteq \exists R_2$, $R_1 \sqsubseteq R_2$ is inferred after $n$ rounds of rule applications, and $\exists R_1(o) \in cl_\mT(\mA)$.
    By Lemma \ref{lem:conj:chain_of_axioms_t_star}, there is a chain of axioms $R_1 \sqsubseteq R'_1 \sqsubseteq \dots \sqsubseteq R'_q \sqsubseteq R_2 \in \mT^*$.
    Thus, we have $\exists R'_q \sqsubseteq \exists R_2 \in \mT^*$ due to T4.
    Moreover, since $\exists R_1(o) \in cl_\mT(\mA)$, by the successive application of T4 and A5 to the chain in observation, we obtain $\exists R'_q(o) \in cl_\mT(\mA)$.
    Thus, $\exists R'_q \sqsubseteq \exists R_2 \in \mT^*$ with $\exists R'_q(o) \in cl_\mT(\mA)$ satisfy our claim.
\end{proof}

Effectively, this restriction allows us to obtain more elegant results without compromising the correctness and completeness of the complete rules in Figure~\ref{fig:completion_rules}, as seen in later sections.
Similar to T3 and T4, A3 and A4 deal with inverse and existentially quantified role assertions.
We denote the result of exhaustively applying the completion rules from Figure~\ref{fig:completion_rules} to~$\mK$ by $\langle cl(\mT), cl_\mT(\mA) \rangle$, where $cl(\mT)$ and $cl_\mT(\mA)$ are the saturations of $\mT$ and $\mA$ under the T- and A-rules, respectively.

\begin{figure*}[tb]
    \begin{align*}
        \text{T1 } \frac{}{X \sqsubseteq X}%: \textit{funct } X \not\in \mT
        \hspace{1cm}
        \text{T2 } \frac{R_1 \sqsubseteq R_2 \ \ \ R_2 \sqsubseteq S}{R_1 \sqsubseteq S}
        \hspace{1cm}
        \text{T3A } \frac{R_1 \sqsubseteq R_2}{R_1^- \sqsubseteq R_2^-}
        \hspace{1cm}
        \text{T3B } \frac{R_1 \sqsubseteq \lnot R_2}{R_1^- \sqsubseteq \lnot R_2^-}
        \hspace{1cm}
        \text{T4 } \frac{R_1 \sqsubseteq R_2}{\exists R_1 \sqsubseteq \exists R_2}
    \end{align*}
    \begin{align*}
        \text{T5 } \frac{M \sqsubseteq N \ \ \ N \sqsubseteq B}{M \sqsubseteq B}
        \hspace{1cm} 
        \text{T6 } \frac{R_1 \sqsubseteq \lnot R_2}{R_2 \sqsubseteq \lnot R_1} 
        \hspace{1cm}
        \text{T7 } \frac{\exists R_1 \sqcap \exists R_2 \sqsubseteq \bot}{R_1 \sqsubseteq \lnot R_2}
        \hspace{1cm}
        \text{T8 } \frac{}{M \sqcap B \sqsubseteq B}
        \hspace{1cm}
        \text{T9 } \frac{}{\bot \sqsubseteq D}
        % \text{T7 } \frac{R \sqsubseteq \lnot R}{\exists R \sqsubseteq \bot}
        % \hspace{1cm}
        % \text{T8 } \frac{R \sqsubseteq \lnot R}{\textit{funct } R}
        % \hspace{1cm}
        % \text{T10 } \frac{\exists R \sqsubseteq \bot}{\exists R^- \sqsubseteq \bot}
        % \hspace{1cm}
    \end{align*}
    \begin{align*}
        \text{A1 }  \frac{R(o,o') \ \ \ R(o,o'')}{\bot(o)}: \textit{funct } R \in \mT,\ o'' \neq o'
        \hspace{1cm}
        \text{A2 } \frac{R_1(o,o')}{R_2(o,o')}\colon R_1 \sqsubseteq R_2 \in \mT^*
        \hspace{1cm} 
        \text{A3 } \frac{R(o,o')}{R^-(o',o)}
        \hspace{1cm}
        \text{A4 } \frac{R(o,o') }{\exists R(o)}
    \end{align*}
    \begin{align*}
        \text{A5 } \frac{B_1(o) \ \dots \ B_k(o)}{B(o)}\colon \bigsqcap_{i=1}^k B_i \sqsubseteq B \in \mT^*
        \hspace{1cm}
        \text{A6 } \frac{R_1(o,o') \ \ \ R_2(o,o')\ \ \ R_1 \sqsubseteq \lnot R_2}{\bot(o) \ \ \ \bot(o')}
        % \text{A6 } \frac{\exists R(o)}{R(o,o^*)}: R(o,o') \not \in \mA \text{ for all } o' \in \NI%, o_{\exists R^-} \text{ fresh constant }
    \end{align*}
    \caption{Completion rules for \DLLitehornHF}
    \label{fig:completion_rules}
\end{figure*}

\begin{lemma}\label{lem:conj:chain_of_axioms_t_star}
    $R \sqsubseteq R' \in cl(\mT)$ implies the existence of a chain of axioms $R \sqsubseteq R_1 \sqsubseteq \dots R_q \sqsubseteq R' \in \mT^*$.
\end{lemma}
\begin{proof}
    Proof via induction on the number of rule applications from Figure \ref{fig:completion_rules} that infers $R \sqsubseteq R'$.
    In the inductive base, the claim is trivial since $R \sqsubseteq R' \in \mT$.
    In the inductive step, assume that up to $n$, $R_1 \sqsubseteq R_2$ inferred in $n$ rounds of rule applications implies the existence of a chain of axioms $R_1 \sqsubseteq R'_1 \sqsubseteq \dots \sqsubseteq R'_q \sqsubseteq R_2 \in \mT^*$.
    For $R \sqsubseteq R'$ inferred after $n+1$ rounds, it is derivable from the following rules from Figure \ref{fig:completion_rules}: T1, T2, and T3.
    For T1, the claim is trivial by the definition of $\mT^*$.
    For T2 and T3, the claim follows directly from the inductive assumption.       
\end{proof}

\begin{restatable}{lemma}{lemmaone}
\label{lem:dl_horn_correctness}
$\mK$ is inconsistent iff $\bot(o) \in cl_\mT(\mA)$ for some $o \in \NI$.
If $\mK$ is consistent, then for any axiom $\tau$ and any assertion $\alpha$, the following hold:
\begin{enumerate}
    \item $\mT \models \tau$ iff $\tau \in cl(\mT)$.
    \item $\mK \models \alpha$ iff $\alpha \in cl_\mT(\mA)$.
\end{enumerate}
\end{restatable}
\begin{proof}
    For the \enquote{if}-directions (soundness), it is straightforward to verify that any interpretation satisfying all premises and side conditions of a rule also satisfies its conclusions.
    In particular, if $\bot(o)$ is derived, then $\mK$ cannot have any models.

    For the \enquote{only if}-directions (completeness), we assume that $\bot(o)\notin cl_\mT(\mA)$ for any $o$ and construct the interpretation $\mI = (\Delta^{\mI}, \cdot^{\mI})$ as follows:
    \begin{flalign*}
        \Delta^\mI ={}& \{d_{o} \mid o \in \NI \} \cup \{d_M \mid M \text{ is a conjunction over } \mT \\ & \text{ where } M \sqsubseteq \bot \not\in cl(\mT) \} \displaybreak[0] \\
        A^\mI ={}& \{ d_{o} \mid A(o) \in cl_\mT(\mA) \} \cup \{ d_M \mid M \sqsubseteq A \in cl(\mT) \} \displaybreak[0] \\
        P^\mI ={}& \{ (d_{o}, d_{o'}) \mid P({o}, {o'}) \in cl_\mT(\mA) \} \ \cup \\
        & \{ (d_{o}, d_{\exists {R'}^-}) \mid \exists R'(o) \in cl_\mT(\mA), R' \sqsubseteq P \\ & \in cl(\mT), \forall o' \in \NI: R'(o,o') \not\in cl_\mT(\mA) \} \ \cup \displaybreak[0] \\
        & \{ (d_{\exists {R'}^-}, d_{o}) \mid \exists R'(o) \in cl_\mT(\mA), R' \sqsubseteq P^- \in \\ & cl(\mT), \forall o' \in \NI: R'(o,o') \not\in cl_\mT(\mA) \} \ \cup \displaybreak[0] \\
        &\textstyle \{ (d_M, d_N) \mid N = \bigsqcap_{i=1}^k \exists R_i^- \text{ where } M \sqsubseteq \exists R_i \in \\ & cl(\mT), {R_i} \sqsubseteq P \in cl(\mT) \text{ for all } 1 \leq i \leq k \} \ \cup \displaybreak[0] \\ 
        &\textstyle \{ (d_{N}, d_M) \mid N = \bigsqcap_{i=1}^k \exists R_i^- \text{ where } M \sqsubseteq \exists R_i \in \\ & cl(\mT), {R_i} \sqsubseteq P^- \in cl(\mT) \text{ for all } 1 \leq i \leq k \} % \cup \\
        % 
        % & \{ (d_{\exists R}, d_{\exists R}) \mid \textit{funct R} \in cl(\mT), R \sqsubseteq P \in cl(\mT) \}
    \end{flalign*} 
    % \stefan{In the last line, it should be $M\sqsubseteq\exists R_i$, right!?}
    % 
    Observe that the above equation for~$P^\mI$ also holds if we replace the role name~$P$ by a basic role~$R$, because the definition is symmetric due to Rule A3.
    We show that $\mI$ is a \emph{canonical model} of $\mK'$, i.e., it satisfies exactly the assertions and axioms in~$\mK'$, and thus it is also a model of~$\mK\subseteq\mK'$.

    \noindent\textbf{Claim I}: $R(o, o')\in cl_\mT(\mA)$ iff $(d_{o}, d_{o'}) \in R^\mI$

    This follows directly from the definition of $R^\mI$ (using Rule A3).
   
    \noindent\textbf{Claim II}: $D(o)\in cl_\mT(\mA)$ iff $d_{o} \in D^\mathcal{I}$

    For $D = A$, the claim follows directly from the definition of $A^\mI$.

    For $D = \exists R$, $d_{o} \in (\exists R)^\mI$ implies that there is $d' \in \Delta^\mI$ s.t.\ $(d_{o}, d') \in R^\mI$.
    If $d'$ is $d_{o'}$ where $o' \in \NI$, then by Claim~I, we obtain $R(o,o') \in cl_\mT(\mA)$.
    Thus, by A4 we have $\exists R(o) \in cl_\mT(\mA)$.
    If $d'=d_{\exists {R'}^-}$, then $(d_{o}, d_{\exists {R'}^-}) \in R^\mI$ implies that $\exists R'(o) \in cl_\mT(\mA)$, $R'\sqsubseteq R \in cl(\mT)$ 
    % and $\exists {R'}^- \sqsubseteq \bot \not \in cl(\mT)$
    by definition.
    Thus, by T4 we also have $\exists R'\sqsubseteq \exists R \in cl(\mT)$. 
    Observe that if $R' = R$, then we directly have $\exists R(o) \in cl_\mT(\mA)$.
    If $R' \neq R$, then $\exists R' \sqsubseteq \exists R$ is non-tautological and by Lemma~\ref{lem:conj:A6_in_T_star} and A5, we also have $\exists R(o)\in cl_\mT(\mA)$.
    Conversely, assume that $\exists R(o)\in cl_\mT(\mA)$. 
    If there is $R(o,o') \in cl_\mT(\mA)$ for some $o' \in \NI$, then by Claim~I we obtain $(d_{o}, d_{o'}) \in R^\mI$, which implies $d_{o} \in (\exists R)^\mI$.
    We now assume that there is no $R(o,o') \in cl_\mT(\mA)$ for any $o' \in \NI$.
    Since $\exists R(o) \in cl_\mT(\mA)$ and $\bot(o) \not\in cl_\mT(\mA)$, we have $\exists R^- \sqsubseteq \bot \not\in cl(\mT)$ and thus $d_{\exists R^-} \in \Delta^\mI$.
    % Furthermore, $R(o,o') \not\in cl_\mT(\mA)$ and $\exists R(o) \in cl_\mT(\mA)$ imply that $R$ is not functional.
    Thus, by T1 we have $R \sqsubseteq R \in cl(\mT)$, from which we obtain $(d_{o}, d_{\exists R^-}) \in R^\mI$ by definition and $d_{o} \in (\exists R)^\mI$.

    \noindent\textbf{Claim X}: $M\sqsubseteq B\in cl(\mT)$ iff $d_M\in B^\mI$

    If $B=A$, the claim follows directly from the definition of $A^\mI$.

    If $B=\exists R$ and $d_M\in(\exists R)^{\mI}$, then there exists $(d_M,d)\in R^\mI$.
    Thus, according to the definition of~$R^\mI$, either 
    (a)\ $d = d_N$, $N = \bigsqcap_{i=1}^k \exists R_i^-$, and for all $1 \leq i \leq k \colon M\sqsubseteq\exists R_i, R_i \sqsubseteq R\in cl(\mT)$;
    (b)\ $d = d_N$, $M = \bigsqcap_{i=1}^k \exists R_i^-$, and for all $1 \leq i \leq k \colon N \sqsubseteq \exists {R_i}$, $R_i\sqsubseteq R^-\in cl(\mT)$; or
    (c)\ $d = d_o$ for some $o \in \NI$, $M = \exists {R'}^-$, $\exists R'(o) \in cl_\mT(\mA)$, $R' \sqsubseteq R^- \in cl(\mT)$, $\forall o' \in \NI \colon R'(o,o') \not\in cl_\mT(\mA)$.
    % (d) $d = d_o$ for some $o \in \NI$, $M = \exists {R'}^-$, $\exists R'(o) \in cl_\mT(\mA)$, $R' \sqsubseteq R \in cl(\mT)$, $\forall o' \in \NI \colon R'(o,o') \not\in cl_\mT(\mA)$.
    
    In Case~(a), by Rules T5 and T4, we also have $\exists R_i\sqsubseteq\exists R$ for all $1 \leq i \leq k$ and $M\sqsubseteq\exists R$ in $cl(\mT)$.
    In Case~(b), by Rules T4 and T3, we get ${R_i}^-\sqsubseteq R$, $\exists {R_i}^- \sqsubseteq \exists R$ for all $1 \leq i \leq k$, and $M \sqsubseteq \exists R$ in $cl(\mT)$.
    In Case~(c), by Rules T3 and T4, we directly get $\exists {R'}^- \sqsubseteq \exists R$  and thus $M \sqsubseteq \exists R$.
    %
    % In Case~(d), we directly get $\exists R \sqsubseteq \exists R$ by T1 and T4.
    %
    Conversely, if $M\sqsubseteq\exists R\in cl(\mT)$, then $R\sqsubseteq R\in cl(\mT)$ by Rule~T1, and thus $(d_M,d_{\exists R^-})\in R^\mI$, which shows that $d_M\in(\exists R)^\mI$.

    If $B = \bot$, then $d_M \in \bot^\mI$ is equivalent to $d_M\not\in\Delta^\mI$, and thus to $M\sqsubseteq\bot\in cl(\mT)$.

    \noindent\textbf{Claim IIIA}: $M \sqsubseteq D \in cl(\mT)$ iff $ \mI \models M \sqsubseteq D$
    
    In the \enquote{only if} direction, for any $d \in M^\mI$, we show that $d \in D^\mI$.
    If $d=d_{o}$ for some $o \in \NI$, then $d_{o} \in {B}^\mI$ for all $B\in M$.
    Thus, by Claim II, $B(o) \in cl_\mT(\mA)$ for all $B\in M$.
    Suppose $M \sqsubseteq D$ is a tautology, then either $M = \bot$ or $D \in M$, for which the claim is trivially satisfied.
    If $M \sqsubseteq D \in cl(\mT)$ is non-tautological, then by Lemma \ref{lem:conj:A6_in_T_star}, there is $M' \sqsubseteq D \in \mT^*$ s.t.\ $B'(o) \in cl_\mT(\mA)$ for all $B'\in M'$.
    Hence, by the application of A5, we obtain $D(o) \in cl_\mT(\mA)$, and thus $d_{o} \in D^\mI$ by Claim II.
    
    For a conjunction $M'$, if $d=d_{M'}$ and $d_{M'} \in {B}^\mI$ for all $B\in M$, then by Claim~X we have $M' \sqsubseteq B \in cl(\mT)$ for each $B \in M$, i.e., $M' \sqsubseteq M \in cl(\mT)$.
    Applying Rule T5 to $M' \sqsubseteq M$ and $M \sqsubseteq D$, we get $M' \sqsubseteq D \in cl(\mT)$, and finally $d_{M'}\in D^\mI$ by Claim~X.

    In the \enquote{if} direction, if $\mI \models M \sqsubseteq D$, then by Rule T6 we have $M\sqsubseteq B\in cl(\mT)$ for all $B\in M$, and thus $d_M\in M^\mI$ by Claim X.
    Hence, by the assumption, we also have $d_M\in B^\mI$.
    Again, by Claim~X, this shows that $M\sqsubseteq D\in cl(\mT)$.
    
    \noindent\textbf{Claim IIIB}: $M \sqsubseteq \bot \in cl(\mT)$ iff $\mI \models M \sqsubseteq \bot$

    Consider $d \in M^\mI$, then $M \sqsubseteq \bot \not\in cl(\mT)$ by definition of $\Delta^\mI$ and for any $N \subseteq M$, we have $N \sqsubseteq \bot \not\in cl(\mT)$ since otherwise T6 and T4 would derive $M \sqsubseteq \bot$.
    Hence, $d$ is $d_o$ for some $o$ that appears in $cl_\mT(\mA)$ due to the definition of $\Delta^\mI$.
    If $M \sqsubseteq \bot$ is tautological, then $\bot \in M$ and the claim is trivially satisfied.
    Suppose $M \sqsubseteq \bot \in cl(\mT)$ is not a tautology, then by Lemma \ref{lem:conj:A6_in_T_star}, there is $\tau = M' \sqsubseteq \bot \in \mT^*$ where $\textit{left}(\tau)(o) \subseteq cl_\mT(\mA)$.
    Thus, $\bot(o) \in cl_\mT(\mA)$ by rule A5.

    Conversely, we show that $M \sqsubseteq \bot \not \in cl(\mT)$ implies $\mI \not\models M \sqsubseteq \bot$.
    Since $M \sqsubseteq \bot \not\in cl(\mT)$, by definition of $\Delta^\mI$, we have $d_M \in \Delta^\mI$.
    For $M = \bigsqcap_{i=1}^k B_i$, by Rule T6, we have $M \sqsubseteq B_i \in cl(\mT)$ for all $1 \leq i \leq k$.
    Hence, by Claim X, $d_M \in (B_i)^\mI$ for all $1 \leq i \leq k$, which means $d_M \in M^\mI$ and thus $\mI \not\models M \sqsubseteq \bot$.

    \noindent\textbf{Claim IV}: $R_1 \sqsubseteq R_2 \in cl(\mT)$ iff $\mI \models R_1 \sqsubseteq R_2$
    % \stefan{check if there is time:}
    Consider the \enquote{only if} direction.
    By Lemma \ref{lem:conj:chain_of_axioms_t_star}, $R_1 \sqsubseteq R_2 \in cl(\mT)$ implies the existence of a chain $c = R_1 \sqsubseteq R'_1 \sqsubseteq \dots \sqsubseteq R'_k \sqsubseteq R_2 \in \mT^*$.
    Consider now $(d, d') \in R_1^\mI$.
    We make a case distinction between types of $d$, $d'$, based on the definition of $R_1^\mI$.
    \begin{itemize}
        \item If $d=d_o$ and $d'=d_{o'}$ for some $o,o'\in \NI$, then $R_1(o,o')\in cl_\mT(\mA)$ by the definition of $R_1^\mI$ and Rule A3.
        By the application of Rule A2 to $c$, we obtain $R_2(o,o') \in cl_\mT(\mA)$, and thus also $(d_o,d_{o'})\in R_2^\mI$.

        % \item If $d=d_{\exists R}$ and $d'=d_{\exists R}$, for some basic role $R$, then $\textit{funct } R$ and $R \sqsubseteq R_1$ are in $cl(\mT)$. 
        % Thus, by T2 we have $R \sqsubseteq R_2$, which implies $(d_{\exists R}, d_{\exists R}) \in R_2^\mI$.

        \item If $d=d_o$ and $d'=d_{\exists R^-}$ for some $o\in \NI$ and basic role $R$, then $\exists R(o) \in cl_\mT(\mA)$ and $R\sqsubseteq R_1 \in cl(\mT)$ and there is no $o' \in \NI$ with $R(o,o') \in cl_\mT(\mA)$.
        Since $R_1\sqsubseteq R_2 \in cl(\mT)$, by Rule T2 we also have $R\sqsubseteq R_2\in cl(\mT)$, and thus $(d_o,d_{\exists R^-})\in R_2^\mI$.

        \item If $d = d_{M}$ and $d' = d_N$, where $N$ is a conjunction of existential restrictions $\exists R^-$ with $M \sqsubseteq \exists R$ and $R \sqsubseteq R_1$ in $cl(\mT)$, then by Rule~T2, we again obtain $R \sqsubseteq R_2 \in cl(\mT)$, and thus also $(d_M,d_N)\in R_2^\mI$.

        \item The remaining two cases are identical to the previous two cases, since we also have $R_1^-\sqsubseteq R_2^-\in cl(\mT)$ by Rule T3.
    \end{itemize}
    
    For the \enquote{if} direction, we know that $(d_{\exists R_1},d_{\exists R_1^-})\in R_1^\mI$ by Rules T1 and T4.
    Thus, $\mI \models R_1 \sqsubseteq R_2$ implies $(d_{\exists R_1},d_N) \in R_2^\mI$.
    By the definition of $R_2^\mI$, this means that we either directly have $R_1\sqsubseteq R_2\in cl(\mT)$, or $R_1^-\sqsubseteq R_2^-\in cl(\mT)$, which also implies the former axiom by Rule T3.

    \noindent\textbf{Claim V}: $\textit{funct } R \in cl(\mT)$ implies $\mI \models \textit{funct } R$

    For all $o \in \NI$, since $\bot(o) \not\in cl_\mT(\mA)$, there is at most one assertion $R(o, o') \in \mA$ (\ie Rule A1 did not apply).
    Thus, $d_{o'}$ is only named $R^\mI$-successor of~$d_o$ by definition.
    If there is another pair $(d_o, d') \in R^\mI$, then $d'$ must be of the form $d_{\exists {R'}^-}$.
    Since $R$ does not occur on the right-hand side of any axiom besides $R \sqsubseteq R$ and $\exists R \sqsubseteq \exists R$, this implies that $R' = R$ and for all $o^* \in \NI$: $R(o,o^*) \not\in cl_\mT(\mA)$ according to the definition of $R^\mI$.
    Subsequently, either $(d_o, d_{\exists R^-})$ or $(d_o, d_{o'})$ is the only pair of elements in $R^\mI$ for any $o \in \NI$, which shows that $R^\mI$ is functional.

    Suppose now there is $(d_M, d_N) \in R^\mI$ s.t.\ $N = \bigsqcap_{i=1}^k \exists R_i^-$ where $M \sqsubseteq \exists R^-_i$, and $R_i \sqsubseteq R$ for all $1 \leq i \leq k$.
    Since $R$ is functional, by T1 and T4 we only have $R \sqsubseteq R$ and $\exists R \sqsubseteq \exists R$ where $R$ is only the right-hand side.
    Thus, $M$, $N$ can only be $\exists R$ and $\exists R^-$, respectively, which also satisfies the claim.

    \noindent\textbf{Claim VI}: $R_1 \sqsubseteq \lnot R_2 \in cl(\mT)$ iff $\mI \models R_1 \sqsubseteq \lnot R_2$

    Consider the "only if" direction and assume the contrary that $\mI \not\models R_1 \sqsubseteq \lnot R_2$, meaning that there is $(d,d') \in R_1^\mI$ where $(d,d') \in R_2^\mI$.
    Below, we show that this assumption leads to a contradiction via a case distinction between types of $d$ and $d'$.
    \begin{itemize}
        \item If $d=d_o$ and $d'=d_{o'}$ for some $o,o' \in \NI $, then $R_1(o,o')$ and $R_2(o,o')$ are in $cl_\mT(\mA)$. Hence, we have $\bot(o) \in cl_\mT(\mA)$ by Rule A6, which is a contradiction.
        \item If $d=d_o$ and $d'=d_{\exists R^-}$ for some $o\in \NI $ and basic role $R$, then $\exists R(o) \in cl_\mT(\mA)$ and $R\sqsubseteq R_1 \in cl(\mT)$ and there is no $o' \in \NI $ where $R(o,o') \in cl_\mT(\mA)$.
        Hence, by T2 we have $R \sqsubseteq \lnot R_2 \in cl(\mT)$.
        Similarly, since $(d, d') \in R_2^\mI$, we obtain $R \sqsubseteq \lnot R_1 \in cl(\mT)$ by T6 and T2.
        Again, by T6 and T2, this means that $R \sqsubseteq \lnot R \in cl(\mT)$, which is impossible.
        \item If $d = d_{M}$ and $d' = d_N$ for some conjunctions $M, N$, then $(d_M, d_N) \in R_1^\mI$ implies that there are $M \sqsubseteq \exists R$ and $R \sqsubseteq R_1$ in $cl(\mT)$.
        Similarly, we obtain $R \sqsubseteq R_2 \in cl(\mT)$ due to $(d_M, d_N) \in R_2^\mI$.
        Hence, we have $R \sqsubseteq \lnot R \in cl(\mT)$ via T2 and T6, which is impossible.
        \item The remaining two cases are identical to the previous two cases, since we also have $R_1^-\sqsubseteq \lnot R_2^-\in cl(\mT)$ by Rule T3.
    \end{itemize}

    Conversely, we show the contraposition that $R_1 \sqsubseteq \lnot R_2 \not\in cl(\mT)$ implies $\mI \not\models R_1 \sqsubseteq \lnot R_2$.
    By T8, we have $\exists R_1 \sqcap \exists R_2 \sqsubseteq \exists R_i$ for $i \in \{1, 2 \}$.
    This means that for $i \in \{1,2\}$, $(d_{\exists R_1 \sqcap \exists R_2}, d_N) \in R_i^\mI$ where $N = \exists R_1^- \sqcap \exists R_2^-$.
    % \stefan{I think it should be $N=\exists R_1^-\sqcap\exists R_2^-$?}
    % \duy{$\mT$ can contain $\exists R_1 \sqcap \exists R_2 \sqsubseteq \exists R_3$ for some $R_3$, meaning that $N$ would also contain $\exists R_3^-$?}
    % \stefan{No, here we are only interested in $R_1$ and $R_2$, meaning that we should not use "some $N$ that contains $\exists R_1^-$ and $\exists R_2^-$", but the exact conjunction $N=\exists R_1^-\sqcap\exists R_2^-$ (and you have to prove that $d_N$ has to be in the domain of $\mI$).}
    Note that $d_{\exists R_1 \sqcap \exists R_2}$ and $d_N$ exist in $\Delta^\mI$ as otherwise $R_1 \sqsubseteq \lnot R_2 \in cl(\mT)$ due to T8 and T3.
    Consequently, since $(d_{\exists R_1 \sqcap \exists R_2}, d_N)$ are in both $R_1^\mI$ and $R_2^\mI$, we obtain $\mI \not\models R_1 \sqsubseteq \lnot R_2$.

    By Claims I--VI, $\mI$ is a model of $\mK'$ and thus is a model of $\mK$.
    Now, if $\mK \models \alpha$, then $\mI \models \alpha$ (and $\mI' \models \alpha$), which implies $\alpha \in cl_\mT(\mA)$.
    Similarly, if $\mK \models \tau$, then unless $\tau = \textit{funct } R$, we have $\mI \models \tau$, which implies $\tau \in cl(\mT)$.
    For $\tau=\textit{funct }R$, we know by our assumption on $\mT$ that $\mK \models \textit{funct }R$ implies $\textit{funct }R\in\mT\subseteq cl(\mT)$.
\end{proof}

\theoremupdateexistence*
\begin{proof}
    We show the first claim of the theorem.
    In the \enquote{if} direction, it suffices to show that $\mA'=\mA_\mU^+$ satisfies \ref{def:deletion_abox:consistency}--\ref{def:deletion_abox:min_element_deletion}. The first condition implies \ref{def:deletion_abox:consistency}. 
    It follows from the second condition that, for all $X(\Vec{o}) \in \mA_\mU^-$, we have $\langle \mT, \mA_\mU^\textit{ins} \rangle \not\models X(\Vec{o})$, \ie $\mA_\mU^+$ satisfies \ref{def:deletion_abox:cond_a_plus_minus}.
    For \ref{def:deletion_abox:min_element_deletion},
    let $\tau \in \mT^*$ be an arbitrary axiom $\bigsqcap_{i=1}^{k} B_i \sqsubseteq B$ s.t.\ $\langle \mT, \mA_\mU^\textit{ins} \rangle \not\models B(o)$ for some object $o$, and $\langle \mT^+, \mA \cup \mA_\mU^\textit{ins} \rangle \models \{ B_1(o), \dots, B_{k}(o) \}$.
    Then $\textit{left}(\tau)(o)\setminus cl_{\mT}(\mA_\mU^+)$ cannot be empty, since otherwise $\langle\mT,\mA_\mU^+\rangle\models B(o)$ would hold, and thus
    $\langle \mT, \mA_\mU^\textit{ins} \rangle \not\models \min_\tau\big(\textit{left}(\tau)(o)\setminus cl_\mT(\mA_\mU^+)\big)$.
    
    In the \enquote{only if} direction, since $\langle\mT,\mA'\rangle$ has a model~$\mI$ (\ref{def:deletion_abox:consistency}) and $\mA_\mU^+\subseteq cl_\mT(\mA')$ (\ref{def:deletion_abox:cond_a_plus_minus}), $\mI$ is also a model of $\mA_\mU^+$. Moreover, the existence of $\alpha\in\mA_\mU^-$ with $\alpha\in cl_\mT(\mA_\mU^+)\subseteq cl_\mT(\mA')$ is impossible by \ref{def:deletion_abox:cond_a_plus_minus}.
    Thus, we conclude the first claim.

    Now we show the second claim of the theorem.
    Assume that $\mA_1$ and $\mA_2$ are two different ABoxes that accomplish the prioritized update of $\mK$ with $\mU$.
    By Definition \ref{def:deletion_abox}, $\mA_1$ and $\mA_2$ are maximal subsets of $cl_{\mT^+}(\mA \cup \mA_\mU^\textit{ins})$ that satisfy \ref{def:deletion_abox:consistency}, \ref{def:deletion_abox:cond_a_plus_minus}, and \ref{def:deletion_abox:min_element_deletion}.
    Thus, we can obtain a contradiction by showing that their union $\mA_1\cup\mA_2$ also satisfies these properties.
    To do this, we first show the following claim.

    \begin{claim}
        $cl_\mT(\mA_1\cup\mA_2)=cl_\mT(\mA_1)\cup cl_\mT(\mA_2)$.
    \end{claim}
    \begin{proof}[Proof of claim]
    The $\supseteq$-direction follows directly from the monotonicity of~$cl_\mT$.
    For the $\subseteq$-direction, consider any $\alpha\in cl_\mT(\mA_1\cup\mA_2)$. We show that $\alpha\in cl_\mT(\mA_1)\cup cl_\mT(\mA_2)$ by induction on the number~$m$ of rule applications from Figure~\ref{fig:completion_rules} that derive $\alpha$ from $\langle \mT, \mA_1 \cup \mA_2 \rangle$.
    
    \noindent\textbf{Inductive base}: $m = 0$ implies that $\alpha \in \mA_1 \cup \mA_2$, and thus $\alpha\in \mA_1\subseteq cl_\mT(\mA_1)$ or $\alpha\in\mA_2\subseteq cl_\mT(\mA_2)$.

    \noindent\textbf{Inductive step}: Assume that for any $\alpha'$ derived after $\le m$ rule applications from $\langle \mT, \mA_1 \cup \mA_2 \rangle$, we have $\alpha'\in cl_\mT(\mA_1)\cup cl_\mT(\mA_2)$.
    We show the claim for $m+1$ via case distinction on the last rule from Figure~\ref{fig:completion_rules} that derives~$\alpha$.

    For A1, we have $\alpha = \bot(o)$, $R(o,o'),R(o,o'')\in cl_\mT(\mA_1\cup\mA_2)$, $\textit{funct}\ R \in \mT$, and $o \neq o''$.
    However, since $R$ is not allowed on the right-hand side of any axiom in~$\mT$, $R(o,o')$ and $R(o,o'')$ cannot be derived from any rule, and thus $R(o,o'),R(o,o'')\in\mA_1 \cup \mA_2$.
    Since $\mA_1\cup\mA_2\subseteq cl_{\mT^+}(\mA\cup\mA_\mU^+)$, by the same argument we know that $R(o,o'),R(o,o'')\in\mA\cup\mA_\mU^+$.
    Since $\mA,\mA_\mU^+,\mA_1,\mA_2$ are all consistent w.r.t.~$\mT$, none of these four ABoxes can contain both $R(o,o')$ and $R(o,o'')$, and thus we can assume w.l.o.g.\ that $\mA_1$ and $\mA$ contain $R(o,o')$, but not $R(o,o'')$, and $\mA_2$ and $\mA_\mU^+$ contain $R(o,o'')$, but not $R(o,o')$.
    However, by~\ref{def:deletion_abox:cond_a_plus_minus}, $R(o,o'')\in\mA_\mU^+$ implies that $R(o,o'')\in cl_\mT(\mA_1)$, which together with $R(o,o')\in\mA_1$ shows that $\langle\mT,\mA_1\rangle$ is inconsistent.
    Since this contradicts~\ref{def:deletion_abox:consistency}, this case is impossible.

    For A2, we know that $\alpha=R_2(o,o')$, $R_1 \sqsubseteq R_2\in\mT^*$, and $R_1(o,o')$ is inferred after $\le m$ rule applications from $\langle\mT,\mA_1\cup\mA_2\rangle$.
    By induction, we obtain that $R_1(o,o')\in cl_\mT(\mA_1)\cup cl_\mT(\mA_2)$, and thus also $R_2(o,o')\in cl_\mT(\mA_1)\cup cl_\mT(\mA_2)$ via~A2.
    The arguments for~A3 and~A4 are analogous.

    For A5, we have $\alpha=B(o)$, $\tau = \bigsqcap_{i=1}^k B_i \sqsubseteq B \in \mT^*$, and $B_1(o), \dots, B_k(o)$ are inferred after $\le m$ rule applications from $\langle\mT,\mA_1\cup\mA_2\rangle$.
    By induction, we have $\min_\tau\big(\textit{left}(\tau)(o) \setminus cl_\mT(\mA_\mU^\textit{ins})\big)\in cl_\mT(\mA_1)\cup cl_\mT(\mA_2)$.
    Moreover, since $\mA_1\cup\mA_2\subseteq cl_{\mT^+}(\mA\cup\mA_\mU^+)$, we have $B_1(o),\dots,B_k(o)\in cl_{\mT^+}(\mA\cup\mA_\mU^+)$.
    By~\ref{def:deletion_abox:min_element_deletion}, this implies that $B(o)\in cl_\mT(\mA_1)\cup cl_\mT(\mA_2)$.
    
    This concludes the proof of the claim.
    \end{proof}

    We now show that $\mA_1\cup\mA_2$ satisfies Conditions~\ref{def:deletion_abox:consistency}--\ref{def:deletion_abox:min_element_deletion}.
    For \ref{def:deletion_abox:consistency}, by consistency of $\langle\mT,\mA_1\rangle$ and $\langle\mT,\mA_2\rangle$ and Lemma~\ref{lem:dl_horn_correctness}, we know that no assertion of the form~$\bot(o)$ can be in $cl_\mT(\mA_1)\cup cl_\mT(\mA_2)=cl_\mT(\mA_1\cup\mA_2)$, which shows that $\langle\mT,\mA_1\cup\mA_2\rangle$ is consistent.
    For \ref{def:deletion_abox:cond_a_plus_minus}, by the claim we have $\mA_\mU^+\subseteq cl_\mT(\mA_1)\subseteq cl_\mT(\mA_1\cup\mA_2)$ and $\mA_\mU^-\cap cl_\mT(\mA_1\cup\mA_2)=\mA_\mU^-\cap\big(cl_\mT(\mA_1)\cup cl_\mT(\mA_2)\big)=\emptyset$, since $\mA_1$ and $\mA_2$ satisfy \ref{def:deletion_abox:cond_a_plus_minus}.
    Finally, for \ref{def:deletion_abox:min_element_deletion}, consider $\tau = \bigsqcap_{i=1}^k B_i \sqsubseteq B \in \mT^*$ with $\langle \mT, \mA_1\cup\mA_2 \rangle \not\models B(o)$ and $\langle \mT^+, \mA \cup \mA_\mU^\textit{ins} \rangle \models \{ B_1(o), \dots, B_k(o) \}$.
    Then also $\langle\mT,\mA_1\rangle\not\models B(o)$ and $\langle\mT,\mA_2\rangle\not\models B(o)$, and thus by \ref{def:deletion_abox:min_element_deletion} and the claim we have $\min_\tau\big(\textit{left}(\tau)(o) \setminus cl_\mT(\mA_\mU^\textit{ins})\big)\notin cl_\mT(\mA_1)\cup cl_\mT(\mA_2)=cl_\mT(\mA_1\cup\mA_2)$.
\end{proof}

% \begin{lemma}\label{lem:conj:chain_of_axioms_t_star}
%     $R \sqsubseteq R' \in cl(\mT)$ implies the existence of a chain of axioms $R \sqsubseteq R_1 \sqsubseteq \dots R_q \sqsubseteq R' \in \mT^*$.
% \end{lemma}
% \begin{proof}
%     Proof via induction on the number of rule applications from Figure \ref{fig:completion_rules} that infers $R \sqsubseteq R'$.
%     In the inductive base, the claim is trivial since $R \sqsubseteq R' \in \mT$.
%     In the inductive step, assume that up to $n$, $R_1 \sqsubseteq R_2$ inferred in $n$ rounds of rule applications implies the existence of a chain of axioms $R_1 \sqsubseteq R'_1 \sqsubseteq \dots \sqsubseteq R'_q \sqsubseteq R_2 \in \mT^*$.
%     For $R \sqsubseteq R'$ inferred after $n+1$ rounds, it is derivable from the following rules from Figure \ref{fig:completion_rules}: T1, T2, and T3.
%     For T1, the claim is trivial by the definition of $\mT^*$.
%     For T2 and T3, the claim follows directly from the inductive assumption.       
% \end{proof}
% 

\subsection{Construction of $\mRc$ for Example \ref{ex:assembly_problem}}

We give an exemplary construction of the stratified Datalog$^\neg$ program~$\mRc$ for Example \ref{ex:assembly_problem}.
Recall that program~$\mRc$ will derive facts of the forms $\ins{X}{\vec{o}}$ and $\del{X}{\vec{o}}$, which encode the actual insertion and deletion operations that have to be executed on~$\mA$ to obtain~$\mA'$.

\begin{example}\label{ex:assembly_datalog_program}
    Following Example~\ref{ex:assembly_action_effects}, the effects of $\ex{inspectD}(p,d_1)$ construct the update $\mU_\textit{i} = \{ \textit{ins}(\ex{bDisplayIn}(d_1,p)), \textit{ins}(\ex{Inspected}(p)) \}$.
    For our stratified Datalog$^\neg$ program, the input ABox and update are encoded into the initial dataset $D_\textit{i}= \mA_\textit{ex} \cup \{ \insreq{\ex{bDisplayIn}}{d_1,p}, \insreq{\ex{Inspected}}{p} \}$, where the prefix~$\insreq{}{}$ encodes $\mA_{\mU_\textit{i}}^\textit{ins}$ (similarly, $\delreq{}{}$ encodes $\mA_{\mU_\textit{i}}^\textit{del}$).
    Direct insertion requests are translated to facts with prefix $\inAadd{}{}$, which we use to compute $cl_{\mT^+}(\mA^\textit{ins}_{\mU_\textit{i}}$). Using this, we derive the final instruction for insertion (via the prefix $\ins{}{}$), if the fact is absent from the ontology:
    \begin{align*}
        \inAadd{\ex{bDisplayIn}}{x,y} \leftarrow{} & \insreq{\ex{bDisplayIn}}{x,y} \\
        \ins{\ex{bDisplayIn}}{x,y} \leftarrow{} & \lnot \ex{bDisplayIn}(x,y), \\
        & \inAadd{\ex{bDisplayIn}}{x,y}
    \end{align*}
    Furthermore, $\ins{\ex{Inspected}}{p}$ can be derived analogously, which yields the ABox $\mA'_\textit{ex} = \mA_\textit{ex} \cup \{ \ex{bDisplayIn}(d_1,p),$ $\ex{Inspected}(p) \}$.
    
    Subsequently, the effects of $\ex{replaceD}(p,d_2)$ correspond to the update $\mU_\textit{r} = \{ \textit{del}(\ex{Inoperable}(p)), \textit{ins}(\ex{displayIn}(d_2,p)) \}$.
    Similar to~$D_\textit{i}$, the input ABox and update are encoded into $D_\textit{r}= \mA'_\textit{ex} \cup \{ \delreq{\ex{Inoperable}}{p}, \insreq{\ex{displayIn}}{d_2,p} \}$.
    We first compute $cl_{\mT^+}( \mA'_\textit{ex} \cup \mA_{\mU_\textit{r}}^\textit{ins})$ using the prefix $\inAorAadd{}{}$.
    For instance, $\inAorAadd{\ex{bDisplayIn}}{d_1,p}$ encodes the fact that $\ex{bDisplayIn}(d_1,p)$ is entailed by $\langle \mT^+,  \mA'_\textit{ex} \cup  \mA^\textit{ins}_{\mU_\textit{r}} \rangle$. These predicates are initialized from the facts in~$ \mA'_\textit{ex} \cup \mA_{\mU_\textit{r}}^\textit{ins}$ and then propagated to complex roles and concepts:
    \begin{align*}
        \inAorAadd{\ex{bDisplayIn}}{x,y} & \leftarrow \ex{bDisplayIn}(x,y) \\
        \inAorAadd{\ex{bDisplayIn}}{x,y} & \leftarrow \insreq{\ex{bDisplayIn}}{x,y} \\
        \inAorAadd{\ex{bDisplayIn^-}}{y,x} & \leftarrow \inAorAadd{\ex{bDisplayIn}}{x,y} \\
        \inAorAadd{\exists \smash{\ex{bDisplayIn}^-}}{x} & \leftarrow \inAorAadd{\ex{bDisplayIn}^-}{x,y}
    \end{align*}
    Thus, we can derive that $\ex{\exists bDisplayIn^-}(p)$ is entailed.
    Moreover, TBox axioms such as $\ex{\exists bDisplayIn}^- \sqsubseteq \ex{HasErr}$ are encoded into rules to derive that $\ex{HasErr}(p)$ is entailed:
    \begin{align*}
        \inAorAadd{\ex{HasErr}}{x} \leftarrow \inAorAadd{\ex{\exists bDisplayIn}^-}{x}
    \end{align*}
    Similarly, we can obtain $\inAorAadd{\ex{FullyEquipped}}{p}$ from $\ex{displayIn}(d_1,p)$ and $\ex{batteryIn}(b,p)$ in~$ s$.
    Additionally, predicates of the form $\inAadd{X}{\Vec{o}}$ encode $X(\Vec{o}) \in cl_{\mT^+}( s^\textit{ins}_{\mU_\textit{r}})$ and are propagated like $\inAorAadd{}{}$, but initialized only from $\insreq{}{}$.

    Next, we derive which facts have to be deleted to satisfy \ref{def:deletion_abox:consistency}, \ref{def:deletion_abox:cond_a_plus_minus}, and \ref{def:deletion_abox:min_element_deletion}, using the prefix $\delclosure{}{}$.
    These facts are initialized from $\mA^\textit{del}_{\mU_\textit{r}}$:
    \begin{align*}
        \delclosure{\ex{Inoperable}}{x} \leftarrow{} \delreq{\ex{Inoperable}}{x}
    \end{align*}
    Similar to before, we propagate this information along the TBox axioms; however, the direction is reversed, since we consider \emph{non}-entailment of facts.
    Due to $\tau = \ex{HasErr} \sqcap \ex{FullyEquipped} \sqsubseteq \ex{Inoperable}$, deleting $\ex{Inoperable}(p)$ triggers the deletion of the least preferred fact from the left-hand side, for which we use the prefix $\mininc{}{}{}$ (cf.~\ref{def:deletion_abox:min_element_deletion}):\footnote{Since the priority is encoded by the order of concepts on the left-hand side, $\ex{HasErr}$ and $\ex{FullyEquipped}$ would swap places in these rules if $\tau$ were $\ex{FullyEquipped} \sqcap \ex{HasErr} \sqsubseteq \ex{Inoperable}$.}
    \begin{align*}
        \mininc{\ex{HasErr}}{\tau}{x} \leftarrow{} & \lnot \inAadd{\ex{HasErr}}{x},{} \notag \\
        & \inAorAadd{\ex{HasErr}}{x}\\
        \mininc{\ex{FullyEquipped}}{\tau}{x} \leftarrow{} & \inAadd{\ex{HasErr}}{x},\notag \\
        & \lnot \inAadd{\ex{FullyEquipped}}{x},{} \notag \\
        & \inAorAadd{\ex{FullyEquipped}}{x}
    \end{align*}
    In our scenario, $\ex{HasErr}$ is not entailed by $\langle\mT^+, \mA_{\mU_\textit{r}}^\text{ins}\rangle$, and thus only the first rule fires to derive $\mininc{\ex{HasErr}}{\tau}{p}$, which then propagates the deletion of $\ex{Inoperable}(p)$ backwards through~$\tau$:
    \begin{align*}
        \delclosure{\ex{HasErr}}{x} \leftarrow{} & \delclosure{\ex{Inoperable}}{x}, \\
        & \mininc{\ex{HasErr}}{\tau}{x}, \\
        & \inAorAadd{\ex{FullyEquipped}}{x}
    \end{align*}
    Due to $\exists \ex{bDisplayIn}^-\sqsubseteq\ex{HasErr}$, the fact $\delclosure{\ex{HasErr}}{p}$ then leads to $\delclosure{\ex{\exists bDisplayIn^-}}{p}$ similar to $\tau$, which propagates to $\delclosure{\ex{bDisplayIn^-}}{p,d_1}$ and $\delclosure{\ex{bDisplayIn}}{d_1,p}$:
    \begin{align*}
        \delclosure{\ex{bDisplayIn}^-}{x,y} \leftarrow{} & \inAorAadd{\ex{bDisplayIn^-}}{x,y}, \\
        & \delclosure{\exists \ex{bDisplayIn}^-}{x} \\
        \delclosure{\ex{bDisplayIn}}{x,y} \leftarrow{} & \delclosure{\ex{bDisplayIn}^-}{y,x}
    \end{align*}
    The final deletion requires an additional membership check in~$ \mA'_\textit{ex}$:
    \begin{align*}
        \del{\ex{bDisplayIn}}{x,y} \leftarrow{} & \delclosure{\ex{bDisplayIn}}{x,y}, \\
        & \ex{bDisplayIn}(x,y)
    \end{align*}

    We also use the special predicate $\incompatibleupdate$ to detect impossible update requests (cf.\ Theorem~\ref{theo:conj:update_result}), for example using rules like
    \begin{align*}
        \incompatibleupdate \leftarrow{} & \delclosure{\ex{HasErr}}{x}, \inAadd{\ex{HasErr}}{x}
    \end{align*}
    Since Definition~\ref{def:deletion_abox} requires the updated ABox to be a maximal subset of $cl_{\mT^+}( \mA'_\textit{ex} \cup  \mA^\textit{ins}_{\mU_\textit{r}})$, in the final step we ensure that the entailment of $\ex{WarrantyClaim}(p)$ via $\tau' = \ex{Inoperable} \sqcap \ex{Warranty} \sqsubseteq \ex{WarrantyClaim}$ is retained since $\ex{Inoperable}(p)$ (to be deleted) and $\ex{Warranty}(p)$ are entailed.
    To do this, we first check for the entailment of $\ex{WarrantyClaim}(p)$ via $\inAorAadd{\ex{Inoperable}}{p}$ and $\inAorAadd{\ex{Warranty}}{p}$.
    If this is the case, then we derive the auxiliary predicate $\preins{\tau'}{p}$ as follows:
    \begin{align*}
        \preins{\tau'}{x} \leftarrow{} & \inAorAadd{\ex{Inoperable}}{x}, \\
        & \inAorAadd{\ex{Warranty}}{x}, \\
        & \lnot \delclosure{\ex{WarrantyClaim}}{x}
    \end{align*}
    If additionally any fact from the left-hand side is deleted, we mark $\ex{WarrantyClaim}$ for insertion using the prefix $\insclosure{}{}$:
    \begin{align*}
        \insclosure{\ex{WarrantyClaim}}{x} \leftarrow{} & \delclosure{\ex{Inoperable}}{x}, \\
        & \preins{\tau'}{x} 
    \end{align*}
    Afterwards, we check that $\ex{WarrantyClaim}(p)$ is not already in~$ \mA'_\textit{ex}$:
    \begin{align*}
        \ins{\ex{WarrantyClaim}}{x} \leftarrow{} & \insclosure{\ex{WarrantyClaim}}{x},\\
        & \lnot \ex{WarrantyClaim}(x)
    \end{align*}
    We now demonstrate the effect of $\insreq{\ex{displayIn}}{d_2,p}$ under our new semantics.
    Similar to before, we derive $\inAadd{\ex{displayIn^-}}{p,d_2}$.
    Since $\ex{displayIn}^-$ is functional, $\ex{displayIn^-}(p,d_1)$ and $\ex{displayIn^-}(p,d_2)$ are mutually exclusive.
    Thus, we need to remove the fact $\ex{displayIn^-}(p,d_1)$ to retain consistency (\ref{def:deletion_abox:consistency}):
    % \stefan{But we remove $\ex{displayIn}(d_1,p)$ and not $\ex{displayIn}^-(p,d_1)$!}
    \begin{align*}
        \delclosure{\ex{displayIn}^-}{x,z} \leftarrow{} & \inAadd{\ex{displayIn}^-}{x,y},\\
        & \ex{displayIn}^-(x,z),\ y \neq z
    \end{align*}
    Analogous to $\ex{bDisplayIn}^-$, $\delclosure{\ex{displayIn^-}}{p,d_1}$ then propagates to $\delclosure{\ex{displayIn}}{d_1,p}$, from which we obtain the deletion of $\ex{displayIn}(d_1,p)$ via $\del{}{}$-rules.
    Similar to before, we can also detect an impossible update via rules like
    \begin{align*}
        \incompatibleupdate \leftarrow{} & \inAadd{\ex{displayIn}^-}{x,y}, \\
        & \inAadd{\ex{displayIn}^-}{x,z},\ y \neq z
    \end{align*}
    Finally, we derive $\ins{\ex{displayIn}}{d_2,p}$ while checking for membership in~$ s$, similar to $\ex{WarrantyClaim}$ above:
    \begin{align*}
        \ins{\ex{displayIn}}{x,y} \leftarrow{} & \inAadd{\ex{displayIn}}{x,y}, \lnot \ex{displayIn}(x,y)
    \end{align*}
    The ABox is now updated by removing and inserting facts marked by $\del{}{}$ and $\ins{}{}$, respectively, and thus we obtain $ \mA^*_\textit{ex} =  \mA'_\textit{ex} \cup \{ \ex{WarrantyClaim}(p), \ex{displayIn}(d_2,p) \} \setminus \{ \ex{bDisplayIn}(d_1,p), \ex{displayIn}(d_1,p) \}$.
\end{example}

\subsection{Results}\label{subsec:results}

We dedicate this section to showing the theoretical properties of the program $\mRc$, in particular its correctness \wrt Definition~\ref{def:deletion_abox}.
All missing proofs can be found in the appendix.
We begin by showing that the predicates $\inAadd{X}{}$ and $\inAorAadd{X}{}$ from the first stratum behave as claimed.

Recall that a Datalog$^\neg$ rule is of the form $p(\Vec{x}) \leftarrow \Phi(\Vec{x}, \Vec{y})$; we write $\Phi^+$/$\Phi^-$ to denote the set of positive and negated atoms appearing in~$\Phi$, respectively.

For a term, atom, or rule $\alpha$, a \emph{substitution} $\sigma$ of $\alpha$ is a partial mapping $\alpha\sigma$ from its variables to constants by replacing each occurrence of a variable $x$ in $\alpha$ by $\sigma(x)$. 
If $\alpha\sigma$ contains no variable, then $\alpha\sigma$ is an \emph{instance} of $\alpha$.
For a set of facts $D$ (\emph{dataset}) and a Datalog program $\mR$, the \emph{immediate consequence operator} $T_{\mR}(D) = \{p(\Vec{x}) \sigma \mid p(\Vec{x}) \leftarrow \Phi(\Vec{x},\Vec{y}) \in \mR,\ \Phi^+\sigma  \subseteq D,\ \Phi^-\sigma \cap D = \emptyset \} $ is the set of facts obtained by applying a rule in the program $\mR$ to $D$.
Given a stratification $\lambda = \mathcal{P}_1, \dots, \mathcal{P}_n$, a Datalog$^\neg$ program $\mR$, and a dataset $D$, we define for each $i \in \{1, \dots, n \}$ the sequence of datasets: 
$D^\infty_0 = D$,
$D^1_{i} = D^\infty_{i-1}$,
$D^{j+1}_i = D^\infty_{i-1} \cup T_{{\mR}_i}(D^j_i)$,
and $D^\infty_i = \cup_{j\geq1} D^j_i$, where $\mR_i = \{ p_i(\Vec{x}) \leftarrow \Phi(\Vec{x}, \Vec{y}) \in \mR,\ p_i \in \mathcal{P}_i \}$.  
The set $D_n^\infty$ is called the \emph{materialisation} (\emph{evaluation}) of $\mR$ over $D$.
For a fact $p(\Vec{o})$, we say that $\mR$ and $D$ \emph{derive} $p(\Vec{o})$ iff $p(\Vec{o}) \in D^\infty_n$ and write $\mR, D \models p(\Vec{o})$.
Since the materialisation of~$\mR$ over~$D$ is finite and independent of~$\lambda$~\cite{DBLP:books/aw/AbiteboulHV95}, for simplicity we will write $T^1_{\mR}(D),\dots,T^m_{\mR}(D)$ instead of~$D_0^\infty,\dots, D_1^\infty,\dots,D_n^\infty$, pretending that there is a single consequence operator that applies the rules of~$\mR$ in order of stratification.

\begin{restatable}{lemma}{lemmafive}
\label{lem:conj:a_or_a_add}
    For every basic assertion $X(\vec{o})$, the following hold:
    \begin{enumerate}
        \item $\mRc,  D \models \inAorAadd{X}{\Vec{o}}$ iff $X(\Vec{o}) \in cl_{\mT^+}(\mA \cup \mA_\mU^\textit{ins})$.
        \item $\mRc,  D \models \inAadd{X}{\Vec{o}}$ iff $X(\Vec{o}) \in cl_{\mT^+}(\mA_\mU^\textit{ins})$.
    \end{enumerate}
\end{restatable}
\begin{proof}
    \textit{Claim 1}: In the \enquote{only if} direction, we show the claim via induction on $m$, where $m$ is the least number of applications of $T_{\mRc}$ that infer $\inAorAadd{X}{\Vec{o}}$.
    
    In the inductive base, the claim is trivially satisfied since $\mR_\sqcap,  D \not\models \inAorAadd{X}{\Vec{o}}$ for $m = 0$.
    In the inductive step, the inductive assumption is that up to $n$, $\inAorAadd{X'}{\Vec{o}} \in T_{\mRc}^n( D)$ implies $X'(\Vec{o}) \in cl_{\mT^+}(\mA\cup\mA^\textit{ins}_\mU)$.

    For $m = n + 1$, $\inAorAadd{X}{\Vec{o}} \in T_{\mRc}^{n+1}( D)$ implies that it is derived from either Rules~\eqref{rule:conj:in_a}, \eqref{rule:conj:in_a_add}, or \eqref{rule:conj:aux_role_propagate}, \eqref{rule:conj:basic_propagate}.

    If Rule \eqref{rule:conj:in_a} or \eqref{rule:conj:in_a_add} is applied, then $X(\Vec{o})$ or $\inAadd{X}{\Vec{o}}$ are in $ D$, which implies the membership of $X(\Vec{o})$ in either $s$ or $\mA^\textit{ins}_\mU$ by definition of $ D$.
    Hence, $X(\Vec{o})$ $X(\Vec{o}) \in cl_{\mT^+}(\mA\cup\mA^\textit{ins}_\mU)$.

    If Rule \eqref{rule:conj:aux_role_propagate} is applied, then $\inAorAadd{R}{o,o'} \in T^n_{\mRc}( D)$. 
    Since $X(\Vec{o})$ is either $\exists R(o)$, $\exists R^-(o')$, or $R^-(o',o)$, the claim follows directly from the inductive assumption.
    
    If Rule \eqref{rule:conj:basic_propagate} is applied, there are $\bigsqcap_{i=1}^k X_i \sqsubseteq X \in \mT^*$ and $\inAorAadd{X_i}{\Vec{o}} \in T^n_{\mRc}( D)$ for all $1 \leq i \leq k$.
    By the inductive assumption, we have $X_i(\Vec{o}) \in cl_\mT(\mA\cup\mA^\textit{ins}_\mU)$.
    Thus, either Rule A2 or A5 from Figure \ref{fig:completion_rules} can be applied to obtain $X(\Vec{o}) \in cl_{\mT^+}(\mA\cup\mA^\textit{ins}_\mU)$.
    
    In the \enquote{if} direction, we do induction on the number of rule applications $m$ from Figure \ref{fig:completion_rules} for deriving $X(\Vec{o})$ from $\mA\cup\mA_\mU^\textit{ins}$. 

    In the inductive base, $m=0$ implies $X(\Vec{o}) \in\mA \cup\mA^\textit{ins}_\mU$.
    Thus, $X(\Vec{o}) \in  D$ or $\insreq{X}{\Vec{o}}\in  D$.
    Hence, either Rule \eqref{rule:conj:in_a_add} or Rule \eqref{rule:conj:in_a} derives $\inAorAadd{X}{\Vec{o}}$.
    In the inductive step, assume that up to $n$, $X'(\Vec{o})$ derived in $n$ rounds of rule applications from Figure \ref{fig:completion_rules} implies that $\mRc,  D \models \inAorAadd{X'}{\Vec{o}}$.
    We show the claim for $X(\Vec{o})$ derived after $n+1$ rule applications to $(\mA\cup\mA^\textit{ins}_\mU)$ via a case distinction of the last rule applied.
    It suffices to consider only rules A2--A5, as $\mT^+$ contains only positive axioms.
    We use the auxiliary results below to show the rest of the claim:

    \begin{claim}
        For each $\pred{}{} \in \{ \inAadd{}{}, \inAorAadd{}{} \}$,
        if $\bigsqcap_{i=1}^k X_i \sqsubseteq X \in \mT^*$ and $\mRc,  D \models \pred{X_i}{\Vec{o}}$ for all $1 \leq i \leq k$, then $\mRc,  D \models \pred{X}{\Vec{o}}$
    \end{claim}
    
    \begin{proof}[Proof of claim]
        \noindent We do induction on the number~$m$ of rule applications from Figure~\ref{fig:completion_rules} that derives $\bigsqcap_{i=1}^k X_i \sqsubseteq X$ in $\mT^*$.
    
        In the inductive base, $m = 0$ implies $\bigsqcap_{i=1}^k X_i \sqsubseteq X \in \mT \subseteq \mT^*$. Thus, Rule \eqref{rule:conj:basic_propagate} derives $\pred{B}{o}$.
    
        In the inductive step, Assume that for any $\bigsqcap_{i=1}^p X'_i \sqsubseteq X'$ inferred by at most $n$ rule applications from Figure \ref{fig:completion_rules}, we have $\mRc,  D \models \pred{X'_i}{\Vec{o}}$ for all $1 \leq i \leq p$ implies $\mRc,  D \models \pred{X'}{\Vec{o}}$. 
        If $\bigsqcap_{i=1}^k X_i \sqsubseteq X$ is inferred after $n+1$ rule applications, then it is derived by one of the Rules T1, T3, T4, and T7.

        For T1 and T7, the claim is trivial since we either directly have $\mRc,  D \models \pred{B}{o}$ or $\pred{\bot}{o}$ is impossible in $\mRc,  D$.
    
        For T4, Rule \eqref{rule:conj:basic_propagate} derives $\pred{R_1}{\Vec{o}}$, which implies $\mRc,  D \models \pred{\exists R_1}{o}$ by Rule \eqref{rule:conj:aux_role_propagate}.
        Moreover, since $\exists R_1 \sqsubseteq \exists R_2 \in \mT^*$, we again obtain $\pred{\exists R_2}{o}$ by Rule \eqref{rule:conj:basic_propagate}.

        The argument for T3 is similar to that of T4, since $\exists R_1^- \sqsubseteq \exists R_2^- \in \mT^*$.
    \end{proof}

    If Rule A2 or A5 is applied, then the claim follows from the auxiliary results and that $\mRc$ is also defined over $\mT^*$.
    
    For A3 and A4, the claim follows from the auxiliary result and the construction of Rule \eqref{rule:conj:aux_role_propagate}.
   
    \textit{Claim 2}: The proof is analogous to Claim 1, as $\inAadd{}{}$ is propagated similarly in $\mRc$.
\end{proof}

We now focus on the behaviour of $\mRc,  D$ \wrt to the negative axioms in $\mT$, particularly the case where an update is contradictory, as categorized in Theorem \ref{thm:conj:update_existence}.

\begin{lemma}
\label{lem:conj:incompatible_update}
    $\mRc,  D \models \incompatibleupdate$ iff $\mU$ is not compatible with~$\mT$.
\end{lemma}
\begin{proof}
    We first recall from Theorem~\ref{thm:conj:update_existence} that \mU is not compatible with~$\mT$ iff $\langle \mT, \mA_\mU^\textit{ins} \rangle$ is inconsistent or $\mA_\mU^\textit{del} \cap cl_\mT(\mA_\mU^\textit{ins}) \neq \emptyset$.

    In the \enquote{only if} direction, we observe that due to the construction of Rules
    \eqref{rule:conj:incompatible_update_bot}, 
    \eqref{rule:conj:rule_functional_incompatible_update}, 
    \eqref{rule:conj:incompatibleupdate},
    \eqref{rule:conj:disjoint_role_incompatible_update},
    and Lemma~\ref{lem:conj:A6_in_T_star}, it is easy to see that $\mRc,  D \models \incompatibleupdate$ implies the occurrences of one of the following, where all mentioned axioms are non-tautological:
    \begin{enumerate}[label=(iu\arabic*),leftmargin=*]
        \item There is $\bigsqcap_{i=1}^k B_i \sqsubseteq \bot \in cl(\mT)$ where $\mRc,  D \models \inAadd{B_i}{o}$ for all $1 \leq i \leq k$,
        \item There is $\textit{funct } R \in \mT$ where $\mRc,  D \models \{ \insreq{R}{o,o'}, \insreq{R}{o,o''} \}$ and $o' \neq o''$, 
        \item There is $X(\Vec{o})$ s.t.\ $\mRc,  D \models \{ \inAadd{X}{\Vec{o}}, \delreq{X}{\Vec{o}} \}$, and
        \item There is $R \sqsubseteq \lnot R' \in \mT^*$ where $\mRc,  D \models \{ \inAadd{R}{o,o'}, \inAadd{R}{o,o'} \}$.
    \end{enumerate} 
    For (iu1), we have $B_i(o) \in cl_{\mT^+}(\mA_\mU^\textit{ins})$ by Claim 2 of Lemma \ref{lem:conj:a_or_a_add}, which implies $B_i(o) \in cl_{\mT}(\mA_\mU^\textit{ins})$ for all $1 \leq i \leq k$.
    Thus, (iu1) corresponds to the case where $\langle \mT, \mA_\mU^\textit{ins} \rangle$ is inconsistent.
    Similarly, (iu2) also corresponds to inconsistency of $\langle \mT, \mA_\mU^\textit{ins} \rangle$, as $R$ can not be the consequence of other assertions due to $\textit{funct } R \in \mT$.
    By Claim 2 of Lemma \ref{lem:conj:a_or_a_add} and the definition of $ D$, (iu3) corresponds to Item 2 of Theorem \ref{thm:conj:update_existence}.
    For (iu4), we obtain $ \{ R(o,o'), R'(o,o') \} \subseteq cl_\mT(\mA_\mU^\textit{ins})$ by Lemma \ref{lem:conj:a_or_a_add}, which implies inconsistency of $\langle \mT, \mA_\mU^\textit{ins} \rangle$.
    
    In the \enquote{if} direction, if $\langle \mT, \mA_\mU^\textit{ins}\rangle$ is inconsistent, then either 
    (i) $\textit{funct } R \in \mT$, $R(o,o')$ and $R(o,o'')$ are in $\mA_\mU^\textit{ins}$, and $o' \neq o''$;
    (ii) $\bigsqcap_{i=1}^k B_i \sqsubseteq \bot \in cl(\mT)$ and $B_1(o), \dots, B_k(o)$ are in $cl_\mT(\mA_\mU^\textit{ins})$;
    or (iii) $R \sqsubseteq \lnot R' \in cl(\mT)$, $R(o,o')$ and $R'(o,o')$ are in $cl_\mT(\mA_\mU^\textit{ins})$.
    For (i) and (ii), we directly see the correspondence to (iu1) and (iu2), respectively.
    Suppose now $\langle \mT, \mA_\mU^\textit{ins} \rangle$ is consistent and $\mA_\mU^\textit{del} \cap cl_\mT(\mA_\mU^\textit{ins}) \neq \emptyset$.  
    Then, this implies that $\mA_\mU^\textit{del} \cap cl_{\mT^+}(\mA_\mU^\textit{ins}) \neq \emptyset$, from which we obtain (iu3) directly by Claim 2 of Lemma \ref{lem:conj:a_or_a_add}.
    
    For (iu4), we show that $R \sqsubseteq \lnot R' \in cl(\mT)$, $R(o,o')$ and $R'(o,o')$ are in $cl_\mT(\mA_\mU^\textit{ins})$ implies $\mRc,  D \models \incompatibleupdate$ via induction on number $m$ of rule applications from Figure \ref{fig:completion_rules} that infers $R \sqsubseteq \lnot R'$.

    \noindent\textbf{Inductive base}: $m=0$ implies $R \sqsubseteq \lnot R' \in \mT$ and thus $\mRc,  D \models \incompatibleupdate$ via Rule \eqref{rule:conj:disjoint_role_incompatible_update}. 

    \noindent\textbf{Inductive step}: The inference of $R \sqsubseteq \lnot R'$ implies the application of either Rule T2, T3B, T6, or T7.
    If T2 is applied, then there are $R \sqsubseteq R''$ and $R'' \sqsubseteq \lnot R'$.
    Thus, by the inductive assumption and Lemma \ref{lem:conj:A6_in_T_star}, the claim follows.
    If T3B or T6 is applied, then we obtain the claim directly from the inductive assumption.
    If T7 is applied, then there is $\exists R \sqcap \exists R' \sqsubseteq \bot \in cl(\mT)$ and $\{ \exists R(o), \exists R'(o) \} \in cl_\mT(\mA_\mU^\textit{ins})$ by Rule A4.
    Thus, by (ii), we obtain $\mRc,  D \models \incompatibleupdate$, which concludes the proof.
\end{proof}

From now on, we assume that $\mRc,  D \not\models \incompatibleupdate$, \ie by Theorem~\ref{thm:conj:update_existence} there exists an ABox $\mA'$ such that $ s \xrightarrow{\mT,\prec}_{\mT}  \mA'$.
In particular, this means that $ \mA_\mU^\textit{ins}$ is consistent, \ie $cl_{\mT^+}( \mA_\mU^\textit{ins})=cl_\mT( \mA_\mU^\textit{ins})$.
Thus, we can now also show that the predicates $\mininc{X_i}{\tau}{}$ behave as expected, \ie they check whether an assertion $X_i(o)$ is the minimal element to be deleted \wrt an axiom $\tau$ and $ \mA_\mU^\textit{ins}$ (see Definition~\ref{def:deletion_abox}).
% Below, we demonstrate this relation formally.
\begin{restatable}{lemma}{lemmasix}
\label{lem:conj:mininc_property}
    For $\tau \in \mT^*$, we have $\mRc,  D \models \mininc{X_i}{\tau}{\Vec{o}}$ iff $X_i(\Vec{o}) = \min_\tau\big(\textit{left}(\tau)(\Vec{o}) \setminus cl_\mT( \mA_\mU^\textit{ins})\big)$.
\end{restatable}
\begin{proof}
    Since such facts can only be derived by Rule~\eqref{rule:conj:mininc}, we have
    $\mRc,  D \models \mininc{X_i}{\tau}{\Vec{o}}$ iff $\inAadd{X_1}{\Vec{o}}, \dots, \inAadd{X_{i-1}}{\Vec{o}}$ are entailed by $\mRc,  D$ while $\inAadd{X_i}{\Vec{o}}$ is not.
    By Claim 2 of Lemma \ref{lem:conj:a_or_a_add}, this is equivalent to $X_1(\Vec{o}), \dots, X_{i-1}(\Vec{o}) \in cl_\mT(\mA^\textit{ins}_\mU)$ and $X_i(\Vec{o}) \notin cl_\mT(\mA^\textit{ins}_\mU)$, which in turn is equivalent to
    $\min(\textit{left}(\tau)(\Vec{o}) \setminus cl_\mT(\mA^\textit{ins}_\mU)) = X_i(\Vec{o})$.
\end{proof}

Now, let \textit{del} be the set of all $X(\Vec{o})$ such that $\mRc,  D \models \del{X}{\Vec{o}}$ and let \textit{ins} be defined similarly for $\ins{X}{\Vec{o}}$.
Then $ \mA^*$ is the ABox obtained from $ s$ by removing all assertions in \textit{del} and inserting all assertions in \textit{ins}, \ie $ \mA^* := ( \mA \setminus \textit{del}) \cup \textit{ins}$.
Intuitively, $ \mA^*$ is the unique updated ABox (up to logical equivalence) according to Theorem~\ref{thm:conj:update_existence}.
To show this, we first prove that \textit{ins} and \textit{del} are disjoint, \ie we do not add and delete the same fact concurrently.

\begin{restatable}{lemma}{lemmaeight}
\label{lem:conj:add_and_del_disjointness}
    $\emph{\textit{ins}} \cap \emph{\textit{del}} = \emptyset$.
\end{restatable}
\begin{proof}
    Assume the contrary that there is $X(\Vec{o}) \in \textit{ins} \cap \textit{del}$.
    By Rule \eqref{rule:conj:fund_del_x_request}, we have $\mRc,  D \models \delclosure{X}{\Vec{o}}$.
    Moreover, $X(\Vec{o}) \in \textit{ins}$ implies the application of either Rule \eqref{rule:conj:ins_x_closure_2} or \eqref{rule:conj:ins_x_request}.

    If Rule \eqref{rule:conj:ins_x_closure_2} is applied, then $\mRc,  D \models \insclosure{X}{\Vec{o}}$, which implies the application of either Rule 
    \eqref{rule:conj:ins_closure_with_pref} or \eqref{rule:conj:pre_ins_closure_for_role}.
    If Rule \eqref{rule:conj:ins_closure_with_pref} is applied, then there is $\tau = \bigsqcap_{i=1}^k X_i \sqsubseteq X \in \mT^*$ and $\mRc,  D \models \preins{\tau}{\Vec{o}}$.
    Thus, by Rule \eqref{rule:conj:pre_ins_closure} that derives $\preins{\tau}{\Vec{o}}$, we obtain $\mRc,  D \not\models \delclosure{X}{\Vec{o}}$, which is a contradiction.
    If Rule \eqref{rule:conj:pre_ins_closure_for_role} is applied, then $\insclosure{X}{\Vec{o}} = \insclosure{\exists R}{o}$ for some role~$R$ and constant~$o$.
    Thus, we again have $\mRc,  D \not\models \delclosure{\exists R}{o}$ by construction of the rule.
    
    If Rule \eqref{rule:conj:ins_x_request} is applied, then $\insreq{X}{\Vec{o}} \in  D$ and thus $\mRc,  D \models \inAadd{X}{\Vec{o}}$ due to Rule \eqref{rule:conj:in_a_add}.
    However, by Lemma \ref{lem:conj:incompatible_update} and Rule \eqref{rule:conj:incompatibleupdate}, this violates Item 2 of Theorem \ref{thm:conj:update_existence}.
\end{proof}

We can use this to show that $ \mA^*$ complies with all deletions required by the predicates $\delclosure{X}{}$.

\begin{lemma}
\label{lem:conj:del_closure_implies_not_in_a_star}
    Let $X(\Vec{o}) \in cl_{\mT^+}( \mA\cup  \mA_\mU^\textit{ins})$.
    Then, $\mRc,  D \models \delclosure{X}{\Vec{o}}$ iff $\langle \mT,  \mA^* \rangle \not\models X(\Vec{o})$.
\end{lemma}
\begin{proof}
    "$\Rightarrow$": Proof by contraposition:
    Suppose $\langle \mT,  \mA^* \rangle \models X(\Vec{o})$, we show that $\mRc,  D \not\models \delclosure{X}{\Vec{o}}$ via induction on the number of rule applications $m$ from Figure \ref{fig:completion_rules} to $\langle \mT,  \mA^* \rangle$ that infers $X(\Vec{o})$.

    \noindent\textbf{Inductive base}: $m = 0$ implies $X(\Vec{o}) \in  \mA^*$.
    Hence, $X(\Vec{o}) \not\in \verb|del|$, meaning that $\mRc,  D$ does not entail $\del{X}{\Vec{o}}$ and, subsequently $\delclosure{X}{\Vec{o}}$ by Rules \eqref{rule:conj:fund_del_x_closure}.

    \noindent\textbf{Inductive step}: Assume that up to $n$, $X'(\Vec{o})$ inferred in $n$ rounds of rule applications implies that $\mRc,  D \not\models \delclosure{X'}{\Vec{o}}$.
    Moreover, since $ \mA^* = (\mA \setminus \verb|del|) \cup \verb|ins|$ and \verb|ins| and \verb|del| are disjoint, it is easy to see that $\langle \mT,  \mA^* \rangle \models X'(\Vec{o})$ implies $X'(\Vec{o}) \in cl_{\mT^+}( \mA\cup  \mA_\mU^\textit{ins})$.
    Suppose now $X(\Vec{o})$ is inferred after $n+1$ rounds of rule applications, then it is derived from either A2, A3, A4, or A5.

    If A2 is applied, then there is $X'(\Vec{o})$ derived in $n$ rounds of rule applications and $\tau = X' \sqsubseteq X \in \mT^*$.
    By the inductive assumption, we have $\mRc,  D \not\models \delclosure{X'}{\Vec{o}}$.
    Observe that in Rule \eqref{rule:conj:del_with_preference_positive} and we have $\delclosure{X'}{\Vec{o}} \leftarrow{} \delclosure{X}{\Vec{o}} , \mininc{X'}{\tau}{\Vec{o}} , \inAorAadd{X'}{\Vec{o}}$. 
    Since $\mRc,  D \models \mininc{X'}{\tau}{\Vec{o}}$, by (iu3) of Lemma \ref{lem:conj:incompatible_update}, we know that $\mRc,  D \models \delclosure{X}{\Vec{o}}$ would infer $\delclosure{X'}{\Vec{o}}$.
    Thus, $\mRc,  D \not\models \delclosure{X}{\Vec{o}}$.

    If A3 is applied, then the claim follows directly from the inductive assumption and Rule \eqref{rule:conj:del_p_minus}.

    If A4 is applied, then $X(\Vec{o}) = \exists R(o)$ for some constant $o$ and $R(o,o')$ is inferred in $n$ rounds of rule applications.
    By construction of Rule \eqref{rule:conj:del_exists_r_to_r}, we have $\delclosure{R}{o,o'} \leftarrow {} \inAorAadd{R}{o,o'} , \delclosure{\exists R}{o}$.
    Hence, similar to A2, it follows from the inductive assumption that $\mRc,  D \not\models \delclosure{\exists R}{o}$.

    If A5 is applied, then $X(\Vec{o}) = B(o)$ and there is $\tau = \bigsqcap_{i=1}^k B_i \sqsubseteq B \in \mT^*$ s.t.\ $B_i(o) \in cl_{\mT^+}( \mA\cup  \mA_\mU^\textit{ins})$ for all $1 \leq i \leq k$.
    By construction of Rule \eqref{rule:conj:del_with_preference_positive}, for each $i \in \{1, \dots, k \}$, we have
    \begin{align*}
        \delclosure{B_i}{Y} \leftarrow{} & \delclosure{X}{Y} ,\ \mininc{B_i}{\tau}{Y} ,{} \\
        & \inAorAadd{B_i}{Y} , \dots ,{} \\
        & \inAorAadd{B_k}{Y} 
    \end{align*}
    By Rule \eqref{rule:conj:incompatible_update_bot}, Lemma \ref{lem:conj:a_or_a_add}, and the assumption that $\mRc,  D \not\models \incompatibleupdate$, there must be a~$B_i$ such that $\mRc,  D \models \mininc{B_i}{\tau}{o}$.
    Hence, analogously to A4 and A2, the rest of the proof for this direction follows directly from the inductive assumption.

    "$\Leftarrow$": Proof via induction on the number of rule applications $m$ from Figure \ref{fig:completion_rules} that derive $X(\Vec{o})$ from $\langle \mT^+,~ \mA\cup  \mA_\mU^\textit{ins} \rangle$.
    
    \noindent\textbf{Inductive base}: If $m = 0$, then $X(\Vec{o})\in \mA\cup  \mA_\mU^\textit{ins}$.
    If $X(\Vec{o}) \in  s$, then since $ \mA^* = (\mA \setminus \verb|del|) \cup \verb|ins|$ and $\langle\mT, \mA^*\rangle\not\models X(\Vec{o})$, we must have $X(\Vec{o}) \in \verb|del|$, which implies $\mRc,  D \models \delclosure{X}{\Vec{o}}$ due to Rule \eqref{rule:conj:fund_del_x_closure}.
    It is impossible that $X(\Vec{o})\in \mA_\mU^\textit{ins}\setminus s$, since that would imply $X(\Vec{o})\in\textit{ins}$ by Rule~\eqref{rule:conj:ins_x_request}, which contradicts the assumption that $\langle\mT, \mA^*\rangle\not\models X(\Vec{o})$.

    \noindent\textbf{Inductive step}: The inductive assumption is that up to $n$, if $X'(\Vec{o})$ is inferred in $n$ rounds of rule applications (\wrt $\langle \mT^+,  \mA\cup  \mA_\mU^\textit{ins} \rangle$) and $\langle \mT,  \mA^* \rangle \not\models X'(\Vec{o})$, then $\mRc,  D \models \delclosure{X'}{\Vec{o}}$.
    Below, we suppose the contrary that $\mRc,  D \not\models \delclosure{X}{\Vec{o}}$ and show that this leads to a contradiction.
    Consider the derivation of $X(\Vec{o})$ in round $n+1$, which implies the application of either rule A2, A3, A4, or A5.

    For A5, we have $X(\Vec{o}) = B(o)$ for some basic concept $B$ and there is $\tau = \bigsqcap_{i=1}^k B_i \sqsubseteq B \in \mT^*$ where $B_i(o)$ is derived in at most $n$ rounds of rule applications, for all $1 \leq i \leq k$.
    By Lemma \ref{lem:conj:a_or_a_add}, $B_i(o) \in cl_{\mT^+}( \mA\cup  \mA_\mU^\textit{ins})$ implies $\mRc,  D \models \inAorAadd{B_i}{o}$ for all $1 \leq i \leq k$.
    Since $\langle\mT, \mA^*\rangle\not\models B(o)$, there is a~$B_i$ such that $\langle \mT,  \mA^* \rangle \not\models B_i(o)$.
    By the inductive assumption, we have $\mRc,  D \models \delclosure{B_i}{o}$.
    
    Recall that $\mRc$ contains Rule~\eqref{rule:conj:pre_ins_closure} and~\eqref{rule:conj:ins_closure_with_pref}:
    \begin{align*}
        \preins{\tau}{Y} \leftarrow{} & \inAorAadd{B_1}{Y}, \dots,{} \\
        & \inAorAadd{B_k}{Y} ,\ \lnot \delclosure{B}{Y} \\ 
        \insclosure{B}{Y} \leftarrow{} & \delclosure{B_i}{Y} ,\ \preins{\tau}{Y}
    \end{align*}
    
    Thus, we have $\mRc,  D \models \preins{\tau}{o}$ and $\mRc,  D \models \insclosure{B}{o}$.
    Hence, $\mRc,  D \models \ins{B}{o}$ by Rule \eqref{rule:conj:ins_x_closure_2}, which means that $B(o) \in \verb|ins| \subseteq  \mA^*$, which is again a contradiction.

    For A2, the argument is analogous to that of A5.

    For A3, we have $X = R^-(o',o)$ and that $R(o,o')$ is derived in $n$ rounds of rule applications from Figure \ref{fig:completion_rules}.
    By the inductive assumption, we have $\mRc,  D \models \delclosure{R}{o,o'}$, from which we obtain $\delclosure{R^-}{o',o}$ via Rule \eqref{rule:conj:del_p_minus}.

    Last, if A4 is applied, then there is $R(o,o')$ derived in $n$ rounds of rule application from Figure \ref{fig:completion_rules} with $X = \exists R$.
    Thus, $\langle \mT,  \mA^* \rangle \not\models \exists R(o)$ implies $\langle \mT,  \mA^* \rangle \not\models R(o,o')$.
    Hence, by the inductive assumption, we have $\mRc,  D \models \delclosure{R}{o,o'}$.
    Next, recall Rule \eqref{rule:conj:pre_ins_closure_for_role}:
    \begin{align*}
        \insclosure{\exists R}{Y_1} \leftarrow{} & \delclosure{R}{Y_1,Y_2} ,{}\\
        & \inAorAadd{R}{Y_1, Y_2} ,\ \lnot \delclosure{\exists R}{Y_1}
    \end{align*}
    Since $\langle \mT^+,  \mA\cup  \mA_\mU^\textit{ins} \rangle \models R(o,o')$, we have $\mRc,  D \models \inAorAadd{R}{o,o'}$ by Claim 1 of of Lemma \ref{lem:conj:a_or_a_add}.
    The rest of the argument is similar to that of A5.
\end{proof}

We use this result to argue that $\delclosure{}{}$ \enquote{pinpoints} all assertions violating \ref{def:deletion_abox:consistency}, \ref{def:deletion_abox:cond_a_plus_minus}, and \ref{def:deletion_abox:min_element_deletion}.

Recall that our semantics is actually defined using the maximal subset of $cl_{\mT^+}( \mA\cup  \mA_\mU^\textit{ins})$ satisfying these three properties (see Definition~\ref{def:deletion_abox}).
We will show that this set is exactly $ \mA' = cl_{\mT^+}( \mA\cup  \mA_\mU^\textit{ins}) \setminus \textit{del}$, which, however, is equivalent to the ABox~$ \mA^*$ computed by $\mRc$ over~$ D$.

\begin{lemma}
\label{lem:conj:update_with_a_closure}
    $ \mA^*$ and $ \mA'$ are equivalent w.r.t.~$\mT$.
    % $\langle \mT,  \mA^* \rangle \models X(\Vec{o})$ iff $\langle \mT,  \mA' \rangle \models X(\Vec{o})$.
\end{lemma}
\begin{proof}
    % Since $\verb|del|$ and $\verb|add|$ are disjoint, we consider instead $( \mA \setminus \verb|del|) \cup  \mA_\mU^\textit{ins}$, which is equivalent to $ \mA^* = ( \mA\cup  \mA_\mU^\textit{ins}) \setminus \verb|del|$.
    In the \enquote{only if} direction, it suffices to show that $X(\Vec{o}) \in  \mA^*$ implies $X(\Vec{o}) \in  \mA'$.
    Recall that $ \mA^* = ( \mA \setminus \verb|del|) \cup \verb|ins|$.
    We consider the membership of $X(\Vec{o})$ in either $ \mA\setminus\textit{del}$ or \verb|ins|.
    If $X(\Vec{o}) \in  \mA\setminus\textit{del}$, then it is also in $cl_\mT( \mA)\setminus\textit{del}$.
    If $X(\Vec{o}) \in \verb|ins|$, then we observe that only Rules \eqref{rule:conj:ins_x_request} and \eqref{rule:conj:ins_x_closure_2} derive $\ins{X}{\Vec{o}}$ in $\mRc$.
    
    For Rule \eqref{rule:conj:ins_x_request}, we have $\insreq{X}{\Vec{o}} \in  D$ and thus $X(\Vec{o}) \in  \mA_\mU^\textit{ins}$. 
    If Rule \eqref{rule:conj:ins_x_closure_2} derives $\ins{X}{\Vec{o}}$, then $\mRc,  D \models \insclosure{X}{\Vec{o}}$. 
    We first show the auxiliary result below, which relates $\insclosure{X}{\Vec{o}}$ to the corresponding assertion in $cl_{\mT^+}( \mA\cup  \mA_\mU^\textit{ins})$.
    \begin{claim}
        $\mRc,  D \models \insclosure{X}{\Vec{o}}$ implies $X(\Vec{o}) \in cl_{\mT^+}( \mA\cup  \mA_\mU^\textit{ins})$.
    \end{claim}
    \begin{proof}[Proof of claim]
         In $\mRc$, $\insclosure{X}{\Vec{o}}$ is derivable from the either Rule   \eqref{rule:conj:ins_closure_with_pref} or \eqref{rule:conj:pre_ins_closure_for_role}.
        
        If Rule \eqref{rule:conj:ins_closure_with_pref} is applied, then there is $\tau = \bigsqcap_{i=1}^k X_i \sqsubseteq X \in \mT$ where $\mRc,  D \models \preins{\tau}{\Vec{o}}$.
        By Rule \eqref{rule:conj:pre_ins_closure}, we must have $\mRc,  D \models \inAorAadd{X_j}{\Vec{o}}$ for all $1 \leq j \leq k$.
        Hence, $X_j(o) \in cl_{\mT^+}( \mA\cup  \mA_\mU^\textit{ins})$ for all $1 \leq j \leq k$, and thus we obtain $X(\Vec{o}) \in cl_{\mT^+}( \mA\cup  \mA_\mU^\textit{ins})$ via Rule A5 from Figure \ref{fig:completion_rules}.       
        
        If Rule \eqref{rule:conj:pre_ins_closure_for_role} is applied, then $\insclosure{X}{\Vec{o}} = \insclosure{\exists R}{o}$ for some role $R$ and constant $o$.
        Furthermore, we have $\mRc,  D \models \inAorAadd{R}{o,o'}$ for some constant $o'$, which implies $\mRc,  D \models \inAorAadd{\exists R}{o}$ by Rule \eqref{rule:conj:aux_role_propagate}.
        Thus, $\exists R(o) = X(\Vec{o}) \in cl_{\mT^+}( \mA\cup  \mA_\mU^\textit{ins})$.
    \end{proof}
    Thus, we have $X(\Vec{o}) \in cl_{\mT^+}( \mA\cup  \mA_\mU^\textit{ins})$.
    Moreover, by Lemma \ref{lem:conj:add_and_del_disjointness}, we know that $\verb|add|$ and $\verb|del|$ are disjoint.
    Hence, $X(\Vec{o}) \in (cl_{\mT^+}( \mA\cup  \mA_\mU^\textit{ins}) \setminus \verb|del|)$.

    In the \enquote{if} direction, it suffices to show that $X(\Vec{o}) \in (cl_{\mT^+}( \mA\cup  \mA_\mU^\textit{ins}) \setminus \verb|del|)$ implies $\langle \mT,  \mA^* \rangle \models X(\Vec{o})$. 
    Since $X(\Vec{o}) \in cl_{\mT^+}( \mA\cup  \mA_\mU^\textit{ins})$, we have $\mRc,  D \models \inAorAadd{X}{\Vec{o}}$ by Lemma \ref{lem:conj:a_or_a_add}.
    Furthermore, since $X(\Vec{o}) \not\in \verb|del|$, we have $\mRc,  D \not\models \delclosure{X}{\Vec{o}}$ by Rule \eqref{rule:conj:fund_del_x_closure}, which implies $\langle \mT,  \mA^* \rangle \models X(\Vec{o})$ by Lemma~\ref{lem:conj:del_closure_implies_not_in_a_star}.
\end{proof}

Now, we are ready to show that $\mRc$ computes the prioritized update semantics (modulo equivalence).

% \duy{Merge with Theorem 2}
% \begin{theorem}\label{theo:conj:update_result}
%     $\mA \updatesto  \mA'$ whenever $\mRc,  D \not\models \incompatibleupdate$.
% \end{theorem}
\theoremupdateresult*
\begin{proof}
    We already showed the first item of this theorem in Lemma \ref{lem:conj:incompatible_update}.

    By the first item of Theorem \ref{thm:conj:update_existence} and Lemma \ref{lem:conj:incompatible_update}, $\mA'$ exists.
    Let $ \mA' = cl_{\mT^+}( \mA\cup  \mA_\mU^\textit{ins} \setminus \textit{del})$. By Lemma \ref{lem:conj:update_with_a_closure}, we have that $\mA'$ is equivalent to $\mA^*$, which is obtained from~$\mA$ by removing and inserting facts according to the $\ins{}{}$ and $\del{}{}$ facts.
    Below, we show that $\mA'$ is a maximal subset of $cl_{\mT^+}( \mA\cup  \mA_\mU^\textit{ins})$ that satisfies conditions \ref{def:deletion_abox:consistency}, \ref{def:deletion_abox:cond_a_plus_minus}, and \ref{def:deletion_abox:min_element_deletion}.
    % \duy{Can you check above}

    \ref{def:deletion_abox:consistency}: Assume the contrary that $ \mA'$ is inconsistent.
    Hence, by Lemma \ref{lem:dl_horn_correctness}, we have $\bot(o) \in cl_\mT( \mA')$.
    Thus, either (i) $\textit{funct } R \in \mT$, $R(o,o')$ and $R(o,o'')$ are in $ \mA'$, and $o' \neq o''$;
    (ii) $\bigsqcap_{i=1}^k B_i \sqsubseteq \bot \in cl(\mT)$ and $B_1(o), \dots, B_k(o)$ are in $cl_\mT( \mA')$;
    or (iii) $R \sqsubseteq \lnot R' \in cl(\mT)$, $R(o,o')$ and $R'(o,o')$ are in $cl_\mT( \mA')$.
    
    We observe that for (i), since $\langle\mT, \mA\rangle$ is consistent, we cannot have $\{ R(o,o'), R(o,o'') \} \subseteq  s$.
    Moreover, $R(o,o')\in s$ and $R(o,o'')\in \mA_\mU^\textit{ins}$ would lead to $\delclosure{R}{o,o'}$ and $\del{R}{o,o'}$ being derived by Rules~\eqref{rule:conj:functional_deletion} and~\eqref{rule:conj:fund_del_x_closure} (and vice versa).
    However, $ \{ R(o,o'), R(o,o'') \} \subseteq  \mA_\mU^\textit{ins}$ implies that $\langle \mT,  \mA_\mU^\textit{ins} \rangle$ is inconsistent, which contradicts the assumption that $\mRc,  D \not\models \incompatibleupdate$ by Lemma~\ref{lem:conj:incompatible_update}.

    Suppose that (ii) occurs in $\langle \mT,  \mA' \rangle$, we observe that if $\bigsqcap_{i=1}^k B_i \sqsubseteq \bot$ is a tautology, then $\bot \in \bigsqcap_{i=1}^k B_i$ and $\bot(o) \in cl_\mT( \mA')$ implies that $\bot(o)$ is derived from non-tautological axiom by either Rule A5 or A6.
    Since the application of A6 coincides with (iii), we assume w.o.l.g.\ that $\bigsqcap_{i=1}^k B_i \sqsubseteq \bot$ is not a tautology and thus, by Lemma \ref{lem:conj:A6_in_T_star}, there is $\tau = \bigsqcap_{i=1}^q B'_i \sqsubseteq \bot \in \mT$ such that $B'_i(o) \in cl_\mT( \mA')$ for all $i\in\{1,\dots,q\}$. 
    Since $\mRc,  D \not\models \incompatibleupdate$, there is $j \in \{1, \dots, q \}$ such that $\mRc,  D \not\models \inAadd{B'_j}{o}$ by Rule \eqref{rule:conj:incompatible_update_bot}.
    This means that there is a $B'_i$ with $\mRc,  D \models \mininc{B'_i}{\tau}{o}$ by Rule~\eqref{rule:conj:mininc}.
    Moreover, by definition of $ \mA'$, we have $B'_j(o) \in cl_{\mT^+}( \mA\cup  s^+)$ for all $j\in\{1,\dots,q\}$.
    Thus, $\mRc,  D \models \delclosure{B'_i}{o}$ by Rule~\eqref{rule:conj:del_with_preference_positive} and $\mRc,  D \models \inAorAadd{B'_i}{o}$ by Lemma~\ref{lem:conj:a_or_a_add}.
    Hence, by Lemma~\ref{lem:conj:del_closure_implies_not_in_a_star}, $\langle \mT,  \mA^* \rangle \not\models B'_i(o)$, which implies $\langle \mT,  \mA' \rangle \not\models B'_i(o)$ by Lemma~\ref{lem:conj:update_with_a_closure}.
    However, this contradicts the fact that $B'_i(o) \in cl_\mT( \mA')$.
     
    For (iii), $R(o,o')$ and $R'(o,o')$ in $cl_\mT( \mA')$ implies the existence of $R_0(o,o')$ and $R'_0(o,o')$ in $ \mA'$ s.t.\ $R_0 \sqsubseteq R$ and $R'_0 \sqsubseteq R'$ are in $cl_\mT( \mA')$.
    Moreover, since $R \sqsubseteq \lnot R' \in cl(\mT)$, we also have $R_0 \sqsubseteq \lnot R'_0$ in $cl(\mT)$ via the applications of T6 and T2.
    We first show the following claim:
    \begin{claim}
        $R \sqsubseteq \lnot R' \in cl(\mT)$, $\mRc,  D$ entail $\inAorAadd{R'}{o,o'}$ (resp.\ $\inAorAadd{R}{o,o'}$) and $\inAadd{R}{o,o'}$ (resp.\ $\inAadd{R'}{o,o'}$) implies $\mRc,  D \models \delclosure{R'}{o,o'}$ (resp.\ $\delclosure{R}{o,o'}$)
    \end{claim}
    \begin{proof}[Proof of claim]
        Proof via induction on the number $m$ of rule applications from Figure \ref{fig:completion_rules} that infers $R \sqsubseteq \lnot R'$.

        In the inductive base, $m = 0$ implies $R \sqsubseteq \lnot R' \in \mT$ and hence the claim follows from Rules \eqref{rule:conj:disjoint_role_deletion_1} and \eqref{rule:conj:disjoint_role_deletion_2}.

        In the inductive step, suppose $R_1 \sqsubseteq \lnot R_2$ inferred after $n$ rounds of rule applications and $\inAadd{R_1}{o,o'}$ (resp.\ $\inAadd{R_2}{o,o'}$) entailed by $\mRc,  D$ implies $\mRc,  D \models \delclosure{R_2}{o,o'}$ (resp.\ $\delclosure{R_1}{o,o'}$).
        For $R \sqsubseteq \lnot R'$ derived after $n+1$ rounds, we obtain the application of one of the Rules T2, T3B, T6, or T7.

        If T2 is applied, then there is $R \sqsubseteq R''$ and $R'' \sqsubseteq \lnot R'$ in $cl(\mT)$. 
        By the inductive assumption, we have $\mRc,  D$ entail $\inAorAadd{R'}{o,o'}$ (resp.\ $\inAorAadd{R''}{o,o'}$) and $\inAadd{R''}{o,o'}$ (resp.\ $\inAadd{R'}{o,o'}$) implies $\mRc,  D \models \delclosure{R'}{o,o'}$ (resp.\ $\delclosure{R''}{o,o'}$).
        Since $\mRc,  D \models \inAadd{R}{o,o'}$ implies $\mRc,  D \models \inAadd{R''}{o,o'}$ by Claim \ref{lem:conj:a_or_a_add}, we obtain the claim.

        If T6 is applied, then there is $R' \sqsubseteq \lnot R$ inferred in $n$ rounds of rule applications.
        Thus, the claim follows directly from the inductive assumption.
        For T3B, the argument is analogously due to the application of Rule \eqref{rule:conj:aux_role_propagate}.

        If T7 is applied, then $\exists R \sqcap \exists R' \sqsubseteq \bot \in cl(\mT)$.
        By Rule A4 and Lemma \ref{lem:conj:a_or_a_add}, we get $\mRc,  D$ entail $\inAorAadd{\exists R}{o,o'}$ (resp.\ $\inAorAadd{R'}{o,o'}$) and $\inAadd{R}{o,o'}$ (resp.\ $\inAadd{R'}{o,o'}$).
        By Lemma \ref{lem:conj:A6_in_T_star}, there is $\exists R_1 \sqcap \exists R_2 \sqsubset \bot \in \mT^*$ where $\exists R_1(o)$ and $\exists R_2(o)$ are in $cl_{\mT^+}( \mA\cup  \mA_\mU^\textit{ins})$.
        Thus, by Rules \eqref{rule:conj:del_with_preference_positive} and \eqref{rule:conj:del_exists_r_to_r}, we obtain $\mRc,  D \models \delclosure{R'}{o,o'}$ (resp.\ $\delclosure{R}{o,o'}$). 
    \end{proof}
    
    Thus, this implies that $\mRc,  D$ entail $\inAadd{R'_0}{o,o'}$ and $\inAadd{R_0}{o,o'}$, as otherwise $\mRc,  D \models \delclosure{R}{o,o'}$ (resp.\ $\delclosure{R'}{o,o'}$), which by Lemmas \ref{lem:conj:del_closure_implies_not_in_a_star} and \ref{lem:conj:update_with_a_closure} we have $\langle \mT,  \mA' \rangle \not\models \{ R(o,o'), R'(o,o') \}$.
    However, this contradicts the assumption that $\mRc,  D \not\models \incompatibleupdate$, as seen in Lemma \ref{lem:conj:incompatible_update}.

    \ref{def:deletion_abox:cond_a_plus_minus}: Assume that there is $X(\Vec{o}) \in  \mA_\mU^\textit{del}$ with $\langle \mT,  \mA' \rangle \models X(\Vec{o})$. 
    We show that this leads to a contradiction.
    Clearly, $X(\Vec{o}) \in  \mA_\mU^\textit{del}$ implies $\delreq{X}{\Vec{o}} \in  D$ by definition.
    Hence, we get $\mRc,  D \models \delclosure{X}{\Vec{o}}$ by Rule \eqref{rule:conj:fund_del_x_request}.
    Moreover, by definition of $ \mA'$, we have $X(\Vec{o}) \in cl_{\mT^+}( \mA\cup  \mA_\mU^\textit{ins})$.
    Thus, $\langle \mT,  \mA^* \rangle \not\models X(\Vec{o})$ by Lemma \ref{lem:conj:del_closure_implies_not_in_a_star}.
    We obtain $\langle \mT,  \mA' \rangle \not\models X(\Vec{o})$ by Lemma \ref{lem:conj:update_with_a_closure}, which contradicts our assumption.

    For $X(\Vec{o}) \in  \mA_\mU^\textit{ins}$, we have $\insreq{X}{\Vec{o}} \in D$.
    Thus, by Rule \eqref{rule:conj:ins_x_request}, $\mRc,  D \models \ins{X}{\Vec{o}}$, which implies $X(\Vec{o}) \in \textit{ins}$.
    This means that $\langle \mT,  \mA^* \rangle \models X(\Vec{o})$ as $ \mA^* = ( \mA \setminus \textit{del}) \cup \textit{ins}$.
    Thus, since $ \mA^*$ and $ \mA'$ are logically equivalent \wrt $\mT$ by Lemma \ref{lem:conj:update_with_a_closure}, we have $\langle \mT,  \mA' \rangle \models X(\Vec{o})$.

    \ref{def:deletion_abox:min_element_deletion}: For $\tau = \bigsqcap_{i=1}^k B_i \sqsubseteq B \in \mT^*$, we show that if $\langle \mT,  \mA' \rangle \not\models B(o)$ and $\langle \mT^+, \mA \cup \mA_\mU^\textit{ins} \rangle \models B_i(o)$ for all $1 \leq i \leq k$, then $\langle \mT,  \mA^* \rangle \not\models \min_\tau\big(\textit{left}(\tau)(o)\setminus cl_\mT( \mA_\mU^\textit{ins})\big)$.
    By Lemma~\ref{lem:conj:del_closure_implies_not_in_a_star}, we have $\mRc, D \models \delclosure{B}{o}$. 
    Since $\delclosure{\bot}{o}$ is true by default, it suffices to consider $B \neq \bot$ in the following.
    % 
    % 
    % Since $\textit{left}(\tau)(\Vec{o}) \setminus cl_\mT( \mA_\mU^\textit{ins})  = \emptyset$, we have $X_1(\Vec{o}), \dots, X_k(\Vec{o}) \in cl_\mT( \mA_\mU^\textit{ins})$. 
    % Hence, by Lemma \ref{lem:conj:a_or_a_add}, for all $1 \leq i \leq k$: $\mRc, D \models \inAadd{X_i}{\Vec{o}}$.
    % Thus, all premises of Rule~\eqref{rule:conj:incompatible_update_bot} are entailed by $\mRc, D$, and hence also $\incompatibleupdate$.
    By Rule \eqref{rule:conj:incompatible_update_bot}, Lemma \ref{lem:conj:a_or_a_add}, and the assumption that $\mRc, D \not\models \incompatibleupdate$, we have $\textit{left}(\tau)(o) \setminus cl_\mT( \mA_\mU^\textit{ins}) \neq \emptyset$.
    Thus, there exists $B_i(o) = \min_\tau\big(\textit{left}(\tau)(o) \setminus cl_\mT( \mA_\mU^\textit{ins})\big)$.
    By Lemma~\ref{lem:conj:mininc_property}, we have $\mRc, D \models\mininc{B_i}{\tau}{o}$.
    By Rule~\ref{rule:conj:del_with_preference_positive}, we obtain that $\mRc,  D \models\delclosure{B_i}{o}$, and hence $\langle\mT, \mA^*\rangle\not\models B_i(o)$ by Lemma~\ref{lem:conj:del_closure_implies_not_in_a_star}.

    % \begin{lemma}[$\delclosure{}{}$ Property]\label{lem:conj:a_del_property}
    % Let $\tau = \bigsqcap_{i=1}^k B_i \sqsubseteq C \in \mT^*$ where $\mRc, D \models \inAorAadd{B_i}{o}$ for all $1 \leq i \leq k$.
    % Furthermore, let $B^\tau$ be the basic concept in $B^\tau_o$.
    % Then, $\mRc, D \models \delclosure{B^\tau}{o}$ iff either (i) $\delreq{B^\tau}{o} \in  \mA_\mU^\textit{del}$ or (ii) $\mRc, D \models \delclosure{C}{o}$.
    % \end{lemma}
    % \begin{proof}
    % "$\Leftarrow$": 
    % In Case~(i), the claim is trivial due to Rule \eqref{rule:conj:fund_del_x_request}.
    
    % In Case~(ii), we consider $\delclosure{\bot}{o}$ to be true by default, and hence it suffices to consider $C \neq \bot$ in the following.

    % By Lemma \ref{lem:conj:s_empty_incompatible_update} and the fact that $\mRc, D \not\models \incompatibleupdate$, we get $\textit{left}(\tau)(o) \setminus cl_\mT( \mA_\mU^\textit{ins}) \neq \emptyset$.
    % %
    % Thus, there is $q \in \{1, \dots, k \}$ s.t.\ $B_q(o) = \min(\textit{left}(\tau)(o) \setminus cl_\mT( s^+))$.
    % By Lemma \ref{lem:conj:mininc_property}, we have $\mRc, D\models\mininc{B_q}{\tau}{o}$.
    % %
    % Thus, by Rule~\ref{rule:conj:del_with_preference_positive} we conclude that $\mRc, D\models\delclosure{B_q}{o}$.

    % "$\Rightarrow$": If $\mRc, D \models \delclosure{B^\tau}{o}$, then it was derived by either Rule \eqref{rule:conj:fund_del_x_request} or \eqref{rule:conj:del_with_preference_positive}.
    % However, in both (i) and (ii), it is easy to see that the claim follows directly from the rule\mA' construction and their premises.
    % \end{proof}
    
    \textit{Maximal subset}:
    As the last step, we show that every set $ \mA''\subseteq cl_{\mT^+}( \mA\cup \mA_\mU^\textit{ins})$ that satisfies Definition~\ref{def:deletion_abox} must also satisfy the following property: for all $X(\vec{o})\in cl_{\mT^+}( \mA\cup \mA_\mU^\textit{ins})$ such that $\mRc,  D \models \delclosure{X}{\vec{o}}$, we have $\langle\mT, \mA''\rangle\not\models X(\vec{o})$. Then, we know that $ \mA''\subseteq cl_{\mT^+}( \mA\cup \mA_\mU^\textit{ins})\setminus\textit{del}= \mA'$ by Rule~\eqref{rule:conj:fund_del_x_request}, and thus $ \mA'$ is the unique maximal set satisfying Definition~\ref{def:deletion_abox}.
    % \stefan{This already implies Theorem~\ref{lem:conj:uniqueness}, so we could remove that??}
    %
    We show the property by induction on the number of applications~$m$ of~$T_{\mRc}$ such that $\delclosure{X}{\Vec{o}} \in T^m_{\mRc}(D)$.
   
    \noindent\textbf{Inductive base}: $m = 0$ implies that $\delclosure{X}{\Vec{o}}\in  D$, which is impossible.
    
    \noindent\textbf{Inductive step}:
    % Assume that up to $n$, $\delclosure{X'}{\Vec{o}} \in T^m_{\mRc}(D)$ implies there is a violation of at least one of \ref{def:deletion_abox:consistency}, \ref{def:deletion_abox:cond_a_plus_minus}, and \ref{def:deletion_abox:min_element_deletion}.
    We consider $\delclosure{X}{\Vec{o}} \in T^{m+1}_{\mRc}(D)$, which is derived by Rule
    \eqref{rule:conj:fund_del_x_request},
    \eqref{rule:conj:del_p_minus},
    \eqref{rule:conj:del_exists_r_to_r},
    \eqref{rule:conj:functional_deletion}, 
    \eqref{rule:conj:disjoint_role_deletion_1}, 
    \eqref{rule:conj:disjoint_role_deletion_2}, or
    \eqref{rule:conj:del_with_preference_positive}.
    
    For Rule~\eqref{rule:conj:fund_del_x_request}, we obtain that $X(\Vec{o}) \in  \mA_\mU^\textit{del}$, and thus $\langle\mT, \mA''\rangle\not\models X(\Vec{o})$ by~\ref{def:deletion_abox:cond_a_plus_minus}.

    For Rule~\eqref{rule:conj:del_p_minus}, we have $X(\vec{o})=R^-(o',o)$, $\delclosure{R}{o,o'}\in T^m_{\mRc}(D)$, and $R(o,o')\in cl_{\mT^+}( \mA\cup \mA_\mU^\textit{ins})$ by Rule~A3, and thus by induction we know that $\langle\mT, \mA''\rangle\not\models R(o,o')$.
    By Rule~A3, we conclude that $\langle\mT, \mA''\rangle\not\models R^-(o',o)$.

    For Rule~\eqref{rule:conj:del_exists_r_to_r}, we have $X(\vec{o})=R(o,o')$, $\delclosure{\exists R}{o}\in T^m_{\mRc}(D)$, and $\exists R(o)\in cl_{\mT^+}( \mA\cup \mA_\mU^\textit{ins})$ by Rule~A4.
    By induction, we get $\langle\mT, \mA''\rangle\not\models\exists R(o)$, and thus $\langle\mT, \mA''\rangle\not\models R(o,o')$ by Rule~A4.

    For Rule~\eqref{rule:conj:functional_deletion}, we have $X(\Vec{o}) = R(o,o'')$, $R$ is functional, $\mRc, D \models \inAadd{R}{o,o'}$, and $R(o,o'') \in  s$ with $o'' \neq o'$.
    By Lemma~\ref{lem:conj:a_or_a_add}, we obtain $R(o,o')\in cl_{\mT^+}( \mA_\mU^\textit{ins})$, which implies $\langle\mT, \mA''\rangle\models R(o,o')$ by~\ref{def:deletion_abox:cond_a_plus_minus}.
    Thus, $\langle\mT, \mA''\rangle\models R(o,o'')$ is impossible, since this would imply that $\langle\mT, \mA''\rangle$ is inconsistent (because $R$ is functional), which would contradict~\ref{def:deletion_abox:consistency}.

    For Rule \eqref{rule:conj:disjoint_role_deletion_1}, we have $X = R$, $R \sqsubseteq \lnot R' \in \mT^*$, and $\mRc, D \models \inAadd{R'}{o, o'}$.
    Here, the situation is similar to that of Rule \eqref{rule:conj:functional_deletion}, as $\langle \mT,  \mA'' \rangle \models R'(o,o')$ and $\langle \mT,  \mA'' \rangle \models R(o,o')$ are impossible due to consistency.

    For Rule~\eqref{rule:conj:del_with_preference_positive}, there is $\tau = \bigsqcap_{i=1}^k X_i \sqsubseteq X' \in \mT^*$ and an index $i\in\{1,\dots,k\}$ s.t.\ $\delclosure{X'}{\Vec{o}}$, $\mininc{X_i}{\tau}{\Vec{o}}$, $\inAorAadd{X_i}{\Vec{o}}$, \dots, $\inAorAadd{X_k}{\Vec{o}}\in T^m_{\mRc}(D)$.
    Moreover, by Lemma~\ref{lem:conj:mininc_property}, we have $X(\Vec{o}) = X_i(\Vec{o}) = \min_\tau\big(\textit{left}(\tau)(\Vec{o}) \setminus cl_\mT( \mA_\mU^\textit{ins})\big)$.
    By Rule~\eqref{rule:conj:mininc}, we also know that $\inAadd{X_1}{\vec{o}}$, \dots, $\inAadd{X_{i-1}}{\vec{o}}\in T^m_{\mRc}(D)$, and thus $X_1(\vec{o}),\dots,X_k(\vec{o})\in cl_{\mT^+}( \mA\cup \mA_\mU^\textit{ins})$ by Lemma~\ref{lem:conj:a_or_a_add}.
    By Rules~A2 and~A5, we know that $X'(\vec{o}) \in cl_{\mT^+}( \mA\cup \mA_\mU^\textit{ins})$, and hence we can apply induction to obtain $\langle\mT, \mA''\rangle\not\models X'(\vec{o})$.
    If $X(\vec{o})=X_i(\vec{o})=R(o,o')$ and $X'(\vec{o})=R'(o,o')$ are role assertions and $\tau=R\sqsubseteq R'$, then we must have $k=i=1$, and thus $\langle\mT, \mA''\rangle\not\models R(o,o')$.
    If $X(\vec{o})=X_i(\vec{o})=B(o)$ and $X'(\vec{o})=B'(o)$ are concept assertions, then \ref{def:deletion_abox:min_element_deletion} implies that $\langle\mT, \mA''\rangle\not\models B(o)$.

    This concludes the proof of the property of~$ \mA''$, and we conclude that {$ \mA\xrightarrow{\prec, \mT}_{\mU}  \mA'$}.
\end{proof}

Since all rules in $\mRc$ contain at most $3$ variables, the program can be evaluated over~$D$ in polynomial time (even in combined complexity)~\cite{DBLP:books/aw/AbiteboulHV95}.

Thus, the updated ABox $ \mA'$ or its smaller, equivalent representation $\mA^*$ can also be computed in polynomial time.

Statically checking whether $\mU$ is compatible with~$\mT$ (regardless of~$ s$) can also be done using~$\mRc$ by considering $ s=\emptyset$ and checking whether $\mRc, D\models\incompatibleupdate$, for which all rules for the predicates with the prefixes $\inAorAadd{}{}$, $\del{}{}$, $\preins{}{}$, $\insclosure{}{}$, and $\ins{}{}$ can be omitted.

\subsection{Compiling pceKAB to PDDL}
In this section, we give the full definition and theoretical results of our polynomial compilation from pceKAB to PDDL.
We briefly recall \emph{Datalog$^\neg$-rewritability}.
Let $\mT$ be a TBox and $q(\Vec{Y})$ be an UCQ.
Then, $\mT$ and $q(\Vec{Y})$ are \emph{Datalog$^\neg$-rewritable} if there is a Datalog$^\neg$ program $\mR_{\mT,q}$ and a predicate $P_q$ s.t., for every state $s$ and every mapping $\theta$ of $\Vec{Y}$ to $\NI(s)$, it holds that $s, \mT, \theta \models q(\vec{Y})$ iff $\mR_{\mT,q},s \models P_q(\theta(\Vec{Y}))$ \cite{DBLP:journals/jar/CalvaneseGLLR07,DBLP:conf/aaai/EiterOSTX12}.
Moreover, \cite{DBLP:conf/ijcai/CalvaneseGLLR07a} extended rewritability to ECQs as follows:
\begin{proposition}
\label{prop:calvanese}
    Given an ECQ $Q$, let $\mR_{\mT,Q}$ be the disjoint union of $\mR_{\mT,q}$ for all $[q(\vec{Y})]$ in~$Q$, and let the FO-formula $Q_{\mT}$ be the result of substituting each $[q(\Vec{Y})]$ in $Q$ with $P_q(\Vec{Y})$. 
    Then, for all $s, \theta$, we have $s, \mT, \theta \models Q(\Vec{Y})$ iff $\mR_{\mT,Q}, s \models Q_{\mT}(\theta(\Vec{Y}))$.
\end{proposition}

The compilation of a ceKAB task into PDDL \cite{DBLP:conf/kr/BorgwardtNR25} considers the Datalog$^{\neg}$-rewritings of all ECQs as FO-rules \cite{DBLP:conf/aaai/Borgwardt0KKNS22}, and constructs the program $\mR'_\mT$ as follows:
\begin{itemize}
\item Construct a copy $\mT'$ of \mT and copies $Q'$ of all ECQs~$Q$ in~\mE by replacing each predicate $p$ by $p'$.
\item Define $\mR^\prime_\mT := \mR_{\mT^\prime} \cup \{ p^\prime(\Vec{Y}) \leftarrow p(\Vec{Y}) \mid p \in \mP \}$, where $\mR_{\mT^{\prime}}$ is the disjoint union of $\mR_{\mT^\prime, \bot}$ and all $\mR_{\mT^\prime, Q'}$ for ECQs~$Q$ in~\mE (cf.\ Proposition~\ref{prop:calvanese}).
\end{itemize}

\begin{definition}\label{def:ekab_to_pddl}
    Let $\mathcal{E} = ((\mP, \mA, \mT), \mO, \mI, \mG)$ be a pceKAB task. The PDDL task $F(\mE):=((\mP, \mP_{\mathsf{u}}, \mA_{\mathsf{u}}, \mR_{\mathsf{u}}), \mO, \mI, \mG_{\mathsf{u}})$ is constructed as follows:
    \begin{enumerate}[label=(\arabic*),leftmargin=*]
        \item $\mR_{\mathsf{u}}$ contains $\mR'_\mT$ as shown above and $\mRc$
        % , and for each predicate $P \in \mP$, the rules
        %     \begin{flalign*}
        %         &\updating\ \leftarrow \ \insreq{P}{\Vec{Y}}, \\
        %         &\updating\ \leftarrow \ \delreq{P}{\Vec{Y}},
        %     \end{flalign*}\stefan{In the example in the text, \updating is not derived!}
        %     where $\vec{Y}$ matches the arity of~$p$.
        \item $\mP_{\mathsf{u}}$ contains all predicates from $\mR_{\mathsf{u}}$.
        \item For each action $a = (\Vec{Y}, \texttt{pre}, \texttt{eff}) \in \mA$, $\mA_{\mathsf{u}}$ contains the \emph{request action} $a^\prime$ obtained by:
        \begin{itemize}
            \item replacing \texttt{pre} by $\lnot \updating \land \texttt{pre}^\prime_{\mT^\prime}$,
            \item for each effect $e = (\Vec{Y}, \texttt{cond}, \texttt{add}, \texttt{del}) \in \texttt{eff}$,
            \begin{itemize}
                \item replacing \texttt{cond} by $\texttt{cond}^\prime_{\mT^\prime}$,
                \item replacing \texttt{add} by
                \begin{align*}
                    &\{\insreq{P}{\Vec{Y}} \mid P(\Vec{Y}) \in \texttt{add} \} \cup{} \\
                    &\{\delreq{P}{\Vec{Y}} \mid \lnot P(\Vec{Y}) \in \texttt{del} \} \text{, and}
                \end{align*}
                \item replacing \texttt{del} by $\emptyset$,
            \end{itemize}
            where $\texttt{pre}'_{\mT'}$ and $\texttt{cond}'_{\mT'}$ are the FO-rewritings of $\texttt{pre}$ and $\texttt{cond}$, as seen above.
            \item adding the effect $( (), \top, \{ \updating \}, \emptyset )$ to the effects of $a'$
        \end{itemize}
        \item $\mA_{\mathsf{u}}$ contains $a_{\textit{update}}=(\texttt{pre}_{\textit{update}},\texttt{eff}_{\textit{update}})$, where:
        \begin{itemize}
            \item $\texttt{pre}_{\textit{update}} = \updating \land \lnot \incompatibleupdate$ ,
            \item $\texttt{eff}_\textit{update}$ contains $( (), \top , \emptyset, \{ \lnot \updating \} )$, and
            \item for each predicate $p\in\mP$, $\texttt{eff}_{\textit{update}}$ contains
            \begin{itemize}
                \item %$e_{\textit{ins\_p}} = 
                $(\Vec{Y},\ \ins{P}{\Vec{Y}},\ \{P(\Vec{Y})\},\ \emptyset)$,
                \item %$e_{del\_p} =
                $(\Vec{Y},\ \del{P}{\Vec{Y}},\ \emptyset,\ \{\lnot P(\Vec{Y})\})$,
                \item %$e_{\textit{ins\_p}}' =
                $(\Vec{Y},\ \insreq{P}{\Vec{Y}},\ \emptyset,\ \{\lnot \insreq{P}{\Vec{Y}}\})$ and
                \item %$e_{\textit{del\_p}}' =
                $(\Vec{Y},\ \delreq{P}{\Vec{Y}},\ \emptyset,\ \{\lnot \delreq{P}{\Vec{Y}}\})$.
            \end{itemize}
        \end{itemize}
        \item $\mG_{\mathsf{u}} = \lnot \updating \land \mG.$
    \end{enumerate}
\end{definition}
% \duy{I changed the definition above to fit Var3 and the main text, can you check?}
%
% 
% Since the rewriting of ECQs in the (pre)conditions does not interfere with the additional predicates introduced by $\mRc$, they are unaffected by the $\mRc$, similar to \cite[Lemma 1]{DBLP:conf/kr/BorgwardtNR25}.

\begin{lemma}\label{lem:entailment}
    Let $Q(\Vec{Y})$ be an ECQ and $Q'_{\mT^\prime}(\Vec{Y})$ be the FO-formula resulting from rewriting $Q'$ w.r.t.~$\mT'$. Then, for any assignment $\theta$ and state $s$ that is consistent with $\mT$, we have
    \[s, \mT, \theta \models Q(\Vec{Y}) ~~ \text{iff} ~~ \mR_{\mathsf{u}},s \models Q'_{\mT^\prime}(\theta(\Vec{Y}))\]
\end{lemma}
\begin{proof}
    In both directions, we use induction on the structure of~$Q$.
    
    \noindent $\Rightarrow:$\ \ If $Q$ is of the form $[q(\vec{Y})]$ for a UCQ~$q$, then similarly $Q'=[q'(\vec{Y})]$.
    If $s,\mT,\theta\models[q(\vec{Y})]$, then $s,\mT,\theta\models q(\vec{Y})$ and $\mR_{\mT,q}, s \models P_q(\theta(\vec{Y}))$ by Proposition~\ref{prop:calvanese}.
    Since $\mR_{\mathsf{u}}$ contains $\mR_{\mT^\prime,q'}$ and the query predicate $P_{q'}=P_q$ as well as the rules $\{ P^\prime(\Vec{Y}) \leftarrow P(\Vec{Y}) \mid P \in \mP \}$, we can further infer that $\mR_{\mathsf{u}}, s \models P_{q'}(\theta(\vec{Y})) = Q'_{\mT'}(\theta(\vec{Y}))$.
    
    In the cases where $Q$ is $P(\Vec{Y})$ (for a predicate $P$), $\lnot Q$, $Q_1 \land Q_2$, or $\exists y.Q$, the claim follows by the induction hypothesis and the fact that ECQs and FO-formulas share the same semantics for those constructors.

    \noindent $\Leftarrow:$\ \ Conversely, for the case $Q=[q(\Vec{Y})]$, assume that $\mR_{\mathsf{u}}, s \models P_{q'}(\theta(\Vec{Y}))$ holds. Since the rules in $\mR_\mT^{\sqcap}$ cannot infer new facts $P(\Vec{o})$ or $P'(\Vec{o})$ with $P\in \mP$ that may interfere with $\mR'_{\mT} \supseteq \mR_{\mT',q'}$, we must have $\mR'_{\mT}, s \models P_{q'}(\theta(\Vec{Y}))$, which implies that $\mR_{\mT,q}, s \models P_q(\theta(\Vec{Y}))$.
    Consequently, it follows that $s, \mT, \theta \models[q(\Vec{Y})]$ by Proposition~\ref{prop:calvanese}.
    
    For the other cases, we can argue similarly to the other direction, where ECQs inherit FO-semantics for the constructors $p(\Vec{Y})$, $\lnot$, $\land$, and $\exists$.
\end{proof}

\theoremcompilation*
\begin{proof}
    We show that Definition \ref{def:ekab_to_pddl} is a polynomial compilation scheme from pceKABs to PDDL that preserves plan size linearly.

    Recall that $\mT^*$ is closed under the Rules 
    % T1,
    T3A and T4.
    % and T9.
    % \stefan{Make this consistent with the main paper.} 
    Since there are only polynomially many concepts/roles constructible from $\texttt{sig}(\mK)$, $\mT^*$ is computable in polynomial time.
    Moreover, the rules in $\mRc$ are polynomial in the size of $\mT^*$, meaning that it is also polynomial \wrt $\mK$.
    Last, since the pre-processing of $\mT$ is reducible to satisfiability for \DLLitehornHF, it is computable in polynomial time.
    Thus, overall, we obtain a polynomial procedure.

    We now prove that there is a prioritized coherence plan $\Pi$ for~\mE iff there is a plan~$\Pi'$ for~$F(\mE)$.
    
    \smallskip
    \noindent $\Rightarrow:$\ \ Assume that there is a prioritized coherence plan $\Pi = \theta_1(a_1)$, $\dots$, $\theta_n(a_n)$ for $\mE$, where $\theta_i$ ($i \in \{1,\dots,n\}$) are assignments for grounding the action parameters, and let $s_0 = \mI, s_1, \dots, s_n$ be the resulting sequence of states of $\mE$, where $s_n,\mT\models\mG$. Let $\Pi^\prime$ be a PDDL plan obtained as follows: First, we replace each action $a_i$ with the corresponding action $a_i^\prime$ from Definition~\ref{def:ekab_to_pddl}(3), using the same assignment $\theta_i$.  Second, we add the ground action $a_{\textit{update}}$ from Definition~\ref{def:ekab_to_pddl}(4) after every action $\theta_i(a_i')$.
    Then, the constructed sequence of ground actions $\Pi^\prime$ is of the form $\theta_1(a_1')$, $a_{\textit{update}}$, $\dots$, $\theta_n(a^\prime_n)$, $a_{\textit{update}}$. 
    Let $s^{\textit{update}}_0 = \mI, s'_1, s^{\textit{update}}_1, \dots, s'_n, s_n^{\textit{update}}$ be the sequence of states resulting from~$\Pi'$.
    We show that this sequence actually exists, \ie every action is applicable in the corresponding state, and that, for every $i \in \{1, \dots, n \}$, the state $s_i^{\textit{update}}$ of $F(\mE)$ is equivalent (w.r.t.~\mT) to the state $s_{i}$ of $\mE$, via induction on the length of $\Pi$.
    \[\equivto{s_0}{s^{\textit{update}}_0,}, \equivto{s_1}{s'_1,\ s^{\textit{update}}_1}, \dots, \equivto{s_n}{s'_n,\ s^{\textit{update}}_n}\]
    If $\norm{\Pi} = 0$, then $s^{\textit{update}}_0 = s_0 = \mI$, and thus the claim holds.
    Assuming that the claim holds for $\norm{\Pi} = n$, we now prove it for $\norm{\Pi} = n+1$.
    
    By the induction hypothesis, $s^{\textit{update}}_n$ is equivalent (w.r.t.~\mT) to~$s_n$, which does not contain any \textit{request} predicates (i.e.\ $\delreq{}{}$ or $\insreq{}{}$), and thus $\mR_\mathsf{u}, s^{\textit{update}}_n \not\models \updating$.
    Since $\theta_{n+1}(a_{n+1})$ is applicable in $s_n$, we further know that $s_n,\mT,\theta_{n+1}\models\texttt{pre}$, where \texttt{pre} is the precondition of $a_{n+1}$.
    Since $s^{\textit{update}}_n$ and~$s_n$ entail the same assertions and we assumed that conditions contain no unbracketed atoms, they also entail the same UCQs and ECQs, and thus, in particular, $s^{\textit{update}}_n,\mT,\theta_{n+1}\models\texttt{pre}$.
    By Lemma~\ref{lem:entailment} and the fact that the precondition of $a'_{n+1}$ is $\lnot \updating\land\texttt{pre}'_{\mT'}$, we obtain that $\theta_{n+1}(a'_{n+1})$ is applicable in $s_n^{\textit{update}}$.
    
    We now consider the state $s_{n+1}'$ resulting from applying $\theta_{n+1}(a'_{n+1})$ to $\smash{s_n^{\textit{update}}}$.
    Due to Lemma~\ref{lem:entailment}, the action $\theta_{n+1}(a'_{n+1})$ adds exactly the \textit{request} atoms corresponding to the associated update $\mU_{\theta_{n+1}(a_{n+1})}$ \cite{DBLP:conf/kr/BorgwardtNR25}.
    Then, by the construction of Definition \ref{def:ekab_to_pddl}, it adds $\updating$ to the state, meaning that $\updating \in s_{n+1}'$.
    % this adds or removes at least one ground atom, and thus 
    % $\mR_{\mathsf{u}}(s_{n+1}')\models\updating$.
    % \stefan{$\updating$ is not derived!?}
    % \duy{I adjusted the text above, can you check?}
    %
    Moreover, since $\mU_{\theta_{n+1}(a_{n+1})}$ is compatible with~\mT and $\mR_{\mathsf{u}}$ contains $\mRc$, by Lemma~\ref{lem:conj:incompatible_update}, $\lnot \incompatibleupdate$ is true in $\mR_{\mathsf{u}}, s'_{n+1}$. 
    Hence, the precondition of $a_{\textit{update}}$ is satisfied, rendering $a_{\textit{update}}$ applicable in $s'_{n+1}$.
    
    By Theorem~\ref{theo:conj:update_result}, $\mRc$ derives exactly the facts for inserting and deleting ground atoms $P(\Vec{o})$ (\ie $\ins{P}{\Vec{o}}$ or $\del{P}{\Vec{o}}$) that are required for computing the result of the update $\mU_{\theta_{n+1}(a_{n+1})}$ on $\langle\mT,s_{n}^{\textit{update}}\rangle$.
    Since $cl_\mT(s_n)=cl_\mT(s_n^{\textit{update}})$, this result is equivalent to the result $\langle\mT,s_{n+1}\rangle$ of $\mU_{\theta_{n+1}(a_{n+1})}$ on $\langle\mT,s_{n}\rangle$ (syntax independence).
    Subsequently, the action $a_{\textit{update}}$ implements these changes on the atoms $P(\Vec{o})$ and deletes all \textit{request} atoms from $s_{n+1}'$, obtaining the state $s_{n+1}^{\textit{update}}$ that is equivalent to $s_{n+1}$, as claimed.
    
    Finally, it follows from Lemma~\ref{lem:entailment} and the above claim that the goal $\mG'_{\mathsf{u}}=\lnot \updating\land\mG$ is satisfied by $\mR_{\mathsf{u}}(s_n^{\textit{update}})$, i.e.\ $\Pi'$ is a plan for $F(\mE)$.
    Incidentally, this shows that plan size is preserved linearly, namely by a factor of~$2$, since $\Pi'$ has exactly twice the number of actions as~$\Pi$.
    
    \smallskip
    \noindent $\Leftarrow:$ \ \ Let $\Pi^\prime$ be a plan for $F(\mE)$. We show that $\Pi'$ must have the form $\theta_1(a'_1), a_{\textit{update}}, \dots, \theta_n(a'_n), a_{\textit{update}}$ (for some assignments $\theta_i$, $i \in \{1,\dots,n\}$) and thus correspond to a plan $\Pi = \theta_1(a_1), \dots, \theta_n(a_n)$ for $\mE$ as above.
    Assuming again \wlg that each ground action $\theta_i(a'_i)$ actually adds at least one \textit{request} atom, each such action causes $\updating$ to become true, whereas $a_{\textit{update}}$ causes $\updating$ to become false.
    Therefore, these kinds of actions must alternate.
    Moreover, since $\mI$ does not contain any \textit{request} atom, and $\mG'_{\mathsf{u}}$ requires $\updating$ to be false, the plan must begin with an action of the form $\theta_1(a_1')$ and end with $a_{\textit{update}}$.
    
    Let $s^{\textit{update}}_0 = \mI, s'_1, s^{\textit{update}}_1, \dots, s'_n, s_n^{\textit{update}}$ and $s_0 = \mI, s_1, \dots, s_n$ be the sequences of states resulting from $\Pi'$ and $\Pi$, respectively.
    As for the other direction, we show that $\Pi$ is applicable in $s_0$ and that any state $s_i$ is equivalent (w.r.t.~\mT) to the state $s_i^{\textit{update}}$, by induction on~$n$.
    % 
    % \[\equivto{s^{\textit{update}}_0}{s_0}, s'_1, \equivto{s^{\textit{update}}_1}{s_1}, \dots, \equivto{s^{\textit{update}}_n}{s_n}\]
    % 
    In the base case where $n = 0$, it is clear that both tasks share the same state $\mI = s_0 = s^{\textit{update}}_0$.
    
    For the induction step from $n$ to $n + 1$, assume that $s_n$ is equivalent to $s_n^{\textit{update}}$ w.r.t.~\mT.
    Since $\theta_{n+1}(a_{n+1}')$ is applicable in $s_n^{\textit{update}}$, we know that $\mR_{\mathsf{u}}, s_n^{\textit{update}} \models \texttt{pre}'_{\mT'}$, where \texttt{pre} is the precondition of $a_{n+1}$.
    By Lemma~\ref{lem:entailment} and the assumption that conditions contain no unbracketed atoms, we obtain $s_n^{\textit{update}},\mT,\theta_{n+1}\models\texttt{pre}$, and thus $s_n,\mT,\theta_{n+1}\models\texttt{pre}$.
    Since $\mU_{\theta_{n+1}(a_{n+1})}$ is exactly characterized by the \textit{request} atoms added to $s_{n+1}'$ by $\theta_{n+1}(a_{n+1}')$ (see Definition~\ref{def:ekab_to_pddl}) and $a_{\textit{update}}$ is applicable in~$s_{n+1}'$, we know that $\mR_{\mathsf{u}}(s_{n+1}')\not\models\incompatibleupdate$.
    By Lemma~\ref{lem:conj:incompatible_update}, it follows that $\mU_{\theta_{n+1}(a_{n+1})}$ is compatible with~\mT.
    This shows that $\theta_{n+1}(a_{n+1})$ is applicable in~$s_n$.
    
    Similarly, since the subsequent $a_{\textit{update}}$ action translates the $\ins{P}{\Vec{o}}$ and $\del{P}{\Vec{o}}$ atoms in $\mR_{\mathsf{u}}(s_{n+1}')$ into adding or deleting $P(\vec{o})$, respectively, we know that $\langle\mT,s^{\textit{update}}_{n+1}\rangle$ is equivalent to 
    $\langle \mT,s^{\textit{update}}_n \llbracket \theta_{n+1}(a_{n+1}) \rrbracket \rangle$ by Theorem~\ref{theo:conj:update_result},
    which is equivalent to 
    $\langle \mT, s_n \llbracket\theta_{n+1}(a_{n+1}) \rrbracket \rangle $
    by the inductive hypothesis, and thus to $\langle\mT,s_{n+1}\rangle$.
    This concludes the proof of the claim.
    
    Finally, similar to the other direction, it follows from Lemma~\ref{lem:entailment} and the fact that the final states of the two plans are equivalent that $\mG$ is satisfied in the last state~$s_n$.
\end{proof}

% \begin{theorem}\label{theo:complexity}
%     The coherence plan existence problem is \ExpSpace-complete. 
% \end{theorem}

\theoremplancomplexity*
\begin{proof}
    Membership can be shown by first constructing the polynomial-size PDDL task via the compilation scheme in Definition~\ref{def:ekab_to_pddl} and then deciding plan existence in \ExpSpace \cite{DBLP:journals/ai/ErolNS95}. 

% \textbf{Hardness:}
    To show that prioritized coherence plan existence is \ExpSpace-hard, we define a polynomial reduction from the plan existence problem for PDDL without derived predicates. Let $\mE'$ be a PDDL task where the rule and derived predicate sets are empty (i.e.\ $\mR' = \mP'_{der} = \emptyset$). Then, we show that the pceKAB task $\mE$ obtained by interpreting all FO-formulas in $\mE'$ as ECQs (without the bracket operator) and adding an empty TBox $\mT$ has a plan iff $\mE'$ has a plan. 
    Recall that $\Pi = a_1, \dots, a_n$ is a prioritized coherence plan if every associated update $\mU_{a_i}$ with a ground action $a_i$ is compatible with $\mE$ and the subsequent state $s_{i+1}$ is the result of updating $s_i$ of $\mE$ with $\mU_{a_i}$ with PCUS. 
    Moreover, since $\mT = \emptyset$, Definition \ref{def:deletion_abox} and Theorem \ref{thm:conj:update_existence} imply that a subsequent state $s_{i+1}$, which we obtain from the ground action $a_i$ and the state $s_i$, always accomplishes the prioritized coherence update of $\mE$ with $\mU_i$ (which is analogous to the PDDL semantics as $\mT = \emptyset$), unless $a_i$ implies the insertion of an atom that is to be deleted in the same action.
    However, since $\mT = \emptyset$, we only need to deal with the case where an atom is explicitly deleted and inserted simultaneously. 
    
    Let $a\in\mE$ be an action with effects \texttt{eff}. Then, for all $e = (\smash{\Vec{Y}}, \texttt{cond}, \texttt{add}, \texttt{del})$ and $e' = (\smash{\Vec{Y'}}, \texttt{cond}', \texttt{add}', \texttt{del}')$ in \texttt{eff} where $P(\smash{\Vec{Y_1}}) \in \texttt{add}$ and $\lnot P(\smash{\Vec{Y_1'}}) \in \texttt{del}'$ for some predicate~$P$, we substitute $e'$ with the effects
    \begin{align*}
        e'_+ ={} &(\smash{\Vec{Y'}}, \texttt{cond}', \texttt{add}', \texttt{del}' \setminus \{\lnot P(\smash{\Vec{Y_1'}})\}) \text{ and} \\
        e'_- ={} &(\smash{\Vec{Y'}}, \texttt{cond}' \land \lnot \exists\smash{\Vec{Y}}. (\texttt{cond} \land (\smash{\Vec{Y_1}} = \smash{\Vec{Y_1'})}), \emptyset,\\
        &\phantom{(}\{\lnot P(\smash{\Vec{Y_1'}})\}) \,.
    \end{align*}
    Here, we assume that $\smash{\Vec{Y}}$ and $\smash{\vec{Y'}}$ are disjoint.
    This is done for all such pairs of conflicting atoms, and increases the size of the resulting effects at most polynomially, since each~$P(\smash{\vec{Y_1'}})$ can be in conflict with at most polynomially many~$P(\smash{\vec{Y_1}})$.
    
    We recall the semantics of PDDL and note that in the case where an action inserts and deletes the same fact, insertion takes precedence. 
    Since $e$ is not modified, it is clear that the facts of the form $P(\theta(\smash{\vec{Y_1}}))$ (for some assignment~$\theta$) are also inserted by the pceKAB task.
    Moreover, the condition of $e_{-}'$ ensures that facts $P(\theta'(\smash{\vec{Y_1'}}))$ are only removed if they don't match any of the added facts $P(\theta(\smash{\vec{Y_1}}))$, which ensures that no action inserts and deletes the same fact. Thus, by Theorem \ref{thm:conj:update_existence}, any plan of~$\mE'$ is a prioritized coherence plan of~\mE, and vice versa.
\end{proof}

% \begin{figure}
% \input{ff-cekab-pcekab-planner_time}
% \end{figure}

\section{Additional Plots}

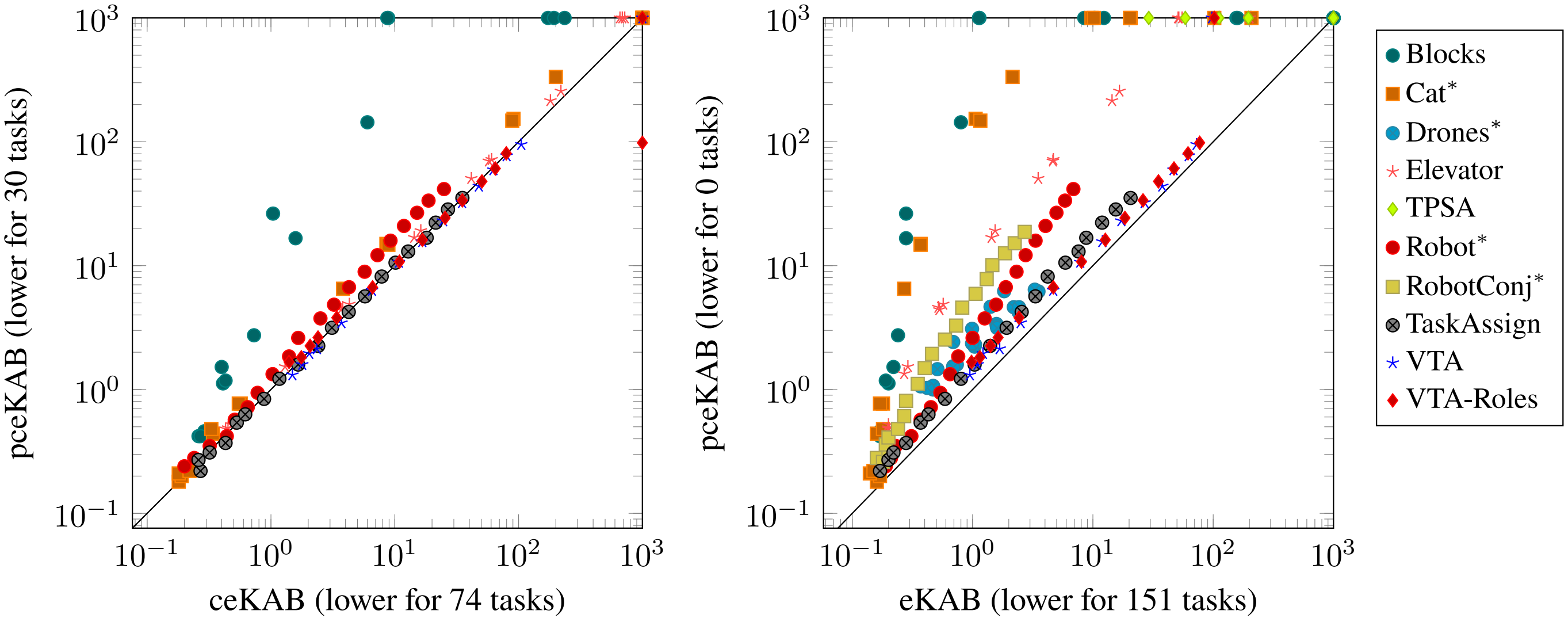
\begin{figure*}[th]
\centering
\resizebox{\textwidth}{!}{%
% \begin{minipage}{\textwidth}
\subfigure{%\documentclass[tikz]{standalone}
%\usepackage{pgfplots}
%\begin{document}
\begin{tikzpicture}[baseline=(current bounding box.north)]
\begin{axis}[height=2.80in, legend cell align=left, legend style={font=\small, anchor=north west},
cycle list name=exotic,
%title=Planner Time (Blind A$^*$),
width=2.80in, xlabel={ceKAB (lower for 74 tasks)}, xmax=1000, xmode=log, ylabel={pceKAB (lower for 30 tasks)}, ymax=1000, ymode=log]
\addplot+[only marks] coordinates {
(1000, 1000) (1000, 1000) (1000, 1000) (1000, 1000) (1000, 1000) (1000, 1000) (1000, 1000) (1000, 1000) (1000, 1000) (1000, 1000) (1000, 1000) (1000, 1000) (1000, 1000) (1000, 1000) (1000, 1000) (1000, 1000) (0.29, 0.46) (0.26, 0.42) (0.27, 0.42) (0.41, 1.12) (0.43, 1.18) (0.4, 1.52) (0.73, 2.74) (1.58, 16.65) (1.04, 26.32) (6.01, 143.71) (8.85, 1000) (8.7, 1000) (172.93, 1000) (193.08, 1000) (235.31, 1000) (1000, 1000) (1000, 1000) (1000, 1000)
};
%\addlegendentry{Blocks}
\addplot+[only marks] coordinates {
(0.34, 0.44) (0.33, 0.48) (0.57, 0.77) (0.55, 0.77) (3.82, 6.51) (8.56, 14.98) (8.88, 14.74) (91.0, 153.43) (88.93, 148.23) (199.9, 333.92) (1000, 1000) (1000, 1000) (1000, 1000) (1000, 1000) (1000, 1000) (1000, 1000) (0.18, 0.18) (0.19, 0.2) (0.18, 0.21) (0.22, 0.22)
};
%\addlegendentry{Cat$^*$}

\addplot+[only marks] coordinates {};  % no Drones* in this comparison (not supported by both)

\addplot+[only marks] coordinates {
(0.43, 0.48) (0.48, 0.52) (0.45, 0.49) (1.07, 1.34) (1.3, 1.53) (3.68, 4.41) (3.8, 4.6) (4.3, 4.88) (14.34, 16.87) (16.23, 19.16) (41.54, 50.53) (57.57, 69.88) (60.62, 71.9) (180.81, 214.79) (219.82, 256.23) (720.08, 1000) (659.11, 1000) (688.41, 1000) (1000, 1000) (1000, 1000)
};
%\addlegendentry{Elevator}
\addplot+[only marks] coordinates {
(1000, 1000) (1000, 1000) (1000, 1000) (1000, 1000) (1000, 1000) (1000, 1000) (1000, 1000) (1000, 1000) (1000, 1000) (1000, 1000) (1000, 1000) (1000, 1000) (1000, 1000) (1000, 1000) (1000, 1000)
};
%\addlegendentry{TPSA}
\addplot+[only marks] coordinates {
(1.03, 1.33) (1.4, 1.85) (1.66, 2.61) (2.51, 3.75) (3.23, 4.84) (4.27, 6.7) (5.71, 8.93) (7.25, 12.15) (9.24, 15.91) (11.86, 20.92) (15.14, 26.73) (18.74, 33.52) (24.98, 41.53) (0.2, 0.24) (0.24, 0.28) (0.32, 0.35) (0.44, 0.42) (0.51, 0.57) (0.65, 0.72) (0.78, 0.94)
};
%\addlegendentry{Robot}
\addplot+[only marks] coordinates {};  % no RobotConj in this comparison (not supported by both)
\addplot+[only marks] coordinates {
(1.17, 1.22) (1.66, 1.59) (2.41, 2.25) (3.11, 3.15) (4.25, 4.23) (5.75, 5.65) (7.84, 8.17) (10.14, 10.57) (12.84, 13.01) (18.1, 16.79) (21.42, 22.25) (26.9, 28.43) (35.18, 35.2) (0.27, 0.22) (0.26, 0.27) (0.32, 0.31) (0.43, 0.37) (0.53, 0.54) (0.62, 0.63) (0.88, 0.84)
};
%\addlegendentry{TaskAssign}
\addplot+[only marks] coordinates {
(3.71, 3.45) (6.54, 6.31) (10.8, 10.64) (16.68, 15.61) (24.6, 22.99) (34.95, 32.23) (1.49, 1.31) (47.74, 43.81) (62.66, 59.35) (1.79, 1.59) (80.06, 76.96) (105.13, 95.01) (2.04, 1.95) (1000, 1000) (2.35, 2.13)
};
%\addlegendentry{VTA}
\addplot+[only marks] coordinates {
(3.4, 3.8) (6.62, 6.68) (10.91, 10.76) (16.73, 16.16) (25.5, 24.28) (35.15, 33.67) (1.4, 1.67) (50.6, 47.9) (64.87, 60.89) (1.76, 1.82) (79.59, 80.67) (1000, 98.16) (2.07, 2.25) (1000, 1000) (2.4, 2.63)
};
%\addlegendentry{VTA-Roles}
\draw[color=black] (axis cs:1e-70,1e-70) -- (axis cs:1e70,1e70);
\end{axis}
\end{tikzpicture}
%\end{document}
}\hfill%
\subfigure{%\documentclass[tikz]{standalone}
%\usepackage{pgfplots}
%\begin{document}
\begin{tikzpicture}[baseline=(current bounding box.north)]
\begin{axis}[height=2.80in, legend cell align=left, 
legend style={font=\small, anchor=north west},
legend to name=sharedlegendastar,
cycle list name=exotic,
%title=Planner Time (Blind A$^*$), 
width=2.80in, xlabel={eKAB (lower for 151 tasks)}, xmax=1000, xmode=log, ylabel={pceKAB (lower for 0 tasks)}, ymax=1000, ymode=log]
\addplot+[only marks] coordinates {
(1000, 1000) (1000, 1000) (1000, 1000) (1000, 1000) (1000, 1000) (1000, 1000) (1000, 1000) (1000, 1000) (1000, 1000) (1000, 1000) (1000, 1000) (1000, 1000) (1000, 1000) (1000, 1000) (1000, 1000) (1000, 1000) (0.17, 0.46) (0.17, 0.42) (0.18, 0.42) (0.2, 1.12) (0.19, 1.18) (0.22, 1.52) (0.24, 2.74) (0.28, 16.65) (0.28, 26.32) (0.8, 143.71) (1.14, 1000) (1.13, 1000) (10.32, 1000) (12.35, 1000) (8.48, 1000) (204.92, 1000) (155.88, 1000) (159.03, 1000)
};
\addlegendentry{Blocks}
\addplot+[only marks] coordinates {
(0.16, 0.44) (0.18, 0.48) (0.18, 0.77) (0.17, 0.77) (0.27, 6.51) (0.37, 14.98) (0.37, 14.74) (1.06, 153.43) (1.16, 148.23) (2.15, 333.92) (9.73, 1000) (10.17, 1000) (20.59, 1000) (20.36, 1000) (102.08, 1000) (208.12, 1000) (0.16, 0.18) (0.17, 0.2) (0.14, 0.21) (0.15, 0.22)
};
\addlegendentry{Cat$^*$}
\addplot+[only marks] coordinates {
(3.53, 6.19) (3.33, 5.84) (3.29, 6.4) (1.83, 6.22) (0.47, 1.0) (0.47, 1.07) (0.42, 1.03) (0.37, 1.06) (0.74, 1.59) (0.69, 1.54) (0.69, 1.51) (0.51, 1.46) (1.04, 2.22) (1.05, 2.3) (0.99, 2.35) (0.69, 2.42) (1.58, 3.38) (1.59, 3.24) (1.6, 3.14) (0.99, 3.09) (2.41, 4.22) (2.2, 4.62) (2.43, 4.62) (1.41, 4.66)
};
\addlegendentry{Drones$^*$}
\addplot+[only marks] coordinates {
(0.2, 0.48) (0.2, 0.52) (0.2, 0.49) (0.27, 1.34) (0.29, 1.53) (0.53, 4.41) (0.52, 4.6) (0.57, 4.88) (1.44, 16.87) (1.54, 19.16) (3.51, 50.53) (4.65, 69.88) (4.69, 71.9) (14.43, 214.79) (16.62, 256.23) (55.16, 1000) (51.79, 1000) (51.07, 1000) (199.91, 1000) (200.34, 1000)
};
\addlegendentry{Elevator}
\addplot+[only marks] coordinates {
(1000, 1000) (1000, 1000) (1000, 1000) (1000, 1000) (1000, 1000) (1000, 1000) (29.14, 1000) (1000, 1000) (1000, 1000) (58.6, 1000) (1000, 1000) (1000, 1000) (111.85, 1000) (1000, 1000) (196.11, 1000)
};
\addlegendentry{TPSA}
\addplot+[only marks] coordinates {
(0.65, 1.33) (0.76, 1.85) (1.0, 2.61) (1.26, 3.75) (1.57, 4.84) (1.89, 6.7) (2.32, 8.93) (2.76, 12.15) (3.34, 15.91) (4.04, 20.92) (4.98, 26.73) (5.87, 33.52) (6.89, 41.53) (0.19, 0.24) (0.21, 0.28) (0.23, 0.35) (0.31, 0.42) (0.37, 0.57) (0.45, 0.72) (0.54, 0.94)
};
\addlegendentry{Robot$^*$}
\addplot+[only marks] coordinates {
(0.28, 0.81) (0.35, 1.11) (0.4, 1.49) (0.46, 1.94) (0.59, 2.53) (0.73, 3.28) (0.82, 4.58) (1.06, 5.92) (1.31, 7.79) (1.46, 10.1) (1.86, 12.59) (2.24, 15.17) (2.71, 18.73) (0.16, 0.28) (0.18, 0.26) (0.2, 0.29) (0.19, 0.36) (0.2, 0.41) (0.24, 0.48) (0.27, 0.61)
};
\addlegendentry{RobotConj$^*$}
\addplot+[only marks] coordinates {
(0.8, 1.22) (1.04, 1.59) (1.4, 2.25) (1.92, 3.15) (2.56, 4.23) (3.33, 5.65) (4.21, 8.17) (5.91, 10.57) (7.6, 13.01) (8.81, 16.79) (11.93, 22.25) (15.5, 28.43) (20.58, 35.2) (0.17, 0.22) (0.2, 0.27) (0.22, 0.31) (0.28, 0.37) (0.37, 0.54) (0.43, 0.63) (0.59, 0.84)
};
\addlegendentry{TaskAssign}
\addplot+[only marks] coordinates {
(2.51, 3.45) (4.68, 6.31) (7.85, 10.64) (11.99, 15.61) (17.25, 22.99) (26.92, 32.23) (0.95, 1.31) (37.77, 43.81) (46.85, 59.35) (1.1, 1.59) (62.52, 76.96) (72.75, 95.01) (1.22, 1.95) (97.74, 1000) (1.68, 2.13)
};
\addlegendentry{VTA}
\addplot+[only marks] coordinates {
(2.43, 3.8) (4.69, 6.68) (8.04, 10.76) (12.69, 16.16) (18.47, 24.28) (26.11, 33.67) (0.98, 1.67) (35.08, 47.9) (47.22, 60.89) (1.15, 1.82) (61.78, 80.67) (77.23, 98.16) (1.41, 2.25) (102.08, 1000) (1.63, 2.63)
};
\addlegendentry{VTA-Roles}
\draw[color=black] (axis cs:1e-70,1e-70) -- (axis cs:1e70,1e70);
\end{axis}
\end{tikzpicture}

%\end{document}
}%
\hfill%
\begin{minipage}[t]{0.1\textwidth}
\vspace{\baselineskip}
\pgfplotslegendfromname{sharedlegendastar}
\end{minipage}%
% \end{minipage}%
}
\caption{Planner time with A$^*$ and the blind heuristic, comparing pceKAB vs.\ ceKAB (left) and eKAB (right) on the domains supported by both plotted semantics.}
\end{figure*}

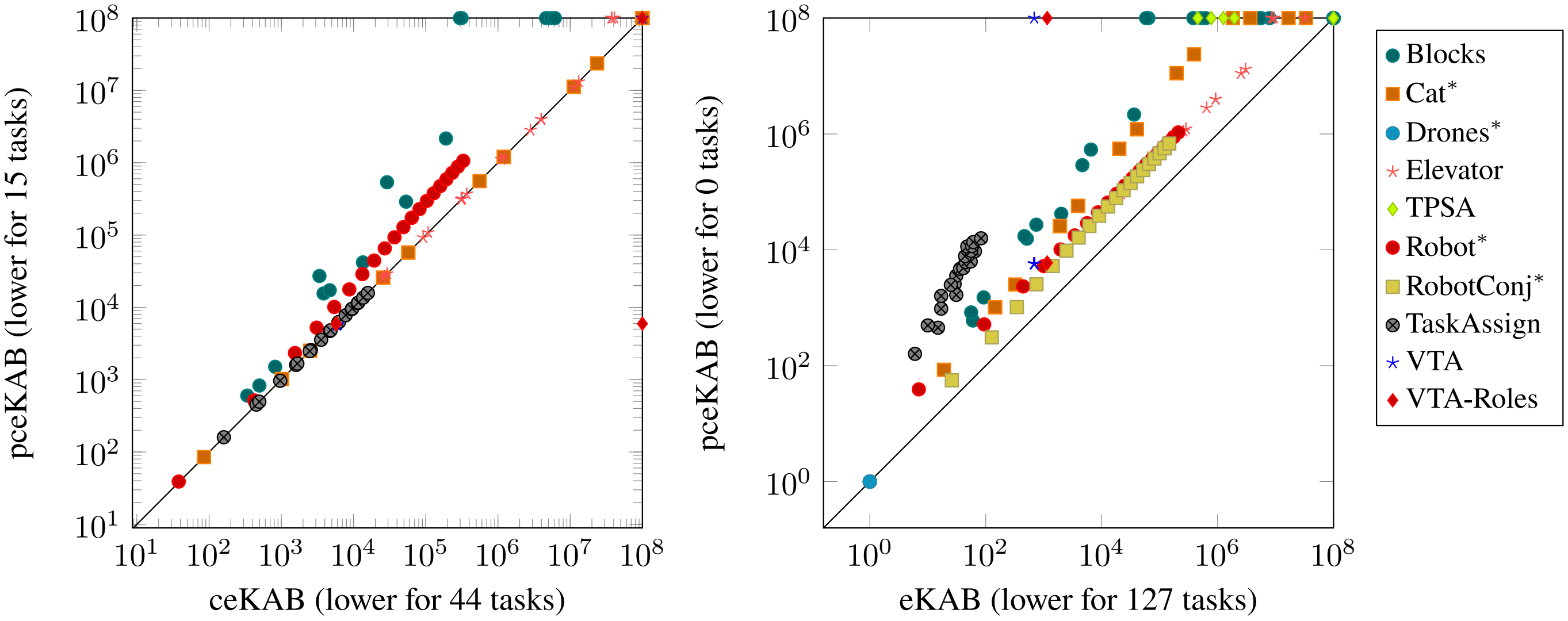
\begin{figure*}[th]
\centering
\resizebox{\textwidth}{!}{%
% \begin{minipage}{\textwidth}
\subfigure{\begin{tikzpicture}[baseline=(current bounding box.north)]
\begin{axis}[height=2.80in, legend cell align=left,
cycle list name=exotic,
width=2.80in, xlabel={ceKAB (lower for 44 tasks)}, xmax=100000000, xmode=log, ylabel={pceKAB (lower for 15 tasks)}, ymax=100000000, ymode=log]
\addplot+[only marks] coordinates {
(100000000, 100000000) (100000000, 100000000) (100000000, 100000000) (100000000, 100000000) (100000000, 100000000) (100000000, 100000000) (100000000, 100000000) (100000000, 100000000) (100000000, 100000000) (100000000, 100000000) (100000000, 100000000) (100000000, 100000000) (100000000, 100000000) (100000000, 100000000) (100000000, 100000000) (100000000, 100000000) (823, 1507) (338, 602) (497, 830) (3851, 15568) (4684, 17235) (3376, 27147) (13501, 41834) (53408, 289039) (29093, 536594) (190338, 2159760) (313468, 100000000) (297912, 100000000) (4629089, 100000000) (5351930, 100000000) (6135183, 100000000) (100000000, 100000000) (100000000, 100000000) (100000000, 100000000)
};
%\addlegendentry{blocks}
\addplot+[only marks] coordinates {
(25732, 25732) (25677, 25677) (57223, 57223) (57369, 57369) (556352, 556352) (1203030, 1203030) (1205949, 1205949) (11207567, 11207567) (11181676, 11181676) (23639915, 23639915) (100000000, 100000000) (100000000, 100000000) (100000000, 100000000) (100000000, 100000000) (100000000, 100000000) (100000000, 100000000) (85, 85) (1016, 1016) (1021, 1021) (2517, 2517)
};
%\addlegendentry{catOG}
\addplot+[only marks] coordinates {};  % no Drones* in this comparison (not supported by both)
\addplot+[only marks] coordinates {
(26982, 26982) (29133, 29133) (25281, 25281) (92117, 92117) (108095, 108095) (317619, 317619) (310386, 310386) (369345, 369344) (1115242, 1115243) (1218508, 1218508) (2817631, 2817631) (3994379, 3994379) (3961024, 3961024) (11113587, 11113587) (13147696, 13147696) (40952915, 100000000) (37322268, 100000000) (37811612, 100000000) (100000000, 100000000) (100000000, 100000000)
};
%\addlegendentry{elevator}
\addplot+[only marks] coordinates {
(100000000, 100000000) (100000000, 100000000) (100000000, 100000000) (100000000, 100000000) (100000000, 100000000) (100000000, 100000000) (100000000, 100000000) (100000000, 100000000) (100000000, 100000000) (100000000, 100000000) (100000000, 100000000) (100000000, 100000000) (100000000, 100000000) (100000000, 100000000) (100000000, 100000000)
};
%\addlegendentry{order}
\addplot+[only marks] coordinates {
(19308, 44345) (27073, 65341) (36906, 92947) (49098, 128424) (64042, 173115) (82032, 228505) (103548, 296168) (128922, 377782) (158648, 475143) (193141, 590171) (232942, 724848) (278467, 881313) (330352, 1061793) (38, 39) (422, 516) (1546, 2334) (3088, 5238) (5409, 10130) (8746, 17718) (13271, 28814)
};
%\addlegendentry{robot}
\addplot+[only marks] coordinates {};  % no RobotConj in this comparison (not supported by both)
\addplot+[only marks] coordinates {
(2564, 2564) (3560, 3560) (4700, 4700) (4824, 4824) (6148, 6148) (6280, 6280) (7780, 7780) (9440, 9440) (9596, 9596) (11440, 11440) (11620, 11620) (13624, 13624) (15804, 15804) (160, 160) (452, 452) (496, 496) (964, 964) (1600, 1600) (1668, 1668) (2480, 2480)
};
%\addlegendentry{task}
\addplot+[only marks] coordinates {
(5949, 5744) (5949, 5744) (5949, 5744) (5949, 5744) (5949, 5744) (5949, 5744) (5896, 5695) (5949, 5744) (5949, 5744) (5916, 5711) (5949, 5744) (5949, 5744) (5946, 5741) (100000000, 100000000) (5947, 5742)
};
%\addlegendentry{trip}
\addplot+[only marks] coordinates {
(5744, 5949) (5744, 5949) (5744, 5949) (5744, 5949) (5744, 5949) (5744, 5949) (5695, 5896) (5744, 5949) (5744, 5949) (5711, 5916) (5744, 5949) (100000000, 5949) (5741, 5946) (100000000, 100000000) (5742, 5947)
};
%\addlegendentry{tripv2}
\draw[color=black] (axis cs:1e-70,1e-70) -- (axis cs:1e70,1e70);
\end{axis}
\end{tikzpicture}}\hfill%
\subfigure{%\documentclass[tikz]{standalone}
%\usepackage{pgfplots}
%\begin{document}
\begin{tikzpicture}[baseline=(current bounding box.north)]
\begin{axis}[height=2.80in, legend cell align=left, 
legend style={font=\small, anchor=north west},
legend to name=sharedlegendastarexp,
cycle list name=exotic,
width=2.80in, xlabel={eKAB (lower for 127 tasks)}, xmax=100000000, xmode=log, ylabel={pceKAB (lower for 0 tasks)}, ymax=100000000, ymode=log]
\addplot+[only marks] coordinates {
(100000000, 100000000) (100000000, 100000000) (100000000, 100000000) (100000000, 100000000) (100000000, 100000000) (100000000, 100000000) (100000000, 100000000) (100000000, 100000000) (100000000, 100000000) (100000000, 100000000) (100000000, 100000000) (100000000, 100000000) (100000000, 100000000) (100000000, 100000000) (100000000, 100000000) (100000000, 100000000) (92, 1507) (60, 602) (56, 830) (512, 15568) (465, 17235) (746, 27147) (2007, 41834) (4639, 289039) (6527, 536594) (36266, 2159760) (63953, 100000000) (58501, 100000000) (515060, 100000000) (620097, 100000000) (382102, 100000000) (7894512, 100000000) (5636343, 100000000) (5422503, 100000000)
};
\addlegendentry{Blocks}
\addplot+[only marks] coordinates {
(1905, 25732) (1905, 25677) (3922, 57223) (3922, 57369) (20157, 556352) (40584, 1203030) (40584, 1205949) (195994, 11207567) (195994, 11181676) (392521, 23639915) (1833965, 100000000) (1833965, 100000000) (3668858, 100000000) (3668858, 100000000) (16775579, 100000000) (33552640, 100000000) (19, 85) (145, 1016) (145, 1021) (322, 2517)
};
\addlegendentry{Cat$^*$}
\addplot+[only marks] coordinates {
(1, 1) (1, 1) (1, 1) (1, 1) (1, 1) (1, 1) (1, 1) (1, 1) (1, 1) (1, 1) (1, 1) (1, 1) (1, 1) (1, 1) (1, 1) (1, 1) (1, 1) (1, 1) (1, 1) (1, 1) (1, 1) (1, 1) (1, 1) (1, 1)
};
\addlegendentry{Drones$^*$}
\addplot+[only marks] coordinates {
(6356, 26982) (6872, 29133) (5601, 25281) (21478, 92117) (25401, 108095) (73609, 317619) (71728, 310386) (86687, 369344) (258072, 1115243) (284410, 1218508) (644524, 2817631) (927529, 3994379) (922817, 3961024) (2532323, 11113587) (3046597, 13147696) (9419395, 100000000) (8532878, 100000000) (8666053, 100000000) (31683410, 100000000) (32200132, 100000000)
};
\addlegendentry{Elevator}
\addplot+[only marks] coordinates {
(100000000, 100000000) (100000000, 100000000) (100000000, 100000000) (100000000, 100000000) (100000000, 100000000) (100000000, 100000000) (456077, 100000000) (100000000, 100000000) (100000000, 100000000) (777400, 100000000) (100000000, 100000000) (100000000, 100000000) (1258144, 100000000) (100000000, 100000000) (1951242, 100000000)
};
\addlegendentry{TPSA}
\addplot+[only marks] coordinates {
(8662, 44345) (12793, 65341) (18232, 92947) (25231, 128424) (34055, 173115) (45003, 228505) (58386, 296168) (74539, 377782) (93820, 475143) (116613, 590171) (143310, 724848) (174341, 881313) (210148, 1061793) (7, 39) (94, 516) (442, 2334) (1003, 5238) (1955, 10130) (3437, 17718) (5612, 28814)
};
\addlegendentry{Robot$^*$}
\addplot+[only marks] coordinates {
(6136, 25742) (9029, 38717) (12832, 55943) (17721, 78283) (23879, 106616) (31519, 141943) (40845, 185307) (52102, 237865) (65531, 300780) (81400, 375385) (99978, 462989) (121572, 565061) (146472, 683076) (26, 56) (127, 308) (344, 1027) (749, 2536) (1426, 5257) (2470, 9659) (4000, 16285)
};
\addlegendentry{RobotConj$^*$}
\addplot+[only marks] coordinates {
(29, 2564) (31, 3560) (36, 4700) (41, 4824) (45, 6148) (55, 6280) (44, 7780) (65, 9440) (56, 9596) (48, 11440) (58, 11620) (61, 13624) (83, 15804) (6, 160) (15, 452) (10, 496) (17, 964) (17, 1600) (31, 1668) (25, 2480)
};
\addlegendentry{TaskAssign}
\addplot+[only marks] coordinates {
(685, 5744) (685, 5744) (685, 5744) (685, 5744) (685, 5744) (685, 5744) (684, 5695) (685, 5744) (685, 5744) (685, 5711) (685, 5744) (685, 5744) (685, 5741) (685, 100000000) (685, 5742)
};
\addlegendentry{VTA}
\addplot+[only marks] coordinates {
(1148, 5949) (1148, 5949) (1148, 5949) (1148, 5949) (1148, 5949) (1148, 5949) (1133, 5896) (1148, 5949) (1148, 5949) (1134, 5916) (1148, 5949) (1148, 5949) (1147, 5946) (1148, 100000000) (1147, 5947)
};
\addlegendentry{VTA-Roles}
\draw[color=black] (axis cs:1e-70,1e-70) -- (axis cs:1e70,1e70);
\end{axis}
\end{tikzpicture}
%\end{document}
}%
\hfill%
\begin{minipage}[t]{0.1\textwidth}
\vspace{\baselineskip}
\pgfplotslegendfromname{sharedlegendastarexp}
\end{minipage}%
% \end{minipage}%
}
\caption{Number of expansions with A$^*$ and the blind heuristic, comparing pceKAB vs.\ ceKAB (left) and eKAB (right) on the domains supported by both plotted semantics.}
\end{figure*}

\begin{figure*}[th]
\centering
\resizebox{\textwidth}{!}{%
% \begin{minipage}{\textwidth}
\subfigure{%\documentclass[tikz]{standalone}
%\usepackage{pgfplots}
%\begin{document}
\begin{tikzpicture}[baseline=(current bounding box.north)]
\begin{axis}[height=2.80in, legend cell align=left,
cycle list name=exotic,
width=2.80in, xlabel={ceKAB (lower for 30 tasks)}, xmax=100000000, xmode=log, ylabel={pceKAB (lower for 0 tasks)}, ymax=100000000, ymode=log]
\addplot+[only marks] coordinates {
(100000000, 100000000) (100000000, 100000000) (100000000, 100000000) (100000000, 100000000) (100000000, 100000000) (100000000, 100000000) (100000000, 100000000) (100000000, 100000000) (100000000, 100000000) (100000000, 100000000) (100000000, 100000000) (100000000, 100000000) (100000000, 100000000) (100000000, 100000000) (100000000, 100000000) (100000000, 100000000) (615, 1139) (307, 508) (399, 540) (3584, 12455) (4269, 13431) (3328, 25744) (11473, 30799) (46849, 242101) (28625, 497446) (168989, 1673685) (312322, 100000000) (287874, 100000000) (4276981, 100000000) (5245081, 100000000) (5379552, 100000000) (100000000, 100000000) (100000000, 100000000) (100000000, 100000000)
};
%\addlegendentry{blocks}
\addplot+[only marks] coordinates {
(25589, 25589) (25589, 25589) (57175, 57175) (57175, 57175) (556251, 556251) (1199181, 1199181) (1199181, 1199181) (11179356, 11179356) (11179356, 11179356) (23633652, 23633652) (100000000, 100000000) (100000000, 100000000) (100000000, 100000000) (100000000, 100000000) (100000000, 100000000) (100000000, 100000000) (81, 81) (1011, 1011) (1011, 1011) (2437, 2437)
};
%\addlegendentry{catOG}
\addplot+[only marks] coordinates {};  % no Drones* in this comparison (not supported by both)
\addplot+[only marks] coordinates {
(26778, 26778) (28768, 28768) (25275, 25275) (92098, 92098) (108092, 108092) (317616, 317616) (310380, 310380) (368201, 368201) (1115240, 1115240) (1218502, 1218502) (2817345, 2817345) (3994287, 3994287) (3951214, 3951214) (11113575, 11113575) (13146583, 13146583) (40877636, 100000000) (37322256, 100000000) (37811604, 100000000) (100000000, 100000000) (100000000, 100000000)
};
%\addlegendentry{elevator}
\addplot+[only marks] coordinates {
(100000000, 100000000) (100000000, 100000000) (100000000, 100000000) (100000000, 100000000) (100000000, 100000000) (100000000, 100000000) (100000000, 100000000) (100000000, 100000000) (100000000, 100000000) (100000000, 100000000) (100000000, 100000000) (100000000, 100000000) (100000000, 100000000) (100000000, 100000000) (100000000, 100000000)
};
%\addlegendentry{order}
\addplot+[only marks] coordinates {
(19139, 43996) (26888, 64928) (36681, 92446) (48857, 127839) (63749, 172434) (81723, 227728) (103183, 295275) (128533, 376785) (158203, 474018) (192672, 588922) (232405, 723463) (277906, 879792) (329719, 1060116) (33, 34) (390, 480) (1493, 2265) (3011, 5121) (5324, 9969) (8625, 17501) (13142, 28541)
};
%\addlegendentry{robot}
\addplot+[only marks] coordinates {};  % no RobotConj in this comparison (not supported by both)
\addplot+[only marks] coordinates {
(121, 121) (141, 141) (161, 161) (165, 165) (185, 185) (189, 189) (209, 209) (229, 229) (233, 233) (253, 253) (257, 257) (277, 277) (297, 297) (29, 29) (49, 49) (53, 53) (73, 73) (93, 93) (97, 97) (117, 117)
};
%\addlegendentry{task}
\addplot+[only marks] coordinates {
(4871, 4871) (4871, 4871) (4871, 4871) (4871, 4871) (4871, 4871) (4871, 4871) (4837, 4837) (4871, 4871) (4871, 4871) (4839, 4839) (4871, 4871) (4871, 4871) (4869, 4869) (100000000, 100000000) (4869, 4869)
};
%\addlegendentry{trip}
\addplot+[only marks] coordinates {
(4871, 4871) (4871, 4871) (4871, 4871) (4871, 4871) (4871, 4871) (4871, 4871) (4837, 4837) (4871, 4871) (4871, 4871) (4839, 4839) (4871, 4871) (100000000, 4871) (4869, 4869) (100000000, 100000000) (4869, 4869)
};
%\addlegendentry{tripv2}
\draw[color=black] (axis cs:1e-70,1e-70) -- (axis cs:1e70,1e70);
\end{axis}
\end{tikzpicture}
%\end{document}
}\hfill%
\subfigure{%\documentclass[tikz]{standalone}
%\usepackage{pgfplots}
%\begin{document}
\begin{tikzpicture}[baseline=(current bounding box.north)]
\begin{axis}[height=2.80in, legend cell align=left, 
legend style={font=\small, anchor=north west},
legend to name=sharedlegendastarexpflayer,
cycle list name=exotic,
width=2.80in, xlabel={eKAB (lower for 127 tasks)}, xmax=100000000, xmode=log, ylabel={pceKAB (lower for 0 tasks)}, ymax=100000000, ymode=log]
\addplot+[only marks] coordinates {
(100000000, 100000000) (100000000, 100000000) (100000000, 100000000) (100000000, 100000000) (100000000, 100000000) (100000000, 100000000) (100000000, 100000000) (100000000, 100000000) (100000000, 100000000) (100000000, 100000000) (100000000, 100000000) (100000000, 100000000) (100000000, 100000000) (100000000, 100000000) (100000000, 100000000) (100000000, 100000000) (77, 1139) (48, 508) (43, 540) (459, 12455) (440, 13431) (730, 25744) (1385, 30799) (3817, 242101) (6317, 497446) (30093, 1673685) (63362, 100000000) (54954, 100000000) (456669, 100000000) (601465, 100000000) (348329, 100000000) (7856002, 100000000) (5289122, 100000000) (5289122, 100000000)
};
\addlegendentry{Blocks}
\addplot+[only marks] coordinates {
(1900, 25589) (1900, 25589) (3917, 57175) (3917, 57175) (20151, 556251) (40578, 1199181) (40578, 1199181) (195987, 11179356) (195987, 11179356) (392514, 23633652) (1833957, 100000000) (1833957, 100000000) (3668850, 100000000) (3668850, 100000000) (16775570, 100000000) (33552631, 100000000) (16, 81) (141, 1011) (141, 1011) (318, 2437)
};
\addlegendentry{Cat$^*$}
\addplot+[only marks] coordinates {
(0.1, 0.1) (0.1, 0.1) (0.1, 0.1) (0.1, 0.1) (0.1, 0.1) (0.1, 0.1) (0.1, 0.1) (0.1, 0.1) (0.1, 0.1) (0.1, 0.1) (0.1, 0.1) (0.1, 0.1) (0.1, 0.1) (0.1, 0.1) (0.1, 0.1) (0.1, 0.1) (0.1, 0.1) (0.1, 0.1) (0.1, 0.1) (0.1, 0.1) (0.1, 0.1) (0.1, 0.1) (0.1, 0.1) (0.1, 0.1)
};
\addlegendentry{Drones$^*$}
\addplot+[only marks] coordinates {
(6285, 26778) (6746, 28768) (5598, 25275) (21471, 92098) (25399, 108092) (73607, 317616) (71725, 310380) (86316, 368201) (258070, 1115240) (284407, 1218502) (644449, 2817345) (927500, 3994287) (919749, 3951214) (2532318, 11113575) (3046249, 13146583) (9392631, 100000000) (8532873, 100000000) (8666049, 100000000) (31612212, 100000000) (31993110, 100000000)
};
\addlegendentry{Elevator}
\addplot+[only marks] coordinates {
(100000000, 100000000) (100000000, 100000000) (100000000, 100000000) (100000000, 100000000) (100000000, 100000000) (100000000, 100000000) (406921, 100000000) (100000000, 100000000) (100000000, 100000000) (699563, 100000000) (100000000, 100000000) (100000000, 100000000) (1140602, 100000000) (100000000, 100000000) (1780454, 100000000)
};
\addlegendentry{TPSA}
\addplot+[only marks] coordinates {
(8574, 43996) (12689, 64928) (18106, 92446) (25084, 127839) (33884, 172434) (44808, 227728) (58162, 295275) (74289, 376785) (93538, 474018) (116300, 588922) (142963, 723463) (173960, 879792) (209728, 1060116) (5, 34) (84, 480) (424, 2265) (973, 5121) (1914, 9969) (3382, 17501) (5543, 28541)
};
\addlegendentry{Robot$^*$}
\addplot+[only marks] coordinates {
(6094, 25241) (8976, 38108) (12767, 55214) (17643, 77430) (23787, 105619) (31411, 140806) (40721, 184010) (51960, 236404) (65370, 299143) (81219, 373568) (99776, 460972) (121347, 562848) (146224, 680647) (15, 35) (125, 271) (338, 942) (738, 2387) (1409, 5032) (2446, 9346) (3967, 15888)
};
\addlegendentry{RobotConj$^*$}
\addplot+[only marks] coordinates {
(1, 121) (1, 141) (1, 161) (1, 165) (1, 185) (1, 189) (1, 209) (1, 229) (1, 233) (1, 253) (1, 257) (1, 277) (1, 297) (1, 29) (1, 49) (1, 53) (1, 73) (1, 93) (1, 97) (1, 117)
};
\addlegendentry{TaskAssign}
\addplot+[only marks] coordinates {
(482, 4871) (482, 4871) (482, 4871) (482, 4871) (482, 4871) (482, 4871) (481, 4837) (482, 4871) (482, 4871) (482, 4839) (482, 4871) (482, 4871) (482, 4869) (482, 100000000) (482, 4869)
};
\addlegendentry{VTA}
\addplot+[only marks] coordinates {
(482, 4871) (482, 4871) (482, 4871) (482, 4871) (482, 4871) (482, 4871) (481, 4837) (482, 4871) (482, 4871) (482, 4839) (482, 4871) (482, 4871) (482, 4869) (482, 100000000) (482, 4869)
};
\addlegendentry{VTA-Roles}
\draw[color=black] (axis cs:1e-70,1e-70) -- (axis cs:1e70,1e70);
\end{axis}
\end{tikzpicture}
%\end{document}
}%
\hfill%
\begin{minipage}[t]{0.1\textwidth}
\vspace{\baselineskip}
\pgfplotslegendfromname{sharedlegendastarexpflayer}
\end{minipage}
% \end{minipage}%
}
\caption{Number of expansions with A$^*$ and the blind heuristic before the last $f$-layer, comparing pceKAB vs.\ ceKAB (left) and eKAB (right) on the domains supported by both plotted semantics. The number of expansions before the last $f$-layer is a more reliable measure than all expansions because it does not depend on the internal tie-breaking of A$^*$ for nodes with the same priority in the open list.}
\end{figure*}
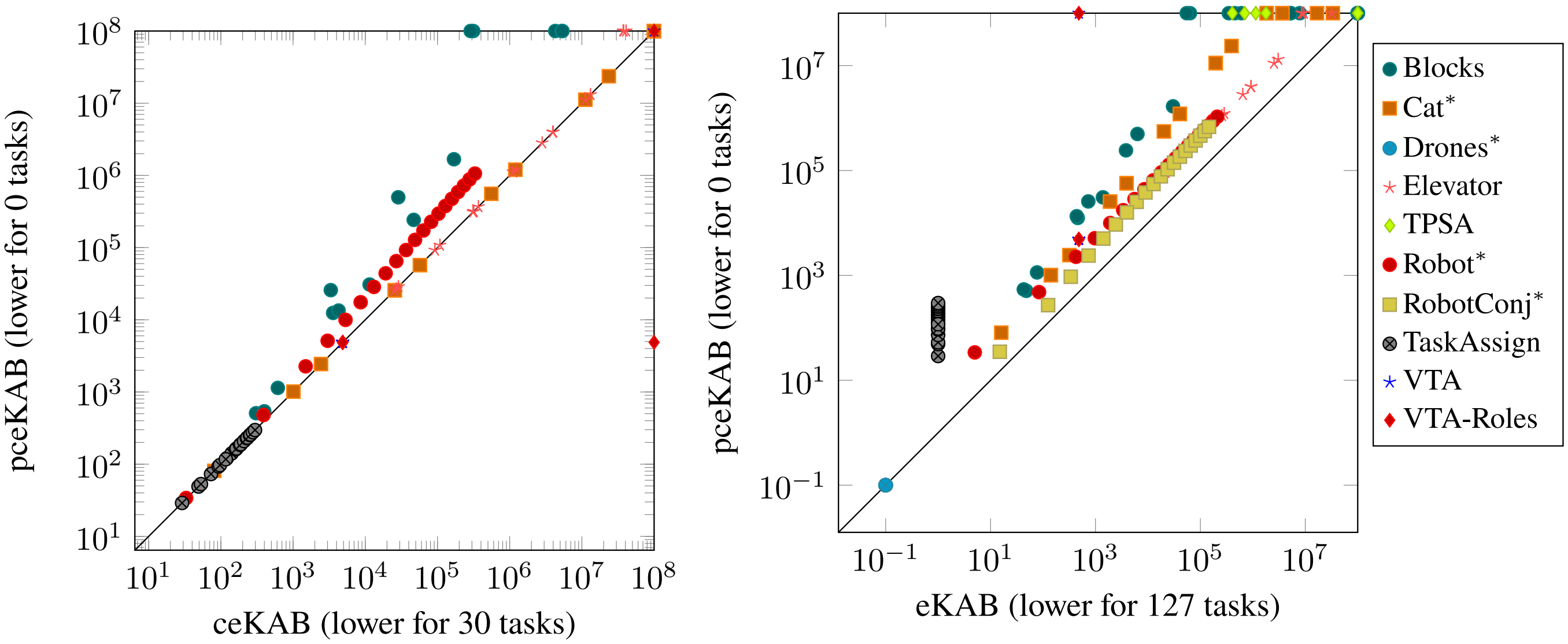

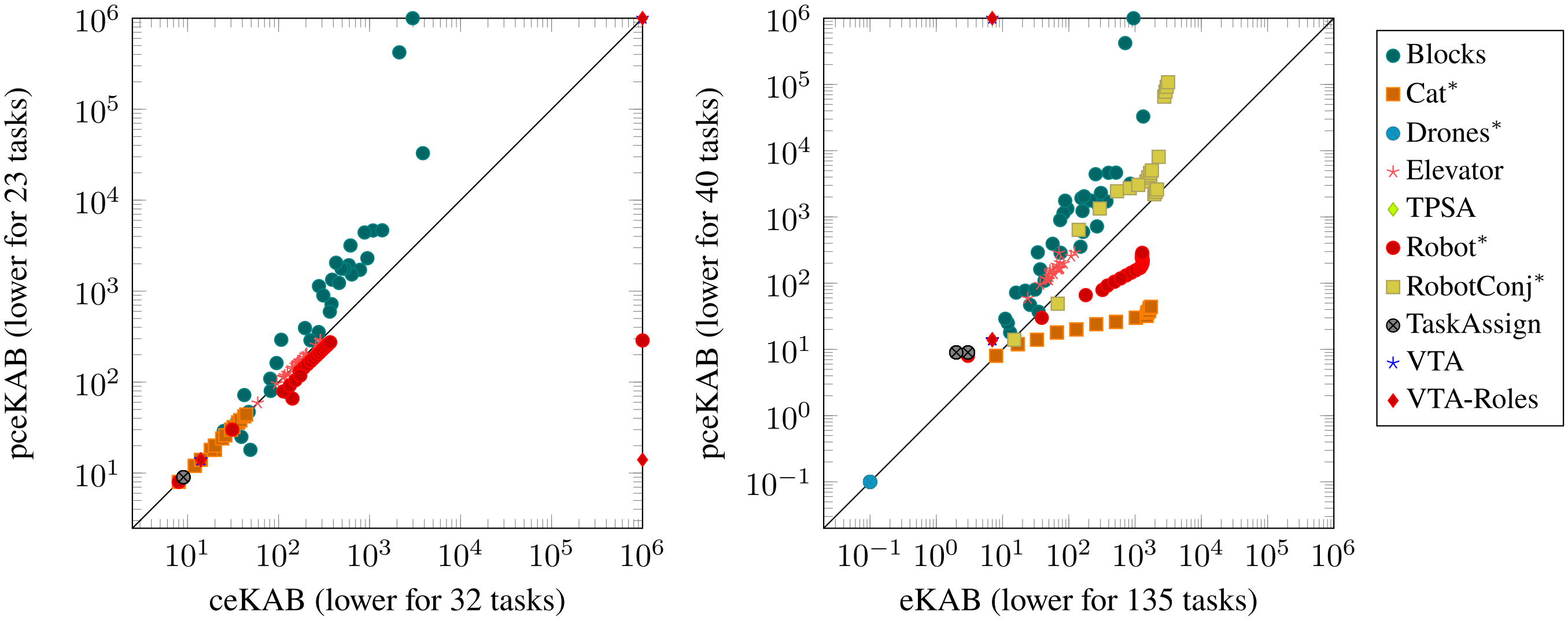
\begin{figure*}[th]
\centering
\resizebox{\textwidth}{!}{%
% \begin{minipage}{\textwidth}
\subfigure{%\documentclass[tikz]{standalone}
%\usepackage{pgfplots}
%\begin{document}
\begin{tikzpicture}[baseline=(current bounding box.north)]
\begin{axis}[height=2.80in, legend cell align=left, 
cycle list name=exotic,
width=2.80in, xlabel={ceKAB (lower for 32 tasks)}, xmax=1000000, xmode=log, ylabel={pceKAB (lower for 23 tasks)}, ymax=1000000, ymode=log]
\addplot+[only marks] coordinates {
(276, 355) (382, 720) (592, 1927) (388, 1335) (1091, 4640) (461, 1230) (617, 3176) (366, 595) (785, 1715) (638, 1525) (882, 4413) (946, 2301) (3856, 32837) (1377, 4661) (2123, 421462) (2978, 1000000) (49, 18) (39, 25) (25, 29) (42, 72) (125, 77) (95, 162) (47, 47) (35, 37) (107, 292) (82, 80) (195, 393) (278, 1135) (310, 897) (532, 1759) (81, 109) (491, 1767) (429, 2050) (224, 288)
};
%\addlegendentry{blocks}
\addplot+[only marks] coordinates {
(20, 18) (18, 18) (20, 20) (20, 20) (24, 24) (26, 26) (26, 26) (30, 30) (30, 30) (32, 32) (36, 36) (36, 36) (38, 38) (38, 38) (42, 42) (44, 44) (8, 8) (12, 12) (12, 12) (14, 14)
};
%\addlegendentry{catOG}
\addplot+[only marks] coordinates {};  % no Drones* in this comparison (not supported by both)
\addplot+[only marks] coordinates {
(96, 96) (117, 118) (59, 59) (125, 125) (143, 144) (112, 112) (114, 114) (154, 154) (139, 139) (159, 160) (163, 163) (187, 187) (169, 169) (164, 164) (197, 198) (204, 204) (172, 172) (286, 286) (256, 256) (290, 290)
};
%\addlegendentry{elevator}
\addplot+[only marks] coordinates {
(14, 14) (14, 14) (14, 14) (14, 14) (14, 14) (14, 14) (14, 14) (14, 14) (14, 14) (14, 14) (14, 14) (14, 14) (14, 14) (14, 14) (14, 14)
};
%\addlegendentry{order}
\addplot+[only marks] coordinates {
(171, 131) (189, 144) (207, 157) (225, 170) (243, 183) (261, 196) (279, 209) (297, 222) (315, 235) (333, 248) (351, 261) (369, 274) (1000000, 287) (8, 8) (31, 30) (142, 66) (113, 79) (133, 92) (153, 105) (173, 118)
};
%\addlegendentry{robot}
\addplot+[only marks] coordinates {};  % no RobotConj in this comparison (not supported by both)
\addplot+[only marks] coordinates {
(9, 9) (9, 9) (9, 9) (9, 9) (9, 9) (9, 9) (9, 9) (9, 9) (9, 9) (9, 9) (9, 9) (9, 9) (9, 9) (9, 9) (9, 9) (9, 9) (9, 9) (9, 9) (9, 9) (9, 9)
};
%\addlegendentry{task}
\addplot+[only marks] coordinates {
(14, 14) (14, 14) (14, 14) (14, 14) (14, 14) (14, 14) (14, 14) (14, 14) (14, 14) (14, 14) (14, 14) (14, 14) (14, 14) (1000000, 1000000) (14, 14)
};
%\addlegendentry{trip}
\addplot+[only marks] coordinates {
(14, 14) (14, 14) (14, 14) (14, 14) (14, 14) (14, 14) (14, 14) (14, 14) (14, 14) (14, 14) (14, 14) (1000000, 14) (14, 14) (1000000, 1000000) (14, 14)
};
%\addlegendentry{tripv2}
\draw[color=black] (axis cs:1e-70,1e-70) -- (axis cs:1e70,1e70);
\end{axis}
\end{tikzpicture}
%\end{document}
}\hfill%
\subfigure{%\documentclass[tikz]{standalone}
%\usepackage{pgfplots}
%\begin{document}
\begin{tikzpicture}[baseline=(current bounding box.north)]
\begin{axis}[height=2.80in, legend cell align=left, legend style={legend pos={outer north east}},
legend style={font=\small, anchor=north west},
legend to name=sharedlegendexp,
cycle list name=exotic,
width=2.80in, xlabel={eKAB (lower for 135 tasks)}, xmax=1000000, xmode=log, ylabel={pceKAB (lower for 40 tasks)}, ymax=1000000, ymode=log]
\addplot+[only marks] coordinates {
(150, 355) (266, 720) (155, 1927) (95, 1335) (398, 4640) (161, 1230) (846, 3176) (164, 595) (369, 1715) (277, 1525) (254, 4413) (305, 2301) (1326, 32837) (516, 4661) (710, 421462) (948, 1000000) (13, 18) (12, 25) (11, 29) (16, 72) (22, 77) (37, 162) (26, 47) (35, 37) (34, 292) (31, 80) (57, 393) (83, 1135) (74, 897) (88, 1759) (43, 109) (214, 1767) (170, 2050) (75, 288)
};
\addlegendentry{Blocks}
\addplot+[only marks] coordinates {
(66, 18) (66, 18) (130, 20) (130, 20) (259, 24) (515, 26) (515, 26) (1028, 30) (1028, 30) (1494, 32) (1535, 36) (1535, 36) (1625, 38) (1625, 38) (1657, 42) (1733, 44) (8, 8) (17, 12) (17, 12) (33, 14)
};
\addlegendentry{Cat$^*$}
\addplot+[only marks] coordinates {
(0.1, 0.1) (0.1, 0.1) (0.1, 0.1) (0.1, 0.1) (0.1, 0.1) (0.1, 0.1) (0.1, 0.1) (0.1, 0.1) (0.1, 0.1) (0.1, 0.1) (0.1, 0.1) (0.1, 0.1) (0.1, 0.1) (0.1, 0.1) (0.1, 0.1) (0.1, 0.1) (0.1, 0.1) (0.1, 0.1) (0.1, 0.1) (0.1, 0.1) (0.1, 0.1) (0.1, 0.1) (0.1, 0.1) (0.1, 0.1)
};
\addlegendentry{Drones$^*$}
\addplot+[only marks] coordinates {
(37, 96) (45, 118) (24, 59) (51, 125) (52, 144) (50, 112) (47, 114) (52, 154) (59, 139) (57, 160) (69, 163) (66, 187) (74, 169) (73, 164) (84, 198) (74, 204) (70, 172) (71, 286) (108, 256) (123, 290)
};
\addlegendentry{Elevator}
\addplot+[only marks] coordinates {
(7, 14) (7, 14) (7, 14) (7, 14) (7, 14) (7, 14) (7, 14) (7, 14) (7, 14) (7, 14) (7, 14) (7, 14) (7, 14) (7, 14) (7, 14)
};
\addlegendentry{TPSA}
\addplot+[only marks] coordinates {
(734, 131) (875, 144) (1028, 157) (1190, 170) (1250, 183) (1285, 196) (1301, 209) (1305, 222) (1271, 235) (1273, 248) (1275, 261) (1279, 274) (1281, 287) (3, 8) (39, 30) (180, 66) (322, 79) (383, 92) (488, 105) (605, 118)
};
\addlegendentry{Robot$^*$}
\addplot+[only marks] coordinates {
(1480, 3431) (1574, 3958) (1699, 4265) (1685, 4621) (1793, 5039) (1954, 2198) (2040, 2386) (2142, 2603) (2269, 8087) (2753, 65399) (2873, 77912) (2998, 92076) (3147, 107973) (15, 14) (68, 49) (141, 638) (293, 1341) (534, 2440) (831, 2720) (1116, 3042)
};
\addlegendentry{RobotConj$^*$}
\addplot+[only marks] coordinates {
(2, 9) (3, 9) (3, 9) (3, 9) (2, 9) (2, 9) (2, 9) (2, 9) (3, 9) (3, 9) (3, 9) (3, 9) (2, 9) (3, 9) (2, 9) (2, 9) (3, 9) (2, 9) (2, 9) (2, 9)
};
\addlegendentry{TaskAssign}
\addplot+[only marks] coordinates {
(7, 14) (7, 14) (7, 14) (7, 14) (7, 14) (7, 14) (7, 14) (7, 14) (7, 14) (7, 14) (7, 14) (7, 14) (7, 14) (7, 1000000) (7, 14)
};
\addlegendentry{VTA}
\addplot+[only marks] coordinates {
(7, 14) (7, 14) (7, 14) (7, 14) (7, 14) (7, 14) (7, 14) (7, 14) (7, 14) (7, 14) (7, 14) (7, 14) (7, 14) (7, 1000000) (7, 14)
};
\addlegendentry{VTA-Roles}
\draw[color=black] (axis cs:1e-70,1e-70) -- (axis cs:1e70,1e70);
\end{axis}
\end{tikzpicture}
%\end{document}
}%
\hfill%
\begin{minipage}[t]{0.1\textwidth}
\vspace{\baselineskip}
\pgfplotslegendfromname{sharedlegendexp}
\end{minipage}
% \end{minipage}%
}
\caption{Number of expansions with greedy best-first search and the FF heuristic, comparing pceKAB vs.\ ceKAB (left) and eKAB (right) on the domains supported by both plotted semantics.}
\end{figure*}

\end{document}